\documentclass[letterpaper]{article}
\usepackage[preprint]{aaai2027}
\usepackage[hyphens]{url}
\usepackage{graphicx}
\usepackage{natbib}
\usepackage{caption}
\usepackage{booktabs}
\usepackage{enumitem,subcaption}
\usepackage{xspace}
\usepackage{multirow}
\usepackage{arydshln}
\usepackage{amsmath,amssymb,mathtools,amsthm}
\usepackage[ruled,linesnumbered,vlined]{algorithm2e}
\newcommand{\framework}{RobSign\xspace}

\theoremstyle{plain}
\newtheorem{theorem}{Theorem}[section]
\newtheorem{proposition}[theorem]{Proposition}
\newtheorem{lemma}[theorem]{Lemma}

\newtheorem{definition}[theorem]{Definition}
\newtheorem{assumption}[theorem]{Assumption}
\theoremstyle{remark}

\title{Information Principle Guided Structure Refinement for \\ Robust Signed Graph Learning}
\author{
    Junran Wu\textsuperscript{\rm 1,\rm 2},
    Shangzhe Li\textsuperscript{\rm 3}\corresponding,
    Yue Hou\textsuperscript{\rm 1,\rm 2}\corresponding,
    Ke Xu\textsuperscript{\rm 1,\rm 2}
}
\affiliations{
    \textsuperscript{\rm 1}State Key Laboratory of Complex \& Critical Software Environment, Beihang University, Beijing, China\\
    \textsuperscript{\rm 2}Beijing Key Laboratory of AI-Native Data System, Beihang University, Beijing, China\\
    \textsuperscript{\rm 3}School of Statistics and Mathematics, Central University of Finance and Economics, Beijing, China\\
    wu\_junran@buaa.edu.cn, shangzheli@cufe.edu.cn, hou\_yue@buaa.edu.cn, kexu@buaa.edu.cn
}

\begin{document}

\maketitle

\begin{abstract}
Signed Graph Neural Networks (SGNNs) are widely used for learning on graphs with both positive and negative links, yet their performance degrades severely in the presence of noisy connections. 
Existing structure learning approaches implicitly improve robustness but rarely address explicit denoising tailored to signed graphs.
Drawing inspiration from graph information principle (i.e., structural entropy), we introduce \textbf{\framework}, a structure refinement framework for robust signed graph learning. 
Specifically, to fully elucidate node correlations, we first seek to enhance the input graph via exploring potential links beyond the message passing scope from both positive and negative angles.
To explicitly cleanse the underlying noise, an optimization algorithm is adopted to decode the essential structure of the enhanced graph into the scheme of the encoding tree with the guidance of structural entropy minimization.
Finally, an uncertainty-aware strategy is further given to restore the graph structure based on the distribution of node structural entropy, ensuring clear link polarities in the optimized topology. 
We have extensively validated our method on four widely used signed graph datasets, demonstrating that \framework significantly improves the robustness of popular SGNNs in the presence of noise.
\end{abstract}

\section{Introduction}

\label{sec:intro}
In real-world contexts, relationships between entities often exhibit considerable complexity~\cite{wu2022price,li2026future}. Conventional unsigned graphs are restricted to capturing only positive correlations, but an alternative class of graphs (i.e., signed graphs) includes both positive and negative links~\cite{kunegis2013added}. 
These links typically represent contrasting relationships between entities, such as friendship and enmity, trust and distrust, or similarity and dissimilarity. 
Consequently, alongside common Graph Neural Networks (GNNs), which are designed with the fundamental social theory of homophily~\cite{mcpherson2001birds} and tailored for structural information embedding of unsigned graphs, various Signed Graph Neural Networks (SGNNs) have been developed. These SGNNs are specifically designed to model signed graphs, which consist of links with bipartite polarities~\cite{derr2018signed,li2020learning,li2023signed}.

Despite achieving promising results, recent studies have highlighted that SGNNs are susceptible to noise~\cite{zhang2023rsgnn,zhou2024adversarially}. 
The noise can arise in graph datasets during the initial data collection phase, either intentionally or unintentionally. 
For instance, on e-commerce platforms where customers are incentivized to rate purchased items in exchange for rewards, some customers may submit random ratings simply to obtain these rewards. 
Thus, the collected item links may not accurately reflect the true relationships between nodes in the graph. 
Consequently, the performance of SGNNs can degrade significantly under the influence of subtle perturbations. 
This vulnerability raises concerns among researchers, particularly for critical applications of safety and privacy~\cite[see also][]{yang2026gnnformer}. Therefore, it is increasingly important to enhance the robustness of SGNN models when learning from noisy graphs.

To enhance the robustness of general GNNs, graph structure learning (GSL) has emerged as a prominent direction of research~\cite{jin2020graph}. GSL aims to refine the underlying graph structure by learning an optimal adjacency matrix that aligns with specific inductive properties~\cite{franceschi2019learning,wang2023prose}, with structure quality also important in hypergraph anomaly detection~\cite{wang2026instance}. Extending this paradigm to the signed graph domain, RSGNN~\cite{zhang2023rsgnn} introduces a denoising mechanism by incorporating three empirical priors into the GSL process:  sparsity, feature smoothness, and high balance degree. 
While RSGNN demonstrates promising results, it is important to note that the first two properties, sparsity and feature smoothness, are inherited from methodologies designed for unsigned graphs and may not be entirely appropriate for the signed setting. Although the balance degree is a property tailored to signed graphs and has been further adopted in recent work such as LRWSB~\cite{minici2024link}, the assumption of its direct causal connection to robustness remains unsubstantiated. 
As a result, the performance of the learned representations in signed graph analytical tasks is significantly compromised. This highlights a critical research gap in developing robust SGNNs with explicit structure denoising capabilities.

\begin{figure*}[!tp]
\centering
\includegraphics[width=\textwidth]{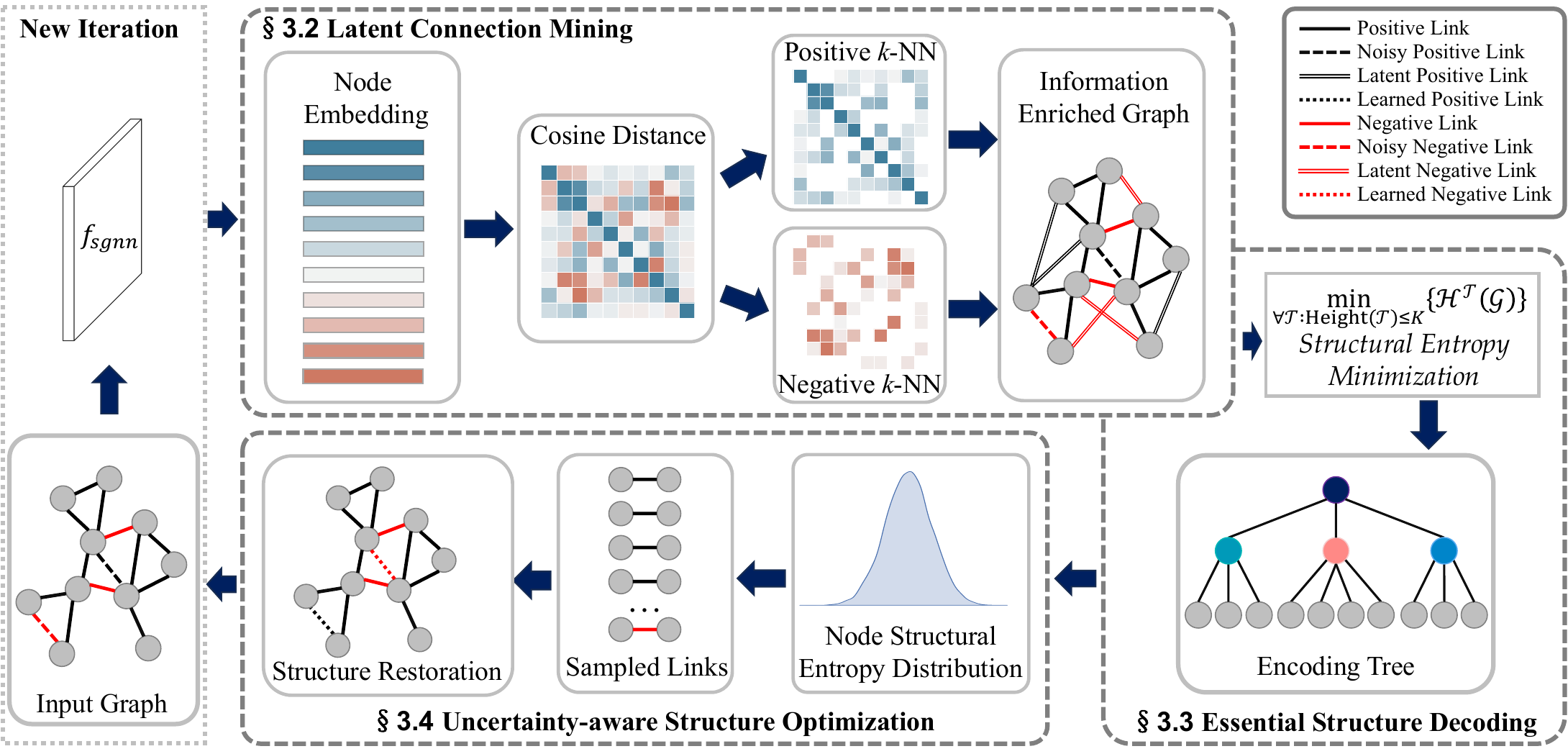}
\vspace{-15pt}
\caption{\textbf{Framework overview of \framework.} Through latent connection mining, essential structure decoding and uncertainty-aware structure optimization, \framework~employs a series of optimizations for robust signed graph representation learning.}
\label{fig:framework}
\vspace{-10pt}
\end{figure*}

In this paper, we introduce \framework, an effective structure refinement framework that explicitly optimizes signed graph topology to enhance robustness, making it broadly applicable to mainstream SGNN models.\footnote{Related works are discussed in Appendix~\ref{sec:app_related}.}
This work is among the first to integrate SGNNs with the graph information principle (i.e., structural entropy)~\cite{li2016structural}, 
which provides an effective metric for the information embedded in graph structures.
Specifically, from both positive and negative perspectives, in \textit{Sec.\ref{sec:step1}}, we enhance the original graph topology by incorporating vertex similarities and auxiliary neighborhood information using the $k$-Nearest Neighbors ($k$-NN) approach, thereby improving the identification and reduction of noise. 
Then, in \textit{Sec.\ref{sec:step2}}, we decode an optimal encoding tree that minimizes graph uncertainty and edge noise while preserving essential structural information.
To recover a refined signed graph for representation learning, \textit{Sec.\ref{sec:step3}} reconstructs edge connectivity based on node-wise structural entropy, reducing connections involving high-uncertainty nodes~\cite{pmlr-v162-niu22a}.
These steps are performed iteratively to jointly optimize the signed graph topology and the SGNN encoder.
Extensive experiments on four real-world signed graph datasets demonstrate the superiority of our method under diverse noise settings. The contributions are summarized as follows:

\begin{itemize}
    \item Derived from graph information principle, we introduce \textit{\framework}, a novel structure refinement framework designed to explicitly enhance SGNNs' robustness.

    \item A series of optimizations, including latent connection mining (\S\ref{sec:step1}), essential structure decoding (\S\ref{sec:step2}) and uncertainty-aware structure optimization (\S\ref{sec:step3}), are introduced for robust signed graph learning.

    \item We empirically validate our method on four signed graph datasets, demonstrating its superior performance and robustness across various noise scenarios.
\end{itemize}

\section{Notations and Preliminaries}
\label{sec:prelim}

\noindent \textbf{Signed graphs.} We work with a signed graph $\mathcal{G}=\{\mathcal{U}, \mathcal{E}^+, \mathcal{E}^-\}$ defined over a node set $\mathcal{U}=\{u_1,\ldots,u_n\}$ (with $|\mathcal{U}|=n$) and two disjoint edge sets $\mathcal{E}^+, \mathcal{E}^- \subset \mathcal{U}\times \mathcal{U}$ that record positive and negative pairwise relations, respectively, with $|\mathcal{E}^+\cup\mathcal{E}^-|=m$. Disjointness ($\mathcal{E}^+\cap\mathcal{E}^-=\emptyset$) reflects the convention that a single node pair carries at most one polarity. The sign structure is equivalently encoded into an adjacency matrix $A\in\{-1,0,1\}^{n\times n}$ whose entry $A_{ij}$ takes the value $+1$, $-1$, or $0$ according to whether $(u_i,u_j)$ is positive, negative, or absent. The training labels $Y$ are extracted directly from the nonzero entries of $A$. A complete glossary is provided in Table~\ref{tab:notations}.

\noindent \textbf{Link sign prediction.} Given an observed portion of the graph with known signs, the task is to assign a polarity to each unobserved candidate edge in $\mathcal{E}_p=\{\mathcal{E}^+_p,\mathcal{E}^-_p\}$. This reduces to a binary decision over each candidate pair (positive vs.\ negative), providing a clean evaluation surface for signed graph representation learning at the edge level, rather than the graph level~\cite[cf.][]{wu2022simple,liu2026uncovering,liu2026semantically}. Appendix~\ref{sec:task_com} contrasts it with related graph tasks.

\noindent \textbf{Random sign noise.} To stress-test robustness rather than detect anomalous observations~\cite[cf.][]{zhu2026generative,zhu2024llms}, we inject sign-flip noise at a controlled ratio $\gamma\in[0,1]$. Concretely, an i.i.d.\ Bernoulli mask $M\in\{0,1\}^{n\times n}$ with $\Pr(M_{ij}=1)=\gamma$ is applied entrywise to the original adjacency: $\tilde{A} = A \odot (\mathbf{1}-2M)$, which inverts the sign on masked positions while preserving the support (i.e.\ $|\tilde{A}|=|A|$). The corrupted label set $\tilde{Y}$ follows directly from $\tilde{A}$. Because benchmark datasets carry no node features, we follow standard practice~\cite{derr2018signed,li2023signed} and produce features via Truncated-SVD~\cite{halko2011finding}, which under noise become $\tilde{X}$. \emph{Overall, noise simultaneously corrupts both input and target spaces, posing significant challenges for robust signed graph learning.}

\noindent \textbf{Structural entropy.} For graph $\mathcal{G}=(\mathcal{U},\mathcal{E})$ partitioned by an encoding tree $\mathcal{T}$\footnote{More details of encoding tree are depicted in Appendix~\ref{sec:encoding_tree}.}, the structural entropy of \cite{li2016structural}, also used in hierarchical graph pooling~\cite{wu2022structural}, measures the uncertainty incurred by random walks on $\mathcal{G}$:
\begin{equation}
\label{eq:structural_entropy}
\mathcal{H}^\mathcal{T}(\mathcal{G}) = -\sum_{u_\tau\in\mathcal{T}} \frac{g_{u_\tau}}{vol(\mathcal{U})} \log_2 \frac{vol(u_\tau)}{vol(u_\tau^\dag)},
\end{equation}
where every nonroot node $u_\tau\in\mathcal{T}$ corresponds to a leaf-induced subset $\mathcal{U}_\tau\subset\mathcal{U}$, $g_{u_\tau}$ collects the weight of edges crossing the boundary of $\mathcal{U}_\tau$, $u_\tau^\dag$ is the parent of $u_\tau$, and $vol(\cdot)$ aggregates vertex weights inside the corresponding subset. \emph{For signed graphs in our pipeline, $g$ and $vol(\cdot)$ are evaluated on the information-enriched graph produced by Sec.~\ref{sec:step1}; the empirical positivity required by Eq.~\ref{eq:structural_entropy} is examined in Appendix~\ref{sec:signed_graph_se_discussion}.}
The optimal encoding tree minimizes this functional, and a height-constrained variant $\mathcal{H}^K(\mathcal{G}) = \min_{\mathcal{T}:\mathrm{Height}(\mathcal{T})\leq K}\mathcal{H}^\mathcal{T}(\mathcal{G})$ enforces a fixed hierarchy $K$ that better matches real-world community structures. The degenerate case $K=1$ collapses to the Shannon entropy of the normalized degree distribution, $\mathcal{H}^1(\mathcal{G}) = -\sum_{u\in\mathcal{U}} \tfrac{g_u}{vol(\mathcal{U})}\log_2\tfrac{g_u}{vol(\mathcal{U})}$, which serves as a tractable upper bound on extractable information of $\mathcal{G}$~\cite{li2016structural}.

\section{Methodology}
This section reveals the architecture of \framework, then elaborates on how we enhance the model robustness by information principle guided structure refinement.

\subsection{Overview of~\framework}

As depicted in Fig.~\ref{fig:framework}, the core idea of~\framework~is to explicitly enhance the robustness of signed graph representation learning through structure refinement, which takes three steps: latent connection mining, essential structure decoding, and uncertainty-aware structure optimization.
First, latent connection mining (\S\ref{sec:step1}) identifies positive and negative $k$-NNs, with $k$ selected by maximizing one-dimensional structural entropy.
Next, essential structure decoding (\S\ref{sec:step2}) extracts an encoding tree from the enriched graph to suppress edge noise.
Finally, uncertainty-aware structure optimization (\S\ref{sec:step3}) reconstructs the graph via entropy-guided sampling based on node partitions in encoding tree, progressively eliminating noise.
Through multi-iterative structure refinement, underlying noise would be wiped out to identify robust graph structures.
The optimized graph can be input into generic SGNN encoders for downstream tasks (e.g., link sign prediction).

\subsection{Latent Connection Mining}
\label{sec:step1}
Given the current message passing schemes in the graph learning domain, the structural information that each node can capture depends on the model depth.
Accordingly, to fully elucidate node correlations and the encoded information necessary for essential structure decoding, it is crucial to explore potential links beyond the message passing scope from the latent space, particularly in the case of large graphs.
Firstly, we embed the structural information of signed graph $\mathcal{G}$ into a latent space, represented as $H = f_{sgnn}(\mathcal{G})$. Here, $f_{sgnn}$ denotes a generic signed graph encoder, $H \in \mathcal{R}^{|\mathcal{U}| \times Ld}$ is the node embeddings concatenated across all layers, $L$ is the layer number of $f_{sgnn}$, and $d$ is the hidden dimension.

With $H$, we can construct the $k$-NN graph $\mathcal{G}_{knn} = \{\mathcal{U}, \mathcal{E}_{knn}\}$ from the latent space. However, since signed graphs include both positive and negative edges, we opt for the Cosine distance instead of the Euclidean distance to fully capture the polarity of correlations.\footnote{The relationship between Euclidean distance and Cosine similarity is discussed in Appendix~\ref{sec:correlation_ecu_cos}.}
\begin{definition}
Let $h_i$ and $h_j$ be two node embeddings. The Cosine distance between the given two nodes is
$\text{CosDist}(h_i, h_j) = 1 - \frac{h_i \cdot h_j}{\|h_i\| \|h_j\|}$.
\end{definition}

Accordingly, the positive NNs for a given node $u_i$ will be
\begin{equation}
\text{NN}^+ = \operatorname{top-k}_{u_i}(\{u_j \mid \text{CosDist}(h_i, h_j),\,\,  \forall u_j \in \mathcal{U}\}),
\end{equation}
where $h_i$ and $h_j$ are the hidden embeddings of $u_i$ and $u_j$, respectively. The operator $\operatorname{top-k}$ selects the $k$ nodes with the minimal Cosine distance from $u_i$. 
Conversely, the negative NNs for a given node $u_i$ require a reverse query as 
\begin{equation}
\text{NN}^- = \operatorname{top-k}_{u_i}(\{u_j \mid \text{CosDist}(h_i, \text{-}h_j),  \forall u_j \in \mathcal{U}\}).
\end{equation}
For clarity, $k$-NN$^+= \{\mathcal{U}, \mathcal{E}_{knn}^+\}$ refers to $k$-NN graph with positive correlations, while $k$-NN$^-= \{\mathcal{U}, \mathcal{E}_{knn}^-\}$ denotes $k$-NN graph with negative relationships, where each $\mathcal{E}_{knn}^s$ excludes edges already in $\mathcal{E}^s$ so that $\mathcal{E}^s \cap \mathcal{E}_{knn}^s = \emptyset$ by construction ($s\in\{+,-\}$).
Then, we fuse $k$-NN$^+$ and $k$-NN$^-$ into original graph as $\mathcal{G}_f = \{\mathcal{U}, \mathcal{E}^+\cup \mathcal{E}_{knn}^+, \mathcal{E}^-\cup \mathcal{E}_{knn}^-\}$.

A key challenge in latent connection mining is determining an appropriate neighborhood size $k$. 
Rather than relying on fixed heuristics, our approach is grounded in the information-theoretic role of one-dimensional structural entropy, which measures structural uncertainty~\cite[see also][]{wu2023sega} and upper-bounds the information capacity extractable from a graph (Sec.~\ref{sec:prelim}). 
Thus, for a fixed embedding space, there exists a point beyond which additional neighbors no longer contribute meaningful structural information. 
Accordingly, we increase $k$ until $\mathcal{H}^1(\mathcal{G}^{(k)}_{f})$ stabilizes, yielding a data-driven estimate of maximal usable information and providing a principled, non-heuristic criterion for latent connection mining.
After obtaining information-enriched graphs from positive and negative perspectives, we fuse them into a single graph for essential structure decoding.

\begin{algorithm}[t]
\SetAlgoVlined
\KwIn{The signed graph $\mathcal{G} = \{\mathcal{U}, \mathcal{E}^+, \mathcal{E}^-\}$, the learned node embedding $H$, the sign $s\in\{+, -\}$ of latent connection;}
\KwOut{Information-enriched graph $\mathcal{G}_{f}^s$; }
\For{$k=2$ to $|\mathcal{U}|-1$}{
    \If{$s==+$} {
        \textit{// Latent positive connection mining;} \\
        Generate $k$-NN$^s$ based on Eq.~2;}
    \ElseIf{$s==-$} {
        \textit{// Latent negative connection mining;} \\
        Generate $k$-NN$^s$ based on Eq.~3;}
    Obtain the latent connection $\mathcal{E}_{knn}^s$ from $k$-NN$^s$; \\
    Generate $\mathcal{G}^{(k)}_{f} = \{\mathcal{U}, \mathcal{E}^s_{f} = \mathcal{E}^s \cup \mathcal{E}_{knn}^s \}$;\\
    Calculate $\mathcal{H}^1(\mathcal{G}^{(k)}_{f})$ via Eq.~1;\\
    \If{$\frac{\bigtriangleup\mathcal{H}^1}{\log |\mathcal{U}|}~converges$} {
       \textit{// Negligible information gain;} \\
       $\mathcal{G}_{f}^s \gets \mathcal{G}^{(k)}_{f}$;\\
        Return $\mathcal{G}_{f}^s$; 
    }
}
\caption{Enrich graph information via positive or negative latent connection mining.} 
\label{algorithm:kselector}
\end{algorithm}

The algorithm for latent connection mining is detailed in Algorithm~\ref{algorithm:kselector}. Since one-dimensional structural entropy is upper bounded by $\log|\mathcal{U}|$~\cite{li2016structural}, we adopt a normalized entropy gain criterion to determine convergence~\cite{cover1999elements}. In implementation, latent connection mining stops when the relative increase in $\mathcal{H}^1(\cdot)$ is less than 1e-3.
\emph{Note that latent connection mining is conducted independently on the positive and negative subgraphs.
For each sign, $\mathcal{H}^1$ is computed on the sign-specific graph with an unsigned adjacency matrix, ensuring valid entropy calculation.}

To further enhance the noise-resilience of the fused graph, we adopt a hybrid edge-weighting scheme when constructing the enriched graph. Each edge $e_{ij}$ between $u_i$ and $u_j$ is reweighted as
\begin{equation}
\begin{aligned}
\label{eq:hybrid_reweighted}
\omega_{ij}
= &
\begin{cases}
s_{ij} + \frac{h_i \cdot h_j}{\|h_i\|\,\|h_j\|} + \epsilon, & (i,j)\in \mathcal{E}, \\
\frac{h_i \cdot h_j}{\|h_i\|\,\|h_j\|} + \epsilon, & (i,j)\in \mathcal{E}_{knn},
\end{cases}
\\
\epsilon = & \frac{1}{2|\mathcal{U}|(|\mathcal{E}|+|\mathcal{E}_{knn}|)}
\sum_{(i,j)\in \mathcal{E} \cup \mathcal{E}_{knn}}
\frac{h_i \cdot h_j}{\|h_i\|\,\|h_j\|},
\end{aligned}
\end{equation}
where $s_{ij}\in\{1, -1\}$ is the input link sign of edge $e_{ij}$ and the bias term $\epsilon$ acts as a modification factor that enhances the impact of trivial edge weights, increasing the sensitivity of the $k$ selection to noise. 
Detailed discussion for $\epsilon$ form is deferred to Appendix~\ref{app:hybrid_entropy}.

\begin{table*}[!tp]
\centering
\resizebox{\textwidth}{!}{%
\begin{tabular}{l|c|ccccc|ccc|cccc}
\hline\hline
\multirow{2}{*}{Dataset} & \multirow{2}{*}{Noise (\%)} & \multicolumn{5}{c|}{general SGNN} & \multicolumn{3}{c|}{noise-tolerant SGNN} & \multicolumn{4}{c}{robust SGNN} \\ 
\cline{3-14}
 & & SGCN & SNEA & MSGNN & SDGNN & SE-SGformer & SGCL & GS-GNN & SBGCL & RSGNN & LRWSB & RIDGE & \textbf{\framework}  \\ 
\hline \hline
\multirow{4}{*}{Bitcoin\_OTC} & 0 & 94.17{\tiny$\pm$2.01} & 91.42{\tiny$\pm$1.07} & 95.37{\tiny$\pm$3.41} & 94.77{\tiny$\pm$3.16} & 95.49{\tiny$\pm$1.53} & 95.18{\tiny$\pm$0.89} & 95.23{\tiny$\pm$1.50} & \textbf{95.84{\tiny$\pm$1.18}} & 93.69{\tiny$\pm$0.82} & 94.39{\tiny$\pm$1.94} & 94.75{\tiny$\pm$0.65} & \underline{95.33{\tiny$\pm$0.38}}     \\
 & 10 & 81.95{\tiny$\pm$2.10} & 86.95{\tiny$\pm$2.56} & 85.81{\tiny$\pm$4.73} & 87.52{\tiny$\pm$2.32} & 84.34{\tiny$\pm$1.24} & 88.21{\tiny$\pm$1.16} & 87.55{\tiny$\pm$2.75} & 89.01{\tiny$\pm$4.22} & 89.96{\tiny$\pm$0.52} & 90.03{\tiny$\pm$2.44} & 91.71{\tiny$\pm$0.81} & \textbf{\underline{91.89{\tiny$\pm$0.64}}}     \\
 & 20 & 78.56{\tiny$\pm$2.38} & 75.81{\tiny$\pm$3.41} & 77.26{\tiny$\pm$2.45} & 76.15{\tiny$\pm$2.57} & 79.78{\tiny$\pm$1.33} & 80.77{\tiny$\pm$2.09} & 79.88{\tiny$\pm$1.34} & 83.94{\tiny$\pm$2.39} & 84.96{\tiny$\pm$0.76} & 85.61{\tiny$\pm$1.17} & 87.97{\tiny$\pm$1.34} & \textbf{\underline{88.74{\tiny$\pm$0.99}}}     \\
 & 25 & 73.48{\tiny$\pm$2.31} & 71.31{\tiny$\pm$2.27} & 74.16{\tiny$\pm$3.30} & 72.33{\tiny$\pm$1.14} & 75.46{\tiny$\pm$1.18} & 75.33{\tiny$\pm$1.09} & 74.32{\tiny$\pm$1.91} & 78.67{\tiny$\pm$2.47} & 80.60{\tiny$\pm$0.71} & 82.42{\tiny$\pm$1.69} & 86.05{\tiny$\pm$2.46} & \textbf{\underline{86.68{\tiny$\pm$1.03}}}     \\ 
\hline
\multirow{4}{*}{Bitcoin\_Alpha} & 0  & 94.43{\tiny$\pm$3.09} & 92.45{\tiny$\pm$2.16} & 95.81{\tiny$\pm$1.76} & 95.95{\tiny$\pm$2.84} & 95.75{\tiny$\pm$1.09} & 96.22{\tiny$\pm$2.30} & 95.70{\tiny$\pm$1.97} & \textbf{96.38{\tiny$\pm$1.65}} & 94.57{\tiny$\pm$1.02} & 94.62{\tiny$\pm$2.48} & 95.18{\tiny$\pm$0.44} & \underline{95.87{\tiny$\pm$0.79}}     \\
 & 10 & 82.58{\tiny$\pm$2.78} & 81.33{\tiny$\pm$2.51} & 83.18{\tiny$\pm$2.33} & 82.96{\tiny$\pm$3.43} & 84.38{\tiny$\pm$0.82} & 87.23{\tiny$\pm$2.09} & 84.09{\tiny$\pm$2.52} & 87.64{\tiny$\pm$1.68} & 88.11{\tiny$\pm$1.16} & 88.57{\tiny$\pm$2.35} & 90.01{\tiny$\pm$2.18} & \textbf{\underline{91.13{\tiny$\pm$0.95}}}     \\
 & 20 & 76.21{\tiny$\pm$2.31} & 74.22{\tiny$\pm$2.20} & 76.27{\tiny$\pm$3.31} & 77.18{\tiny$\pm$2.59} & 78.13{\tiny$\pm$0.99} & 79.21{\tiny$\pm$2.59} & 78.81{\tiny$\pm$1.89} & 84.09{\tiny$\pm$2.27} & 85.25{\tiny$\pm$0.59} & 85.33{\tiny$\pm$3.13} & 87.01{\tiny$\pm$1.44} & \textbf{\underline{88.45{\tiny$\pm$0.69$^\dag$}}}     \\
 & 25 & 73.34{\tiny$\pm$2.20} & 71.25{\tiny$\pm$2.78} & 71.62{\tiny$\pm$2.76} & 73.85{\tiny$\pm$2.58} & 75.47{\tiny$\pm$1.03} & 76.22{\tiny$\pm$1.85} & 76.23{\tiny$\pm$1.92} & 83.48{\tiny$\pm$1.97} & 83.36{\tiny$\pm$0.74} & 83.18{\tiny$\pm$2.77} & 85.41{\tiny$\pm$1.84} & \textbf{\underline{86.73{\tiny$\pm$0.87$^\dag$}}}     \\ 
\hline
\multirow{4}{*}{Epinions} & 0  & 92.43{\tiny$\pm$3.20} & 92.27{\tiny$\pm$2.29} & 93.58{\tiny$\pm$4.29} & 94.07{\tiny$\pm$3.25} & 90.19{\tiny$\pm$2.25} & 93.22{\tiny$\pm$2.11} & \textbf{95.44{\tiny$\pm$1.99}} & 94.26{\tiny$\pm$4.27} & 93.51{\tiny$\pm$0.85} & 93.43{\tiny$\pm$1.44} & 94.57{\tiny$\pm$0.16} & \underline{95.20{\tiny$\pm$0.43}}     \\
 & 10 & 84.19{\tiny$\pm$4.19} & 83.22{\tiny$\pm$2.40} & 83.57{\tiny$\pm$2.01} & 84.74{\tiny$\pm$1.50} & 81.44{\tiny$\pm$1.87} & 87.49{\tiny$\pm$2.51} & 85.37{\tiny$\pm$1.09} & 87.53{\tiny$\pm$3.32} & 88.31{\tiny$\pm$0.65} & 87.86{\tiny$\pm$1.63} & 90.35{\tiny$\pm$0.54} & \textbf{\underline{90.98{\tiny$\pm$0.41$^\dag$}}}     \\
 & 20 & 77.54{\tiny$\pm$2.47} & 78.32{\tiny$\pm$2.01} & 77.16{\tiny$\pm$3.31} & 79.87{\tiny$\pm$2.20} & 72.57{\tiny$\pm$1.94} & 80.10{\tiny$\pm$1.32} & 78.42{\tiny$\pm$1.02} & 82.82{\tiny$\pm$3.51} & 83.65{\tiny$\pm$1.23} & 81.55{\tiny$\pm$0.96} & 85.48{\tiny$\pm$0.51} & \textbf{\underline{86.85{\tiny$\pm$0.75$^\dag$}}}     \\
 & 25 & 72.88{\tiny$\pm$2.43} & 73.11{\tiny$\pm$2.98} & 71.07{\tiny$\pm$2.52} & 73.31{\tiny$\pm$3.26} & 70.35{\tiny$\pm$1.58} & 76.33{\tiny$\pm$2.01} & 75.22{\tiny$\pm$2.03} & 80.28{\tiny$\pm$3.10} & 81.49{\tiny$\pm$1.04} & 80.35{\tiny$\pm$1.31} & 83.73{\tiny$\pm$0.82} & \textbf{\underline{83.91{\tiny$\pm$0.62}}}     \\ 
\hline
\multirow{4}{*}{Slashdot} & 0  & 88.21{\tiny$\pm$3.05} & 86.46{\tiny$\pm$3.47} & 90.78{\tiny$\pm$3.81} & 89.40{\tiny$\pm$2.89} & 85.74{\tiny$\pm$1.24} & 89.51{\tiny$\pm$2.01} & \textbf{90.82{\tiny$\pm$2.07}} & 89.10{\tiny$\pm$2.47} & 89.32{\tiny$\pm$1.13} & 88.64{\tiny$\pm$2.29} & 89.71{\tiny$\pm$0.84} & \underline{90.67{\tiny$\pm$0.83}}     \\
 & 10 & 80.17{\tiny$\pm$2.68} & 81.22{\tiny$\pm$2.19} & 80.29{\tiny$\pm$3.07} & 80.65{\tiny$\pm$2.28} & 80.38{\tiny$\pm$1.35} & 81.14{\tiny$\pm$2.09} & 82.89{\tiny$\pm$2.09} & 84.95{\tiny$\pm$1.73} & 85.37{\tiny$\pm$1.59} & 83.49{\tiny$\pm$1.74} & 86.35{\tiny$\pm$0.44} & \textbf{\underline{86.99{\tiny$\pm$0.68$^\dag$}}}     \\
 & 20 & 73.22{\tiny$\pm$3.21} & 74.21{\tiny$\pm$3.53} & 73.57{\tiny$\pm$2.83} & 74.47{\tiny$\pm$2.35} & 72.37{\tiny$\pm$1.13} & 75.82{\tiny$\pm$2.09} & 74.33{\tiny$\pm$2.50} & 81.21{\tiny$\pm$2.09} & 80.87{\tiny$\pm$1.62} & 78.57{\tiny$\pm$1.48} & 83.52{\tiny$\pm$0.39} & \textbf{\underline{84.05{\tiny$\pm$0.72$^\dag$}}}     \\
 & 25 & 71.54{\tiny$\pm$2.61} & 72.10{\tiny$\pm$2.50} & 72.07{\tiny$\pm$1.85} & 72.48{\tiny$\pm$3.48} & 69.01{\tiny$\pm$1.26} & 73.61{\tiny$\pm$1.94} & 72.31{\tiny$\pm$1.63} & 78.54{\tiny$\pm$2.11} & 79.81{\tiny$\pm$0.91} & 76.68{\tiny$\pm$2.15} & 81.04{\tiny$\pm$0.77} & \textbf{\underline{81.84{\tiny$\pm$0.52$^\dag$}}}     \\
\hline\hline
\end{tabular}
}
\vspace{-5pt}
\caption{\textbf{Average Binary-F1 (\%) $\pm$ Std over different 5 runs under various random noise levels in link sign prediction.} \textbf{Bold} indicates the best performance among all methods. \underline{Underline} highlights the best results among robust SGNNs. {$\dag$} indicates the statistically significant improvements (one-sided Welch’s t-test) over the best baseline.}
\label{tab:main_result}
\vspace{-15pt}
\end{table*}

\noindent \textbf{Remark.} 
In mining process, there is a risk of incorporating under-informative links into the mined link set. However, in the subsequent explicit denoising phases, our framework effectively mitigates this issue. To further enhance robustness, we adopt a hybrid reweighting scheme that reflects the asymmetric reliability of edges: original edges encode observed structural information and therefore receive a sign-consistent baseline plus cosine similarity, whereas $k$-NN edges rely solely on cosine similarity. This hybrid design preserves the influence of empirical topology, while the cosine term still down-weights noisy or uninformative edges. As a result, the fused graph becomes more noise-resilient and more faithful to the underlying structure, as formalized in Appendix~\ref{app:hybrid_entropy}.

\subsection{Essential Structure Decoding}
\label{sec:step2}

After obtaining the information-enriched graph $\mathcal{G}_f$, this step
aims to decode the essential structure according to the principle of
structural entropy minimization, whereby graph uncertainty (i.e., noise)
can be suppressed from an information-theoretic perspective~\cite{li2016structural}.
Specifically, we seek a hierarchical representation~\cite[cf.][]{zhu2023hitin,zhu2024hill} that preserves
essential structure while filtering out noisy connections.

\noindent\textbf{Problem Formulation.}
Given the information-enriched signed graph $\mathcal{G}_f$, essential
structure decoding is formulated as identifying an encoding
tree $\mathcal{T}$ that minimizes structural entropy under a bounded
hierarchy constraint. Formally,
\begin{equation}
\label{eq:esd_objective}
\mathcal{T}^*
=
\arg\min_{\mathcal{T}:\,\mathrm{Height}(\mathcal{T})\le K}
\mathcal{H}^{\mathcal{T}}(\mathcal{G}_f),
\end{equation}
where $\mathcal{H}^{\mathcal{T}}(\cdot)$ denotes the structural entropy
defined in Eq.~\eqref{eq:structural_entropy}, and $K$ controls the maximum
depth of the hierarchical structure.
This formulation explicitly characterizes essential structure decoding as
an entropy minimization problem over hierarchical graph partitions.
\emph{Appendix~\ref{sec:signed_graph_se_discussion} shows that latent connection mining mitigates negative node volumes in signed graphs, enabling valid structural entropy minimization during essential structure decoding.}


The detailed procedure is presented in Algorithm~\ref{code:coding_tree} in
Appendix~\ref{sec:algo_coding_tree}.
Specifically, the algorithm initializes the encoding tree with a root node
whose children are all nodes in the input signed graph and then iteratively
merges node pairs to progressively reduce the structural entropy.
To accommodate the depth constraint, a subsequent squeezing phase is
performed to compress the tree to height $K$ by removing parent-child
pairs that induce minimal entropy increase.
This two-stage decoding process ultimately yields an encoding tree $\mathcal{T}^*$ that captures the essential structure of the noisy signed graph. In particular,$\mathcal{T}^*$ has a specific height $K$, $\mathcal{T}^*=(\mathcal{U}_\tau, \mathcal{E}_\tau)$, $\mathcal{U}_\tau=(\mathcal{U}_\tau^0, \dots, \mathcal{U}_\tau^K)$, and $\mathcal{U}_\tau^0=\mathcal{U}$.

\subsection{Uncertainty-aware Structure Optimization}
\label{sec:step3}
Leveraging the decoded essential structure of the input graph, we will optimize its overall structure using a specialized sampling strategy. During the structure optimization process, a critical consideration is determining which edges to reinforce or weaken. Empirical evidence suggests that nodes in real-life graphs, which belong to distinct communities, frequently display diverse properties. Prior research~\cite{zhu2020cagnn} confirms the effectiveness of strengthening intra-cluster edges while reducing inter-cluster edges using a cluster-aware approach, leading to improved graph topology. However, within hierarchical communities, completely removing cross-community edges poses a risk to the integrity of higher-level communities. Conversely, adding too many edges within communities could even introduce noise into lower-level partitions.
Here, we establish the criterion for edge reconstruction based on the \textit{traversal} of structural entropy between two nodes:
\begin{definition}
Let $\mathcal{T}$ be one encoding tree of graph $\mathcal{G}$, the structural entropy of traversal from a non-leaf node $u_\tau$ to its descendant $u_d$ as follows:
\begin{equation}
\mathcal{H}^{\mathcal{T}}(\mathcal{G};[u_d,u_\tau)) = \sum_{u,T_{u_d} \subseteq T_u \subset T_{u_\tau}}{\mathcal{H}^{\mathcal{T}}(\mathcal{G};u)},
\end{equation}
where $\mathcal{H}^{\mathcal{T}}(\mathcal{G};u)$ is the local entropy of node $u$.
\end{definition}
\noindent \textbf{Remark.} This definition leverages the hierarchical structure of the encoding tree to provide a general measure for top-down traversal, enabling the identification of communities or nodes within the graph. In the context of message passing, nodes exhibiting higher structural entropy during traversal tend to possess greater diversity and uncertainty, which potentially hinder the model to extract reliable signals from the input sample~\cite{pmlr-v162-niu22a}. To mitigate this issue, we introduce an entropy-guided sampling strategy for graph reconstruction. Specifically, conditioned on the probability distribution induced by the structural entropy of traversal, we explore node pairs at the leaf level and iteratively generate edges for the selected pairs. This approach promotes the formation of a refined graph structure that better supports robust representation learning.

For an encoding tree $\mathcal{T}$, let $\{ u^{\left \langle 1 \right \rangle}, u^{\left \langle 2 \right \rangle}, \dots, u^{\left \langle n \right \rangle} \}$ be the child set of node $u$, the sampling weight of child node $u^{\left \langle i \right \rangle}$ is defined as:
$\mathbb{P}(u^{\left \langle i \right \rangle}) = 1-\sigma_u(\mathcal{H}^{\mathcal{T}}(\mathcal{G}_{f}; [u^{\left \langle i \right \rangle}, u_r)))$.
Here, $u_r$ represents the root of $\mathcal{T}$, and $\sigma_u(\cdot)$ denotes the $\mathrm{softmax}$ function. The sampling weight of $u^{\left \langle i \right \rangle}$ can be obtained by:
\begin{equation}\label{eq:prob-softmax}
\mathbb{P}(u^{\left \langle i \right \rangle}) = 1-\frac{\mathrm{exp}(\mathcal{H}^{\mathcal{T}}(\mathcal{G}_{f};[u^{\left \langle i \right \rangle}, u_r)))}
{ {\textstyle \sum_{j=1}^{n}}{\mathrm{exp}(\mathcal{H}^{\mathcal{T}}(\mathcal{G}_{f};[u^{\left \langle j \right \rangle}, u_r)))} }.
\end{equation}

The new edges to weave the optimized graph structure are derived via the following top-down strategy with a single sampling flow. \textit{a) Node Selection}: Given a subtree from encoding tree $\mathcal{T}$, we sample two nodes ($u^{\left \langle i \right \rangle}$ and $u^{\left \langle j \right \rangle}$) from the children of its root node with the weight of $\mathbb{P}(u^{\left \langle i \right \rangle})$ and $\mathbb{P}(u^{\left \langle j \right \rangle})$. Let $u_1$ be $u^{\left \langle i \right \rangle}$ and $u_2$ be $u^{\left \langle j \right \rangle}$ for simplicity.
\textit{b) Traversal}: While $u_1$ does not reach the leaf level, we recursively perform sampling on the subtree rooted at $u_1$ to obtain $u_1^{\left \langle i \right \rangle}$, and then update $u_1$ to be $u_1^{\left \langle i \right \rangle}$. The same process applies to $u_2$.
\textit{c) Edge Generation}: With the sampled two leaf nodes, $u_1$ and $u_2$, new edge is obtained via connecting the vertices $u_1 = \mathcal{T}_{u_1}$ and $u_2 = \mathcal{T}_{u_2}$. 
\textit{d) Edge Sign Determination:}
The sign of a generated edge is determined by community membership in the
encoding tree. Specifically, an edge between nodes $u_1$ and $u_2$ is
positive if they share the same parent node in the
encoding tree, indicating an intra-community relation; otherwise, the edge is negative, corresponding to an inter-community relation.

Notably, to create extensive connections at all levels, we perform multiple samplings on all subtrees. For each subtree rooted at $u$, we independently sample $\eta \times |u.children|$ times, where $\eta$ is a hyperparameter positively correlated with the density of the reconstructed graph. For simplicity, we use a uniform $\eta$ for all subtrees. Alternatively, setting and tuning $\eta$ separately for each semantic level to achieve precise control is also feasible.

\noindent \textbf{Training algorithm.} To summarize, our proposed method progressively refines the signed graph structure through the introduced three-stage pipeline, ultimately leading to a noise-resilient representation suitable for robust link sign prediction. This hierarchical design ensures both the suppression of noisy edges and the preservation of informative structural patterns within a graph, rather than adapting across graph domains~\cite{hou2026efficient}. For completeness, the detailed training process is presented in Appendix ~\ref{sec:algo_selsp}.

\section{Experiments}
\label{sec:exp}
In this section, comprehensive experiments are performed to validate the effectiveness of our method in explicitly enhancing the robustness of the basic SGNNs for link sign prediction under the introduction of random noise.~\footnote{The code of RobSign is available at \url{https://github.com/Wu-Junran/RobSign}.}

\noindent \textbf{Datasets.} Four well-established public real-world datasets are adopted for robustness validation, including Bitcoin\_OTC, Bitcoin\_Alpha, Epinions, and Slashdot. 
Detailed descriptions and statistics of the adopted datasets are presented in Appendix~\ref{sec:app_data}. 

\noindent \textbf{Experiment setup.} Consistent with prior research on signed graph representation learning, we utilize link sign prediction as our task, which involves predicting the sign of unseen edges. We randomly divide the edges into a training set and a testing set with an 8:2 ratio. In accordance with the noise setup of RSGNN~\cite{zhang2023rsgnn}, three proportions of random noise, $\{10\%, 20\%, 25\%\}$, are introduced by randomly flipping the signs of a subset of links, rather than simulating temporal concept drift~\cite{zhu2023meter,zhu2026catching}.
We adhere to the hyper-parameter settings used in previous SGNNs, setting the hidden units to 64. We utilize the SGCN with 2 message aggregation layers as the signed graph encoder. Since the adopted signed graphs lack initial node features, following previous works~\cite{derr2018signed,zhang2023rsgnn}, we employ Truncated-SVD~\cite{halko2011finding} to generate the initial node features. The height of the encoding tree $K$ is searched among $\{2, 3, 4, 5\}$, and the hyper-parameter $\eta$ in Sec.\ref{sec:step3} is tuned among $\{0.5, 1, 3, 5, 10\}$. The training iteration is set to 10. In each iteration, the signed graph encoder optimization is carried out for 1,000 epochs using the Adam optimizer, with an initial learning rate of 0.01 and a weight decay of $5e$-4.

\noindent \textbf{Baselines.} Three kinds of baselines are adopted to validate the robustness: \textit{a.} general SGNN for signed graph encoding:
SGCN~\cite{derr2018signed}, SNEA~\cite{li2020learning}, SDGNN~\cite{huang2021sdgnn}, MSGNN~\cite{he2022msgnn} and SE-SGformer~\cite{li2025se}; \textit{b.} signed graph representation methods with noise-tolerant properties: SGCL~\cite{shu2021sgcl}, GS-GNN~\cite{liu2021signed} and SBGCL~\cite{zhang2023contrastive}; \textit{c.} robust signed graph neural networks: RSGNN~\cite{zhang2023rsgnn}, LRWSB~\cite{minici2024link} and RIDGE~\cite{wu2025toward}.
Detailed descriptions of the adopted baselines are presented in Appendix~\ref{sec:app_baseline} . 

\begin{table}[!tp]
\centering
\resizebox{\linewidth}{!}{%
\begin{tabular}{ll|cccc|cccc}
\hline \hline
\multicolumn{2}{l|}{Dataset} & \multicolumn{4}{c|}{Bitcoin\_OTC} & \multicolumn{4}{c}{Bitcoin\_Alpha} \\ \hline
\multicolumn{2}{l|}{Noise (\%)} & 0 & 10 & 20 & 25 & 0 & 10 & 20 & 25 \\ \hline \hline
\multicolumn{1}{l|}{\multirow{2}{*}{SGCN}} & AUC & 84.56 & 78.43 & 74.33 & 69.65 & 84.30 & 75.49 & 71.57 & 69.57 \\
\multicolumn{1}{l|}{} & F1 & 94.17 & 81.95 & 78.56 & 73.48 & 94.43 & 82.58 & 76.21 & 73.34 \\ \hdashline
\multicolumn{1}{l|}{\multirow{2}{*}{RSGNN {\tiny(SGCN)}}} & AUC & 85.01 & 82.00 & 77.77 & 74.66 & 83.47 & 77.68 & 72.15 & 70.82 \\
\multicolumn{1}{l|}{} & F1 & 93.69 & 89.96 & 84.96 & 80.60 & 94.57 & 88.11 & 85.25 & 83.36 \\ \hdashline
\multicolumn{1}{l|}{\multirow{2}{*}{LRWSB {\tiny(SGCN)}}} & AUC & 86.11 & 81.98 & 77.92 & 75.04 & 84.74 & 77.39 & 72.48 & 70.60 \\
\multicolumn{1}{l|}{} & F1 & 94.39 & 90.03 & 85.61 & 82.42 & 94.62 & 88.57 & 85.33 & 83.18 \\ \hdashline
\multicolumn{1}{l|}{\multirow{2}{*}{RIDGE {\tiny(SGCN)}}} & AUC & 86.51 & 82.48 & 78.39 & 76.57 & 85.98 & 79.57 & 75.90 & 73.36 \\
\multicolumn{1}{l|}{} & F1 & 94.75 & 91.71 & 87.97 & 86.05 & 95.18 & 90.01 & 87.01 & 85.41 \\ \hdashline
\multicolumn{1}{l|}{\multirow{2}{*}{\textbf{\framework} {\tiny(SGCN)}}} & AUC & \textbf{87.96} & \textbf{82.87} & \textbf{79.36} & \textbf{76.73} & \textbf{86.32} & \textbf{79.89} & \textbf{76.45} & \textbf{73.84} \\
\multicolumn{1}{l|}{} & F1 & \textbf{95.33} & \textbf{91.89} & \textbf{88.74} & \textbf{86.68} & \textbf{95.87} & \textbf{91.13} & \textbf{88.45} & \textbf{86.73} \\ \hline
\multicolumn{1}{l|}{\multirow{2}{*}{SNEA}} & AUC & 86.10 & 77.32 & 71.72 & 68.32 & 85.10 & 74.92 & 70.37 & 67.32 \\
\multicolumn{1}{l|}{} & F1 & 91.42 & 86.95 & 75.81 & 71.31 & 92.45 & 81.33 & 74.22 & 71.25 \\ \hdashline
\multicolumn{1}{l|}{\multirow{2}{*}{RSGNN {\tiny(SNEA)}}} & AUC & 87.32 & 80.32 & 75.69 & 73.26 & 83.47 & 78.27 & 72.69 & 70.33 \\
\multicolumn{1}{l|}{} & F1 & 92.35 & 89.21 & 83.26 & 80.20 & 93.34 & 86.23 & 83.24 & 80.32 \\ \hdashline
\multicolumn{1}{l|}{\multirow{2}{*}{LRWSB {\tiny(SNEA)}}} & AUC & 86.97 & 79.78 & 75.86 & 74.03 & 84.67 & 77.92 & 73.27 & 69.90 \\
\multicolumn{1}{l|}{} & F1 & 93.13 & 89.41 & 83.85 & 81.33 & 93.73 & 86.55 & 83.63 & 80.06 \\ \hdashline
\multicolumn{1}{l|}{\multirow{2}{*}{RIDGE {\tiny(SNEA)}}} & AUC & 87.19 & 81.96 & 77.31 & 75.68 & 85.42 & 79.66 & 75.23 & 72.20 \\
\multicolumn{1}{l|}{} & F1 & 94.23 & 90.53 & 86.84 & 84.20 & 93.56 & 88.21 & 87.20 & 85.29 \\ \hdashline
\multicolumn{1}{l|}{\multirow{2}{*}{\textbf{\framework} {\tiny(SNEA)}}} & AUC & \textbf{88.09} & \textbf{82.84} & \textbf{77.73} & \textbf{75.91} & \textbf{86.18} & \textbf{80.91} & \textbf{77.58} & \textbf{73.48} \\
\multicolumn{1}{l|}{} & F1 & \textbf{95.54} & \textbf{91.09} & \textbf{86.91} & \textbf{84.38} & \textbf{94.82} & \textbf{90.39} & \textbf{87.52} & \textbf{85.69} \\ \hline \hline
\end{tabular}%
}
\vspace{-5pt}
\caption{\textbf{\framework~variants with different backbones.} \textbf{Bold} means the best performance within the same backbone. Std. is omitted for simplicity. F1 is abbreviation of Binary-F1.}
\label{tab:backbones}
\vspace{-15pt}
\end{table}

\noindent \textbf{Results.}
The results of \framework~and the baselines under various levels of random noise are shown in Table~\ref{tab:main_result}. 
We primarily report Binary-F1 for comparison, as it sufficiently captures the performance differences across methods and effectively highlights the superiority of our approach.
Several observations can be derived from the results. \emph{First}, compared to our basic signed graph encoder (i.e., SGCN), \framework~exhibits significant performance improvement, revealing the effectiveness of structural entropy in signed graph structure optimization. Specifically, \framework~effectively mitigates the adverse effects of noise, yielding a performance gain ranging from 6.79\% to 13.39\% compared to SGCN.
\emph{Second}, although our method does not exhibit superior performance when tested on the original dataset, \framework~outperforms RSGNN, LRWSB and RIDGE in the category of robust SGNNs.
\emph{Third}, strong robustness of \framework~can be observed when the link signs are flipped with the introduction of random noise, confirming the design of our method in explicitly denoising the structure. 
In summary, these results highlight the robustness of our structural entropy-based framework, consistently delivering improved performance in noisy environments. Visualization comparisons among robust SGNNs are shown in Sec.~\ref{sec:visualization}.

\noindent \textbf{Collaboration with different backbones.}
In light of our design, \framework~has great potential to enhance the robustness of various signed graph encoders. Here, we further investigate the collaborative ability of \framework~with other SGNNs, including SGCN~\cite{derr2018signed} and SNEA~\cite{li2020learning}. 
To comprehensively reveal the superiority of our method working with various SGNNs, Table~\ref{tab:backbones} shows the average AUC and Binary-F1 of \framework~on link sign prediction. Additional collaboration experiments can be found in Table~\ref{tab:backbones_all} 
of Appendix~\ref{sec:backbones_all}. 
As can be seen, \framework~consistently enhances performance compared to the basic encoder when faced with various noises. 
In light of this superior compatibility, investigating which specific SGNN architectures could the benefit most implies huge potential of our work in further noise combating.
Furthermore, although other robust SGNNs exhibit robustness in mitigating noise, \framework~consistently delivers substantial performance improvements across a wide range of scenarios, from noise-free environments to those with high levels of noise.
In summary, through structural entropy guided structure refinement, \framework~not only shows significant robustness in noisy environments but also demonstrates strong capabilities in signed graph representation learning.

\begin{table}[!tp]
\centering
\resizebox{\linewidth}{!}{%
\begin{tabular}{ll|cccc|cccc}
\hline \hline
\multicolumn{2}{l|}{Dataset} & \multicolumn{4}{c|}{Bitcoin\_OTC} & \multicolumn{4}{c}{Bitcoin\_Alpha} \\ \hline
\multicolumn{2}{l|}{Noise (\%)} & 0 & 10 & 20 & 25 & 0 & 10 & 20 & 25 \\ \hline

\multicolumn{1}{l|}{\multirow{2}{*}{\framework}} & AUC & 87.96 & 82.87 & 79.36 & 76.73 & 86.32 & 79.89 & 76.45 & 73.84 \\
\multicolumn{1}{l|}{} & F1 & 95.33 & 91.89 & 88.74 & 86.68 & 95.87 & 91.13 & 88.45 & 86.73 \\ \hline

\multicolumn{1}{l|}{\multirow{2}{*}{\texttt{w/o~LCM}}} & AUC & 86.71 & 80.86 & 77.54 & 73.39 & 84.74 & 76.78 & 72.69 & 70.33 \\
\multicolumn{1}{l|}{} & F1 & 93.86 & 88.45 & 85.13 & 82.77 & 94.79 & 87.48 & 85.45 & 83.63 \\ \hline

\multicolumn{1}{l|}{\multirow{2}{*}{\S3.3\texttt{r/RBBT}}} & AUC & 84.56 & 78.06 & 72.97 & 68.02 & 84.16 & 75.12 & 70.95 & 67.68 \\
\multicolumn{1}{l|}{} & F1 & 93.05 & 80.69 & 76.76 & 72.49 & 93.46 & 82.24 & 75.33 & 70.55 \\ \hline

\multicolumn{1}{l|}{\multirow{2}{*}{\S3.3\texttt{r/SPM}}} & AUC & 85.48 & 77.74 & 72.84 & 70.73 & 86.04 & 81.82 & 77.49 & 73.99 \\
\multicolumn{1}{l|}{} & F1 & 95.15 & 89.01 & 85.04 & 83.34 & 94.34 & 90.17 & 85.58 & 82.79 \\ \hline 

\multicolumn{1}{l|}{\multirow{2}{*}{\S3.4\texttt{r/RandSamp}}} & AUC & 85.44 & 76.08 & 72.35 & 70.70 & 85.14 & 80.40 & 75.68 & 71.95 \\
\multicolumn{1}{l|}{} & F1 & 94.66 & 88.38 & 82.97 & 80.79 & 94.32 & 89.22 & 83.11 & 79.70 \\ \hline \hline
\end{tabular}
}
\vspace{-5pt}
\caption{\textbf{Ablation study.} \texttt{w/o~LCM} indicates the removal of latent connection mining. \S3.3\texttt{r/RBBT} denotes the use of a randomly constructed balanced binary tree in place of the entropy-guided encoding tree. \S3.3\texttt{r/SPM} corresponds to constructing the encoding tree using spectral clustering instead of structural entropy minimization. \S3.4\texttt{r/RandSamp} shows \S3.4 via random node-pair sampling rather than uncertainty-aware probability. Ablations on all datasets are provided in Sec.~\ref{sec-app:ablation_study}.}
\label{tab:ablation}
\vspace{-15pt}
\end{table}

\noindent \textbf{Effectiveness of latent connection mining.}
An ablation study on the effectiveness of \S\ref{sec:step1} was conducted. Specifically, we bypassed the latent connection mining stage and directly input the positive and negative unsigned subgraphs derived from the original signed graph into Algorithm~\ref{code:coding_tree} for essential structure decoding. The row labeled \texttt{w/o LCM} in Table\ref{tab:ablation} demonstrates a significant performance drop compared to the full design of \framework, confirming the effectiveness of latent connection mining in structure optimization.

\noindent \textbf{Effectiveness of essential structure decoding.} 
To assess the effectiveness of Algorithm 2 for essential structure decoding, we conduct ablation studies by replacing the entropy-guided encoding tree with a randomly constructed balanced binary tree (RBBT) of height two. Additionally, we examine the impact of substituting our decoding module with the spectral clustering (i.e., SPM~\cite{pmlr-v97-mercado19a}). As reported in the rows \S3.3\texttt{r/RBBT} and \S3.3\texttt{r/SPM} of Table~\ref{tab:ablation}, removing the guidance of structural entropy, either by relying on a random tree or using spectral clustering, significantly impairs the structure refinement process, leading to noticeable degradation under both clean and noisy settings.

\begin{table}[!tp]
\centering
\resizebox{\linewidth}{!}{%
\begin{tabular}{l|l|cccc|cccc} 
\hline \hline
\multicolumn{2}{l|}{Dataset} & \multicolumn{4}{c|}{Bitcoin\_OTC} & \multicolumn{4}{c}{Bitcoin\_Alpha} \\ 
\hline
\multicolumn{2}{l|}{Noise(\%)} & 5 & 10 & 15 & 20 & 5 & 10 & 15 & 20 \\ 
\hline \hline
\multirow{2}{*}{SGCL} & AUC & 84.54 & 80.95 & 78.22 & 74.02 & 80.78 & 76.19 & 72.52 & 69.14 \\
 & F1 & 94.44 & 91.97 & 89.43 & 86.62 & 93.55 & 91.72 & 90.05 & 87.34 \\ 
\hline
\multirow{2}{*}{BA-SGCL} & AUC & 87.78 & 84.72 & 81.38 & 79.22 & 84.65 & 79.92 & 77.12 & 74.74 \\
 & F1 & 95.74 & 91.85 & 88.93 & 86.33 & 96.23 & 94.58 & 91.63 & 88.05 \\ 
\hline
\multirow{2}{*}{RSGNN} & AUC & 79.58 & 74.57 & 69.27 & 66.07 & 74.59 & 70.68 & 61.94 & 60.22 \\
 & F1 & 87.64 & 81.55 & 79.05 & 76.22 & 85.36 & 79.87 & 78.65 & 76.34 \\ 
\hline
\multirow{2}{*}{RIDGE} & AUC & 89.12 & 86.25 & 83.15 & 81.05 & 86.34 & 81.52 & 78.95 & 76.82 \\
 & F1 & 96.15 & 92.54 & 90.12 & 87.85 & 96.75 & 95.24 & 92.45 & 89.26 \\ 
\hline
\multirow{2}{*}{\framework} & AUC & \textbf{89.74} & \textbf{86.93} & \textbf{84.12} & \textbf{81.90} & \textbf{87.18} & \textbf{82.03} & \textbf{79.67} & \textbf{77.80} \\
 & F1 & \textbf{96.71} & \textbf{93.25} & \textbf{90.95} & \textbf{88.72} & \textbf{97.49} & \textbf{95.90} & \textbf{93.29} & \textbf{89.83} \\
\hline \hline
\end{tabular}
}

\vspace{-5pt}
\caption{Results of \framework along with baselines under adversarial noise. \textbf{Bold} indicates the best performance. Std. is
omitted for simplicity. F1 is the abbreviation of Binary-F1.}
\label{tab:ad_results_part}
\vspace{-15pt}
\end{table}

\noindent \textbf{Effectiveness of uncertainty-aware structure optimization.} 
To further assess the effectiveness of the proposed uncertainty-aware structure optimization, we modify the third step of edge connectivity recovery by replacing the entropy-guided sampling with a random node-pair sampling strategy, applied at the leaf level of the encoding tree. As reported in the row labeled \S3.3\texttt{r/RandSamp} in Table~\ref{tab:ablation}, this randomized structure reconstruction results in a substantial performance degradation, highlighting the pivotal role of structural entropy in guiding effective structure refinement.

\noindent \textbf{Adversarial Noise.}
Beyond random noise, we further evaluate the robustness of \framework under adversarial noise~\cite{zhou2024black}.
For a fair comparison, we follow the evaluation protocol of BA-SGCL~\cite{zhou2024adversarially} and apply 5\%–20\% adversarial perturbations.
The detailed experimental setup and complete results are provided in Appendix~\ref{sec:adv_noise}.
Table~\ref{tab:ad_results_part} shows that \framework achieves superior performance, demonstrating strong resilience not only to random perturbations but also to targeted structural attacks.

\begin{figure}[!tp]
  \centering
  \begin{minipage}{0.49\linewidth}
    \centering
    \includegraphics[width=\linewidth]{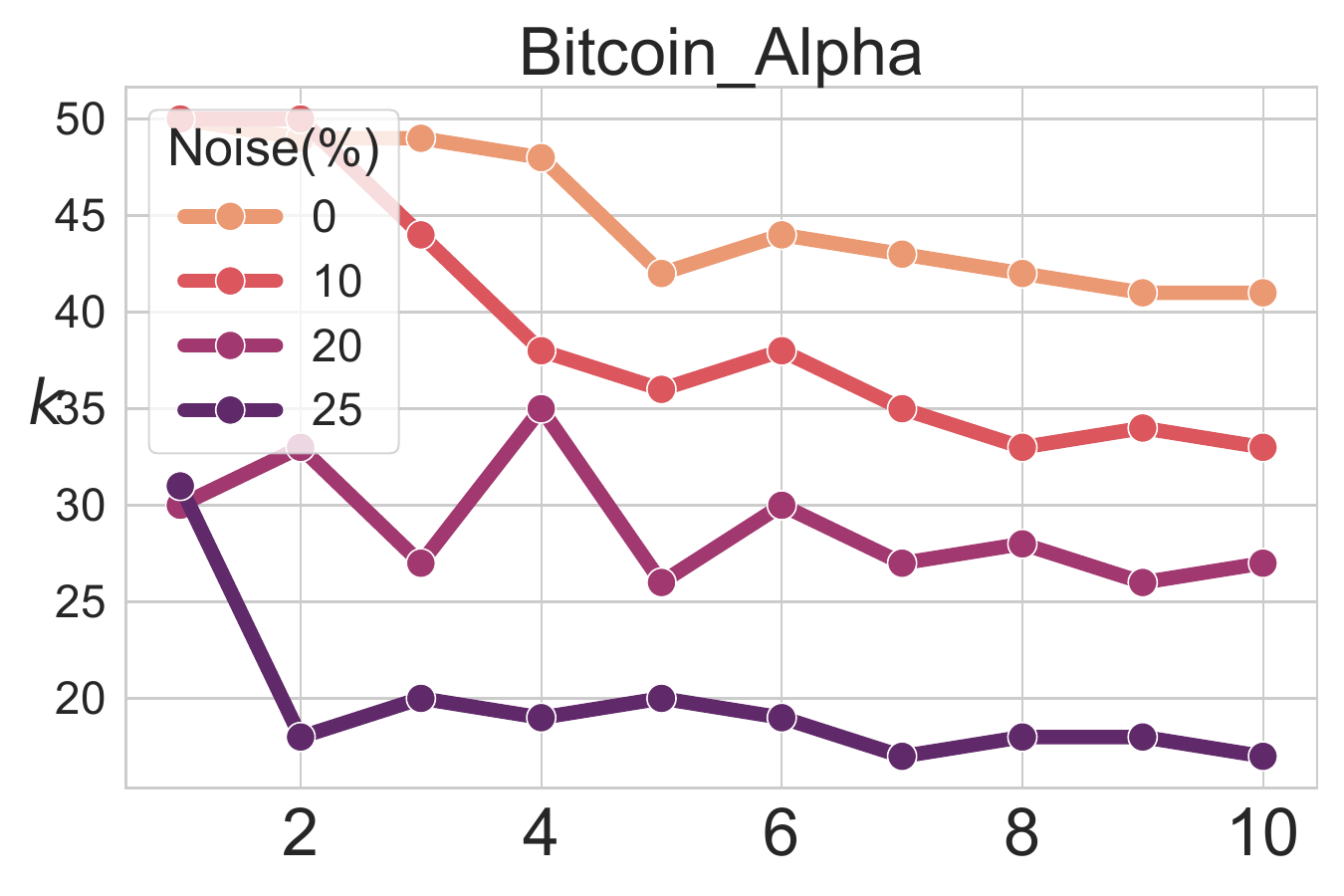}
    \vspace{-18pt}
    \caption{$k$ selection.}
    \label{fig:k_select}
  \end{minipage}
  \hfill
  \begin{minipage}{0.49\linewidth}
    \centering
    \includegraphics[width=\linewidth]{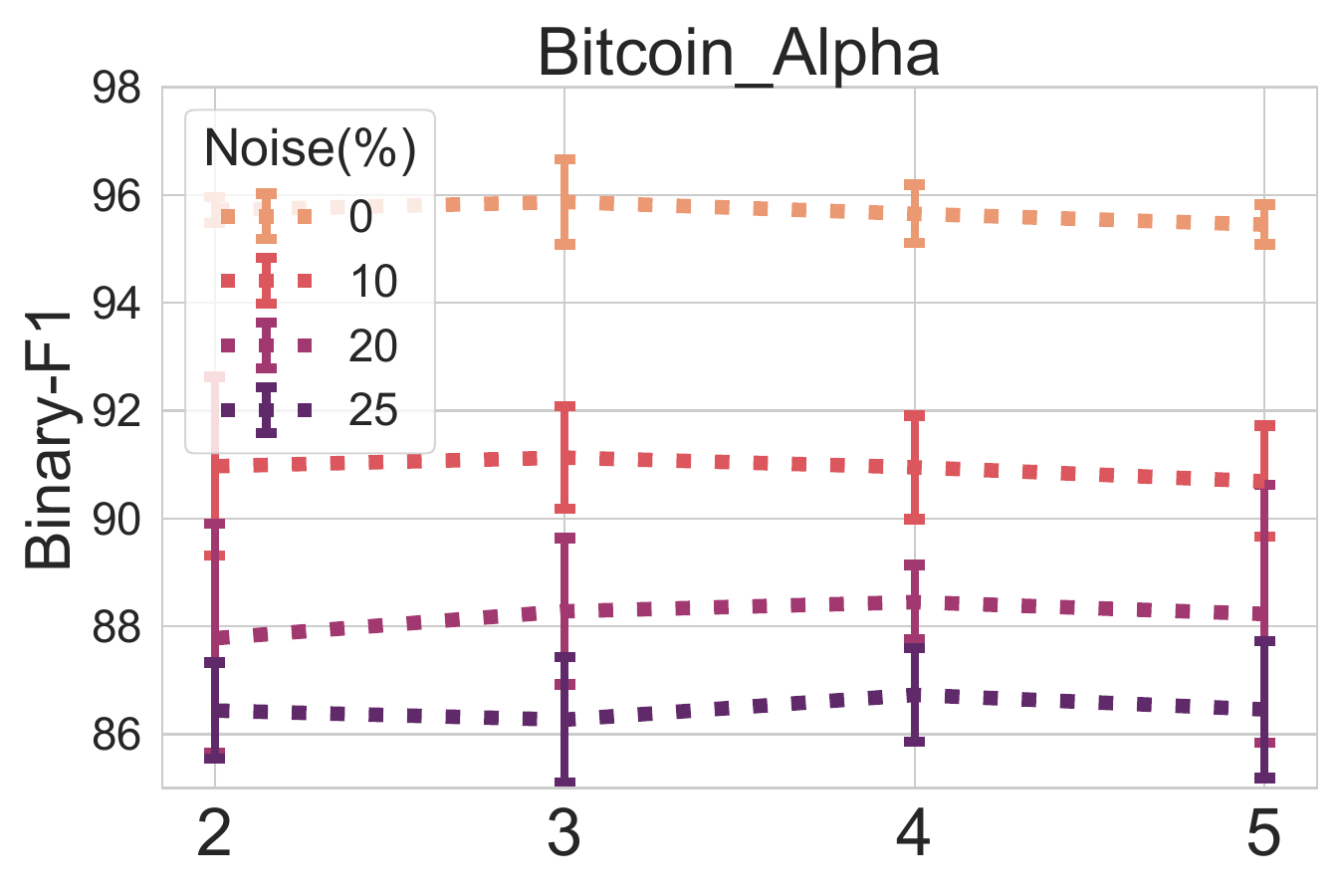}
    \vspace{-18pt}
    \caption{$K$ sensitivity.}
    \label{fig:tree_K}
  \end{minipage}
  \vspace{-13pt}
\end{figure}

\noindent \textbf{Effectiveness of $k$ selection.} 
Here, we further evaluate the effectiveness of the one-dimensional structural entropy-guided $k$ selection in latent connection mining. Fig.~\ref{fig:k_select} shows the selected parameter $k$ for positive neighbors in each iteration of \framework. 
Complete dynamics are shown in Appendix~\ref{sec:app_k_select_full}. 
Notably, we do not present the $k$ selection for negative neighbors because $k$ is always selected as 2, which complies with the sparsity of the input graph in negative connections (refer to Table~\ref{tab:data-des}).
For positive connections, as the iterative optimization proceeds, the optimal parameter $k$ converges to a certain range, indicating that the information-optimized structure has been found and this information-sufficient structure can be obtained without redundantly adding edges. Moreover, as the noise increases, the converged $k$ value decreases, because the introduction of randomness via link sign flipping leads to the elimination of essential information, further revealing the ability of structural entropy in essential information measurement.

\noindent \textbf{Hyperparameter analysis w.r.t. $K$.}
We evaluate the impact of encoding tree height $K$ on model robustness.
As shown in Fig.~\ref{fig:tree_K}, \framework exhibits strong robustness across varying encoding tree heights.
Appendix~\ref{sec:app_tree_height} shows the full analysis. 
Notably, the optimal $K$ increases with the level of noise. This increase may be due to noise necessitating a finer-grained node partition to accurately separate node relationships. In contrast, when noise levels are lower, a coarser division is sufficient for identifying node correlations.

\begin{figure}[!tp]
  \centering
  \begin{minipage}{0.49\linewidth}
    \centering
    \includegraphics[width=\linewidth]{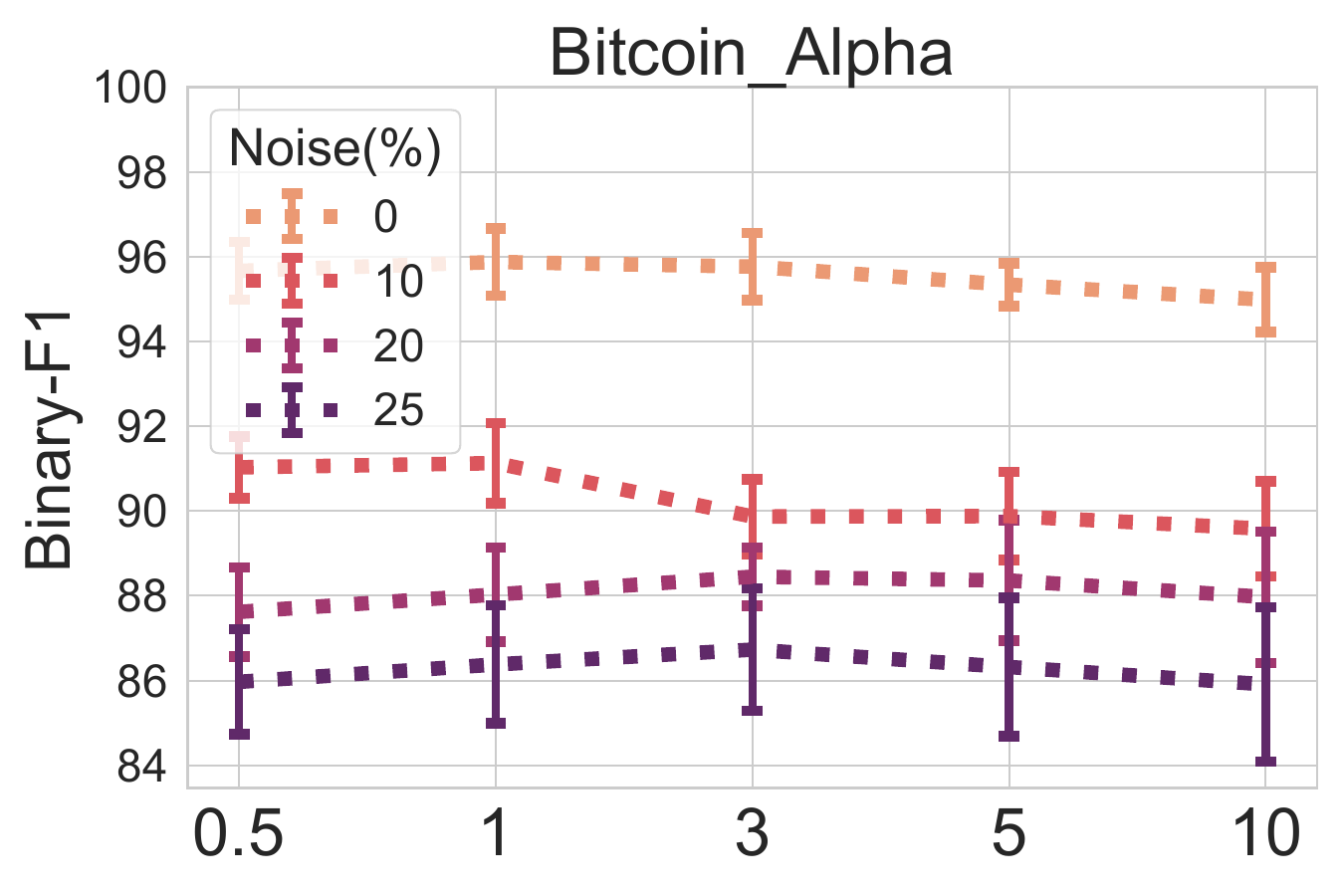}
    \vspace{-18pt}
    \caption{$\eta$ sensitivity.}
    \label{fig:eta_alpha}
  \end{minipage}
  \hfill
  \begin{minipage}{0.49\linewidth}
    \includegraphics[width=\linewidth]{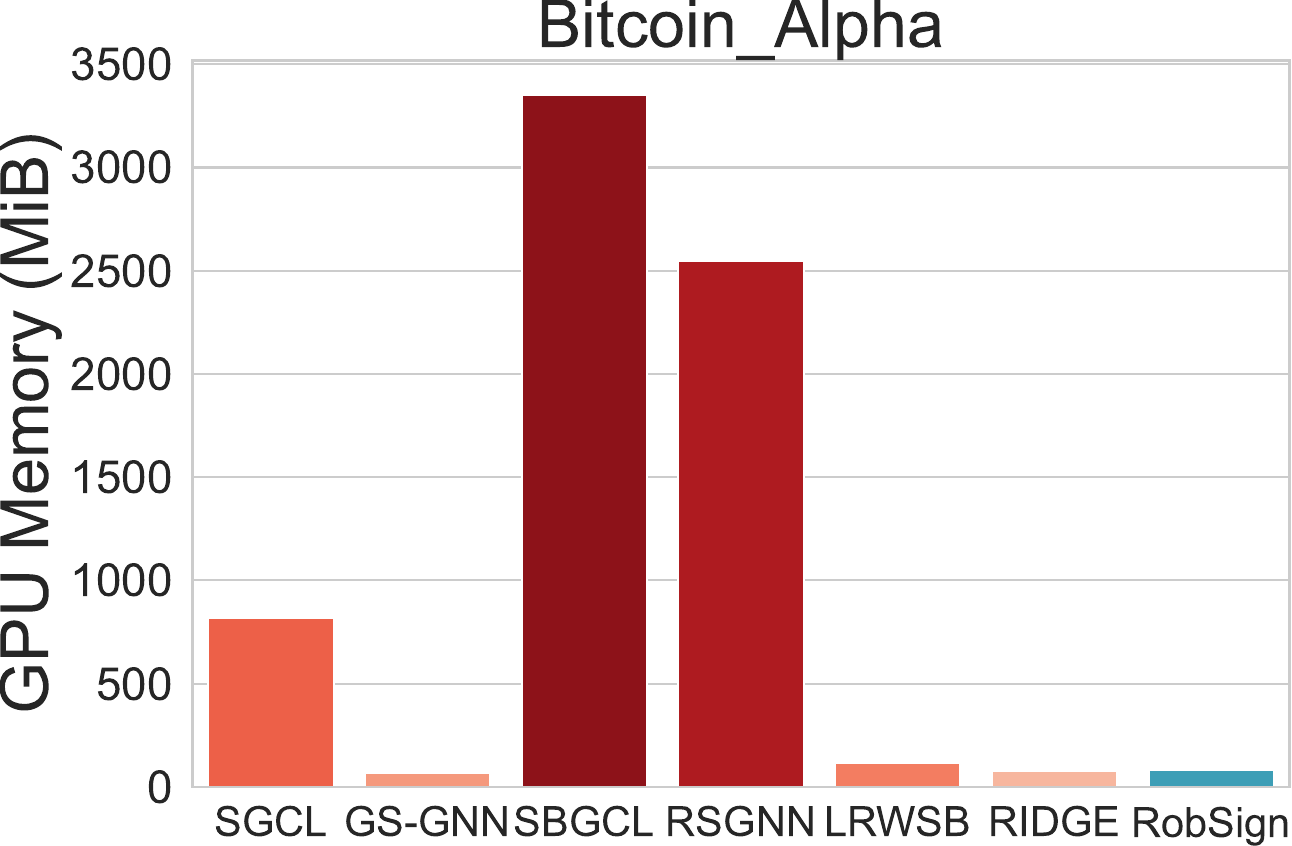}
    \vspace{-18pt}
    \caption{GPU usage.}
    \label{fig:gpu_memory_baseline}
  \end{minipage}
  \vspace{-15pt}
\end{figure}

\noindent \textbf{Hyperparameter analysis w.r.t. $\eta$.}
As introduced in \S\ref{sec:step3}, the hyperparameter $\eta$ controls the number of sampled links in the reconstructed graph. 
Here, we conduct a deep analysis regarding the sensitivity on $\eta$.
As shown in Fig.~\ref{fig:eta_alpha}, the optimal value of $\eta$ increases with the level of noise, mirroring the trend observed for the encoding tree height $K$. This pattern suggests that, under higher noise levels, a larger pool of potential connections is beneficial for identifying essential links, thereby enhancing structure robustness. 
Appendix~\ref{sec:app_eta} shows the full analysis.

\noindent \textbf{GPU memory usage comparison.}
Besides the superior performance of our method in learning robust representation for link sign prediction, Fig.~\ref{fig:gpu_memory_baseline} further reveals the GPU memory usage when training on Bitcoin-Alpha. 
\framework consistently outperforms robust baselines in terms of memory usage. 
This suggests that the improved robustness of \framework is achieved through information-guided structure refinement rather than increased memory consumption.
More detailed analysis on computational usage is deferred to Appendix~\ref{sec:effi} and~\ref{sec:scalability}.

\section{Conclusion}
In this work, we focus on explicitly extracting essential structures for robust signed graph learning. We introduce a novel framework, \framework. Unlike methods that implicitly learn the graph structure through underlying properties, we explicitly optimize the graph structure under the guidance of structural entropy. Specifically, we first identify latent connections to enhance the original graph from both positive and negative perspectives. Next, we generate an encoding tree via structural entropy minimization, designed to reduce structural uncertainty and noise inherent in the topology. Finally, based on the distribution derived from node structural entropy, the optimized structure is obtained through an uncertainty-aware sampling strategy. Extensive experiments are performed and superior performance reveals the effectiveness and robustness of our method in link sign prediction.
Beyond the empirical study, a formal axiomatic extension of structural entropy that natively handles signed graphs remains a promising direction for future work.


\section*{Acknowledgments}
This work is supported by NSFC (Grant Nos. T2588101, U25B2070 and 62336003), the Beijing Natural Science Foundation (Z230001), the CCSE project (SKLCCSE-2026ZX-07), and the Academic Excellence Foundation of BUAA for PhD Students.

\bibliography{references}

\clearpage
\setlength{\floatsep}{8pt plus 1pt minus 1pt}
\setlength{\textfloatsep}{8pt plus 1pt minus 2pt}
\setlength{\dblfloatsep}{8pt plus 1pt minus 1pt}
\setlength{\dbltextfloatsep}{8pt plus 1pt minus 2pt}
\makeatletter
\setlength{\@fptop}{0pt}
\setlength{\@fpsep}{8pt plus 1pt minus 1pt}
\setlength{\@fpbot}{0pt plus 1fil}
\setlength{\@dblfptop}{0pt}
\setlength{\@dblfpsep}{8pt plus 1pt minus 1pt}
\setlength{\@dblfpbot}{0pt plus 1fil}
\makeatother

\appendix

\section*{Appendix Overview}
\label{sec:appendix}

\begin{itemize}[leftmargin=1.5em]
  \item \textbf{\ref{sec:app_related}. Related Work} \dotfill \pageref{sec:app_related}
  
  \item \textbf{\ref{sec:app_notation_table}. Notation Table} \dotfill \pageref{sec:app_notation_table}
  
  \item \textbf{\ref{sec:task_com}. Task Comparison} \dotfill \pageref{sec:task_com}
  
  \item \textbf{\ref{sec:encoding_tree}. Encoding Tree} \dotfill \pageref{sec:encoding_tree}

  \item \textbf{\ref{sec:app_theorems}. Auxiliary Analysis} \dotfill \pageref{sec:app_theorems}
  \begin{itemize}[leftmargin=1.2em, itemsep=5pt]
      \item[$\cdot$] \textit{\ref{sec:correlation_ecu_cos}. Correlation Between Euclidean and Cosine Similarity} \dotfill \pageref{sec:correlation_ecu_cos}
      \item[$\cdot$] \textit{\ref{app:hybrid_entropy}. Hybrid Weighting and Robustness of Structural Entropy} \dotfill \pageref{app:hybrid_entropy}
  \end{itemize}

  \item \textbf{\ref{sec:algo_coding_tree}. Supplementary Methodology} \dotfill \pageref{sec:algo_coding_tree}
  \begin{itemize}[leftmargin=1.2em, itemsep=5pt]
      \item[$\cdot$] \textit{\ref{sec:algo_coding_tree}. Algorithm for Essential Structure Decoding} \dotfill \pageref{sec:algo_coding_tree}
      \item[$\cdot$] \textit{\ref{sec:signed_graph_se_discussion}. Essential Structure Decoding for Signed Graphs} \dotfill \pageref{sec:signed_graph_se_discussion}
      \item[$\cdot$] \textit{\ref{sec:algo_selsp}. Training Algorithm of \framework} \dotfill \pageref{sec:algo_selsp}
  \end{itemize}

  \item \textbf{\ref{sec:experiment_setup}. Detailed Experimental Setup} \dotfill \pageref{sec:experiment_setup}
  \begin{itemize}[leftmargin=1.2em, itemsep=5pt]
      \item[$\cdot$] \textit{\ref{sec:app_data}. Summary of Datasets} \dotfill \pageref{sec:app_data}
      \item[$\cdot$] \textit{\ref{sec:app_baseline}. Detailed Information for Baselines} \dotfill \pageref{sec:app_baseline}
      \item[$\cdot$] \textit{\ref{app:complexity_comp}. Runtime Complexity Comparison Among Robust SGNNs} \dotfill \pageref{app:complexity_comp}
      \item[$\cdot$] \textit{\ref{sec:experiment_env}. Experiment Environment} \dotfill \pageref{sec:experiment_env}
  \end{itemize}

  \item \textbf{\ref{sec:more_experiment}. Additional Experiments and Analysis} \dotfill \pageref{sec:more_experiment}
  \begin{itemize}[leftmargin=1.2em, itemsep=5pt]
      \item[$\cdot$] \textit{\ref{sec:backbones_all}. Variants with Different Backbones} \dotfill \pageref{sec:backbones_all}
      \item[$\cdot$] \textit{\ref{sec-app:ablation_study}. Ablation Study} \dotfill \pageref{sec-app:ablation_study}
      \item[$\cdot$] \textit{\ref{sec:adv_noise}. Adversarial Noise} \dotfill \pageref{sec:adv_noise}
      \item[$\cdot$] \textit{\ref{sec:app_edge_add_del}. Random Edge Addition/Deletion Noise} \dotfill \pageref{sec:app_edge_add_del}
      \item[$\cdot$] \textit{\ref{sec:app_k_select_full}. $k$ Selection} \dotfill \pageref{sec:app_k_select_full}
      \item[$\cdot$] \textit{\ref{sec:app_tree_height}. Hyperparameter Analysis w.r.t. Encoding Tree Height $K$} \dotfill \pageref{sec:app_tree_height}
      \item[$\cdot$] \textit{\ref{sec:app_eta}. Hyperparameter Analysis w.r.t. Sampling Ratio $\eta$} \dotfill \pageref{sec:app_eta}
      \item[$\cdot$] \textit{\ref{sec:effi}. Computational Resource Analysis} \dotfill \pageref{sec:effi}
      \item[$\cdot$] \textit{\ref{sec:scalability}. Scalability} \dotfill \pageref{sec:scalability}
      \item[$\cdot$] \textit{\ref{sec:visualization}. Visualization} \dotfill \pageref{sec:visualization}
  \end{itemize}
\end{itemize}

\newpage

\setcounter{table}{0}
\setcounter{figure}{0}
\renewcommand{\thetable}{A.\arabic{table}}
\renewcommand{\thefigure}{A.\arabic{figure}}

\section{Related Work}
\label{sec:app_related}
This section surveys three lines of literature that frame our contribution: signed graph representation learning, graph structure learning, and structural entropy with its uses in graph machine learning.

\noindent \textbf{Signed graph representation learning.} Early signed graph models build on the signed Laplacian and its spectrum~\cite{hou2003laplacian} or on low-rank matrix factorization~\cite{hsieh2012low}, capturing global polarity patterns at the cost of strong global assumptions. The dominant modern paradigm instead leans on \emph{balance theory} and its derivatives to prescribe how positive and negative ties should propagate. Random-walk encoders such as SIDE~\cite{kim2018side} and SIGNET~\cite{islam2018signet} preserve balance during walk traversal, while SGCN~\cite{derr2018signed} translates balance into the GCN message-passing rule. Attention-based variants like SiGAT~\cite{huang2019signed} and SNEA~\cite{li2020learning} additionally weight positive/negative neighbors with learned importance, drawing from the GAT family~\cite{velivckovic2018graph}. More recent designs question the universal applicability of balance theory: SLGNN~\cite{li2023signed} adds Laplacian regularization to mitigate its rigidity, GS-GNN~\cite{liu2021signed} generalizes from two communities to $k$-group theory, and SGCL~\cite{shu2021sgcl} introduces graph augmentations under a contrastive objective and informally claims robustness. A common thread, however, is that all of the above presuppose access to a clean topology. Their effectiveness erodes whenever the input graph itself is noisy or partially corrupted, which is precisely the regime our work targets.

\noindent \textbf{Graph structure learning (GSL).} Robust GNN training has produced two broad GSL strategies. The first treats the adjacency matrix as a learnable object: IDGL~\cite{chen2020iterative} updates edge weights from embedding similarities, Pro-GNN~\cite{jin2020graph} co-optimizes a structure parameter alongside the encoder, and GEN~\cite{wang2021graph} reconstructs the graph via a stochastic block prior. The second injects information-theoretic principles: \cite{duan2024structural} build a multi-view GSL pipeline guided by structural information theory, and CoGSL~\cite{liu2022compact} retains a minimal sufficient structure through mutual information bottlenecks. Despite the success of GSL techniques in robust GNN learning, a key limitation of general graph robustness methods for signed graphs lies in \textit{determining the correct polarity (positive or negative) of the derived edges}. Unlike unsigned settings, where only connectivity is updated, signed graph learning requires explicit and reliable sign assignment, and mislabeling these signs can severely distort message passing.

Recently, several works have focused on the signed graph domain. In line with robust GNN methodologies, RSGNN~\cite{zhang2023rsgnn} is a pioneering approach for signed graph denoising, aligning the GSL process with three empirical properties. However, this implicit structural learning strategy often compromises model performance, highlighting the need for approaches that explicitly denoise the structure. Furthermore, inspired by the graph information bottleneck, RIDGE~\cite{wu2025toward} aims to achieve robust signed learning through denoising both the target and input spaces. Nevertheless, its performance is limited because it only removes noisy edges without recovering the underlying clean topology.

\begin{table}[!tp]
\centering
\resizebox{\linewidth}{!}{
\begin{tabular}{c|p{0.72\linewidth}}
\hline \hline
\textbf{Notation} & \textbf{Description} \\
\hline \hline

$\mathcal{G}=\{\mathcal{U}, \mathcal{E}^+, \mathcal{E}^-\}$ 
& Signed graph with node set $\mathcal{U}$, positive edge set $\mathcal{E}^+$, and negative edge set $\mathcal{E}^-$. \\ \hline

$\mathcal{U}=\{u_i\}_{i=1}^n$ 
& Set of $n$ nodes in the signed graph. \\ \hline

$\mathcal{E}=\mathcal{E}^+ \cup \mathcal{E}^-$ 
& Complete edge set of the signed graph. \\ \hline

$A \in \{-1,0,1\}^{n \times n}$ 
& Adjacency matrix of the signed graph ($1$: positive edge, $-1$: negative edge, $0$: no edge). \\ \hline

$X$ 
& Input node feature matrix (initialized via Truncated-SVD). \\ \hline

$Y$ 
& Edge sign labels derived from the adjacency matrix. \\ \hline

$\gamma$ 
& Noise ratio, i.e., proportion of edges whose signs are flipped. \\ \hline

$\tilde{\mathcal{G}}, \tilde{A}, \tilde{X}, \tilde{Y}$ 
& Noisy signed graph, adjacency matrix, node features, and edge labels. \\ \hline

$f_{\mathrm{sgnn}}(\cdot)$ 
& Signed graph neural network (SGNN) encoder. \\ \hline

$H \in \mathbb{R}^{n \times d}$ 
& Learned node embedding matrix, where $d$ is the embedding dimension. \\ \hline

$h_i$ 
& Embedding vector of node $u_i$. \\ \hline

$\mathrm{CosDist}(h_i,h_j)$ 
& Cosine distance between node embeddings $h_i$ and $h_j$. \\ \hline

$k$ 
& Number of nearest neighbors used in latent connection mining. \\ \hline

$\mathcal{G}_{knn}^+, \mathcal{G}_{knn}^-$ 
& Positive and negative $k$-NN graphs constructed from the latent space. \\ \hline

$\mathcal{G}_f=\{\mathcal{U}, \mathcal{E}_f^+, \mathcal{E}_f^-\}$ 
& Information-enriched graph after latent connection mining. \\ \hline

$\omega_{ij}$ 
& Reweighted edge weight between nodes $u_i$ and $u_j$ based on cosine similarity. \\ \hline

$\epsilon$ 
& Small modification factor added to edge weights to enhance entropy sensitivity. \\ \hline

$\mathcal{T}$ 
& Encoding tree of the graph used for structural entropy minimization. \\ \hline

$u_r$ 
& Root node of the encoding tree $\mathcal{T}$. \\ \hline

$u_\tau$ 
& A (non-root) node in the encoding tree representing a vertex subset. \\ \hline

$K$ 
& Maximum height of the encoding tree. \\ \hline

$\mathcal{H}^{\mathcal{T}}(\mathcal{G})$ 
& Structural entropy of graph $\mathcal{G}$ under encoding tree $\mathcal{T}$. \\ \hline

$\mathcal{H}^1(\mathcal{G})$ 
& One-dimensional structural entropy of graph $\mathcal{G}$. \\ \hline

$g_{u_\tau}$ 
& Sum of weights of edges crossing the partition induced by $u_\tau$. \\ \hline

$vol(\cdot)$ 
& Sum of weights of vertices within a vertex set or partition. \\ \hline

$\mathcal{H}^{\mathcal{T}}(\mathcal{G};[u_d,u_\tau))$ 
& Structural entropy accumulated along the traversal from descendant $u_d$ to ancestor $u_\tau$. \\ \hline

$\mathbb{P}(u)$ 
& Entropy-guided sampling probability assigned to node $u$ in the encoding tree. \\ \hline

$\eta$ 
& Sampling ratio controlling the density of reconstructed edges. \\ \hline

$e_{ij}$ 
& Edge between nodes $u_i$ and $u_j$. \\ \hline

\hline
\end{tabular}
}
\caption{Summary of frequently used notations in this paper.}
\label{tab:notations}
\end{table}

\begin{figure*}[!tp]
  \centering
  \begin{subfigure}{0.23\linewidth}
    \centering
    \includegraphics[width=0.8\linewidth]{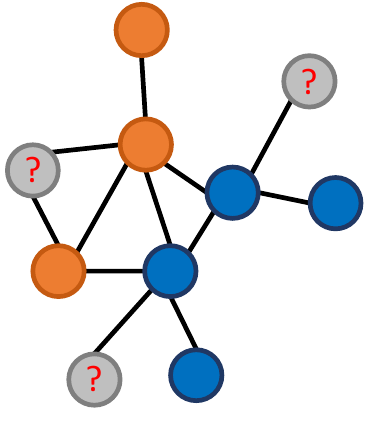}
    \caption{Node Classification.}
    \label{fig:node_cls}
  \end{subfigure}
  \begin{subfigure}{0.23\linewidth}
    \centering
    \includegraphics[width=0.8\linewidth]{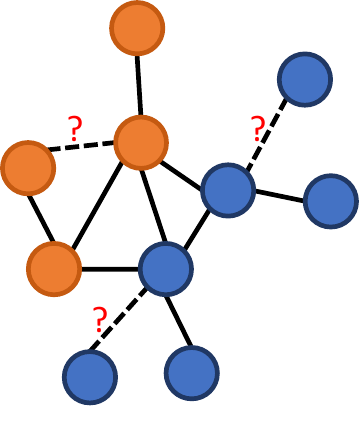}
    \caption{Link Prediction.}
    \label{fig:link_pre}
  \end{subfigure} 
  \begin{subfigure}{0.23\linewidth}
    \centering
    \includegraphics[width=0.8\linewidth]{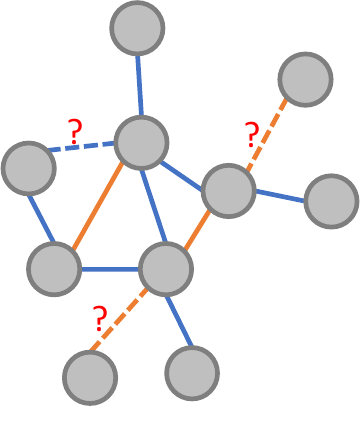}
    \caption{Link Sign Prediction.}
    \label{fig:link_sign_pre}
  \end{subfigure}
  \begin{subfigure}{0.23\linewidth}
    \centering
    \includegraphics[width=\linewidth]{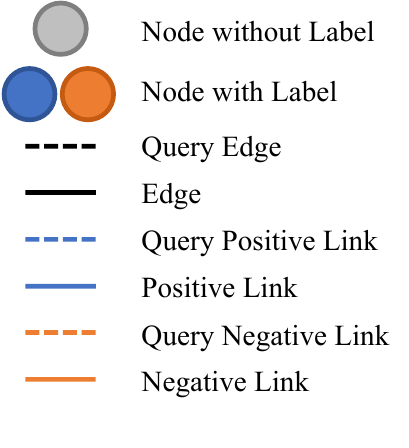}
  \end{subfigure} 
  \caption{Graph Task Comparison.}
  \label{fig:task_com}
\end{figure*}

\noindent \textbf{Structural entropy.} 
Information entropy, a fundamental concept in information theory~\cite{6773024}, measures the amount of information in unstructured data and is not well-suited for analyzing information in graphs. Traditional measures for graph information, such as Von Neumann entropy \cite{bra06} and Gibbs entropy \cite{bia09}, rely on unstructured probability distributions, often oversimplifying the graph's structure. Recently, structural entropy (SE) has been introduced to account for the inherent self-organization within graphs \cite{li2016structural}, and it has been effectively utilized in graph pooling \cite{wu2022structural}, contrastive learning \cite{wu2023sega}, dimension estimation \cite{yang2023minimum}, and text classification \cite{zhu2023hitin,zhu2024hill}. 

In particular, recent work has used SE minimization directly for large-scale community detection: CoDeSEG formulates community formation as a potential game and optimizes the two-dimensional structural entropy (2D-SE) to obtain (possibly overlapping) communities efficiently at scale~\cite{xian2025community}.
Beyond static graphs, Incre-2dSE studies SE as a dynamic measurement problem, proposing incremental maintenance of encoding trees and efficient updates of 2D-SE for evolving graphs, linking lower SE with better community partition quality over time~\cite{yang2024incremental}.
SE has also been used as a principled objective for clustering/partitioning with supervision signals: SSSE designs SE-based objectives that integrate constraints to perform semi-supervised partitioning and hierarchical clustering in a scalable and explainable manner~\cite{zeng2024scalable}.
In unsupervised graph representation learning, SE has emerged as a structure-aware learning signal: LSEnet introduces a differentiable structural-information objective and learns a partitioning tree for graph clustering without a predefined number of clusters~\cite{sun2024lsenet}, while SeBot uses SE as an uncertainty metric to optimize graph structure and subgraph granularity and then applies multi-view contrastive learning for robust representations~\cite{yang2024sebot}. SE-GSL applies SE optimization to refine unsigned topology for node classification~\cite{zou2023se}.
These precedents in unsigned graphs motivate our use of SE for signed structure optimization.


\section{Notation Table}
\label{sec:app_notation_table}
As an expansion of the notations in Sec.~2, we summarize the frequently used notations in Table~\ref{tab:notations}.

\section{Task Comparison}
\label{sec:task_com}
Fig.~\ref{fig:task_com} contrasts three canonical graph-level prediction tasks that share a graph backbone but differ in what they output and what supervision they exploit: node classification, link prediction, and link sign prediction.

\noindent \textbf{Output target.} Node classification predicts a category label for each individual vertex. Link prediction issues a binary verdict on whether a (currently unobserved) edge exists between two vertices. Link sign prediction goes one step further on edges that are already known to exist: given the connectivity, it must label the relation with a polarity (positive/negative) that captures, for example, friendship vs.\ antagonism in social networks or trust vs.\ distrust in trading platforms.

\noindent \textbf{Information demand.} The three tasks place increasingly heavy demands on the structural signal carried by the graph. Node classification can often be solved by aggregating information from a node's local neighborhood and node attributes. Link prediction forces the model to reason about pairwise relations, which already requires longer-range structural cues such as community membership or path-level statistics. Link sign prediction adds a second axis on top of this: the model must understand not only \emph{whether} two nodes are related, but also the \emph{nature} of that relation, which is governed by inter-node semantics rather than mere proximity.

\noindent \textbf{Benchmark compositions.} The benchmark suites also reflect this divergence. Standard node-classification and link-prediction datasets, such as Cora, Citeseer, and Pubmed, provide both a graph topology and rich node attributes. In contrast, the public link sign prediction benchmarks (Bitcoin\_OTC, Bitcoin\_Alpha, Epinions, Slashdot) supply only the signed topology, with no node features attached, so the entire predictive signal must be extracted from the structure itself.

\begin{figure}[!tp]
  \centering
  \begin{subfigure}{\linewidth}
    \centering
    \includegraphics[width=0.4\linewidth]{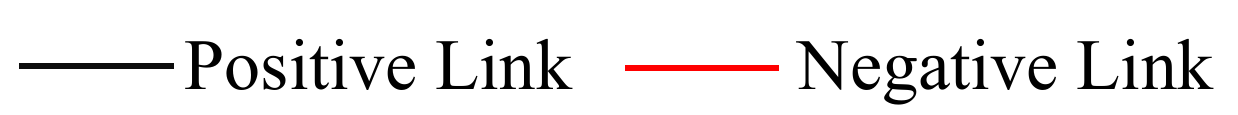}
  \end{subfigure} \\
  \begin{subfigure}{0.38\linewidth}
    \centering
    \includegraphics[width=0.6\linewidth]{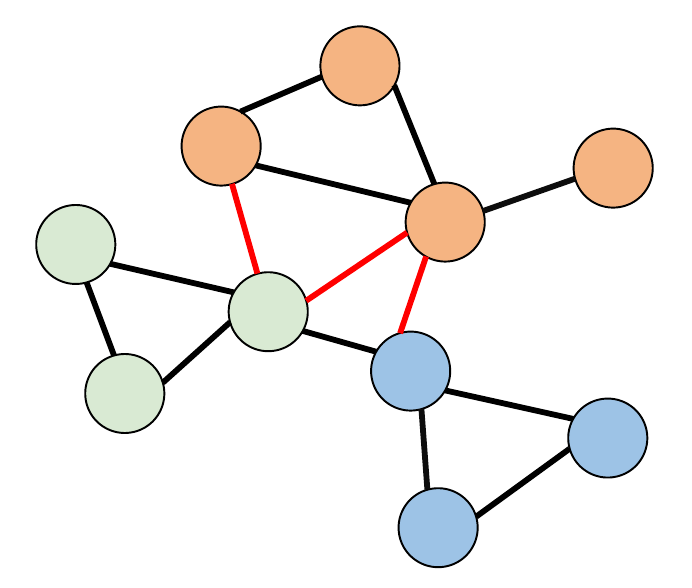}
    \caption{Original graph $\mathcal{G}$.}
    \label{fig:ct_exam1}
  \end{subfigure}
  \begin{subfigure}{0.6\linewidth}
    \centering
    \includegraphics[width=0.9\linewidth]{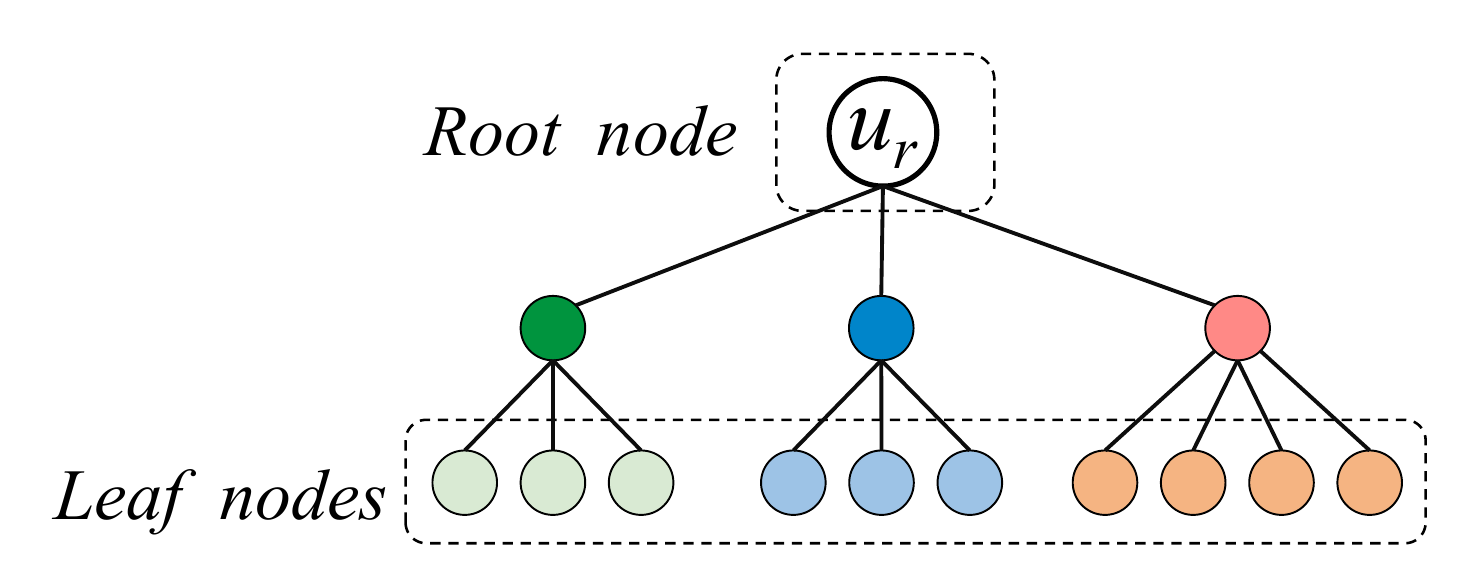}
    \caption{Example encoding tree of $\mathcal{G}$.}
    \label{fig:ct_exam2}
  \end{subfigure}   
  \caption{The original graph $\mathcal{G}$ and the example encoding tree from $\mathcal{G}$.}
  \label{fig:originalexample}
\end{figure}

\section{Encoding Tree}
\label{sec:encoding_tree}
To make the encoding tree concept concrete, Fig.~\ref{fig:originalexample} shows a small signed graph $\mathcal{G}=(\mathcal{U}, \mathcal{E})$ alongside an encoding tree $\mathcal{T}$ of height 2 that hierarchically partitions its vertex set.

Formally, an encoding tree $\mathcal{T}$ over $\mathcal{G}=(\mathcal{U}, \mathcal{E})$ is a rooted tree whose nodes carry vertex-set labels and whose hierarchy describes a nested partitioning of $\mathcal{U}$:
\begin{itemize}
\item The root $r$ carries the full vertex set as its label, i.e., $\mathcal{T}_r = \mathcal{U}$.
\item Every non-root node $u$ is associated with a subset $\mathcal{T}_u \subset \mathcal{U}$; leaves carry singleton labels, one per element of $\mathcal{U}$.
\item For any non-root $u$, its parent in $\mathcal{T}$ is denoted $u^\dag$.
\item For any internal node $u$ with $N$ children, we index them left to right as $u^{\langle 1\rangle}, \ldots, u^{\langle N\rangle}$.
\item The labels of the children of any internal node $u$ form a disjoint partition of $\mathcal{T}_u$, i.e., $\mathcal{T}_u = \bigcup_{i=1}^{N}\mathcal{T}_{u^{\langle i\rangle}}$ and $\mathcal{T}_{u^{\langle i\rangle}}\cap \mathcal{T}_{u^{\langle j\rangle}} = \emptyset$ for $i\neq j$.
\end{itemize}

\section{Auxiliary Analysis}
\label{sec:app_theorems}

\subsection{Correlation Between Euclidean and Cosine Similarity}
\label{sec:correlation_ecu_cos}
\begin{lemma}
Let $\mathbf{x}$ and $\mathbf{y}$ be two vectors in $\mathcal{R}^n$, such that $ \|\mathbf{x}\| = 1 $ and $ \|\mathbf{y}\| = 1 $. Then the squared Euclidean distance between $ \mathbf{x} $ and $ \mathbf{y} $ can be expressed in terms of the cosine similarity as follows:
\begin{equation}
 \|\mathbf{x} - \mathbf{y}\|^2 = 2(1 - \mathrm{cos}(\mathbf{x}, \mathbf{y})).
\end{equation}
\label{lemma:corr_euc_cos}
\end{lemma}

\begin{proof}
Given that  $\mathbf{x}$  and  $\mathbf{y}$  are unit vectors, we have:
\begin{equation}
\|\mathbf{x}\| = 1 \quad \text{and} \quad \|\mathbf{y}\| = 1.
\end{equation}

The Euclidean distance between  $\mathbf{x}$  and  $\mathbf{y}$  is:
\begin{equation}
\|\mathbf{x} - \mathbf{y}\| = \sqrt{\sum_{i=1}^{n} (x_i - y_i)^2}.
\end{equation}

Expanding the squared Euclidean distance, we get:
\begin{equation}
\|\mathbf{x} - \mathbf{y}\|^2 = \sum_{i=1}^{n} (x_i - y_i)^2.
\end{equation}

Using the identity  $(a - b)^2 = a^2 - 2ab + b^2$ , we can rewrite this as:
\begin{equation}
\|\mathbf{x} - \mathbf{y}\|^2 = \sum_{i=1}^{n} x_i^2 - 2\sum_{i=1}^{n} x_i y_i + \sum_{i=1}^{n} y_i^2.
\end{equation}

Since  $\mathbf{x}$  and  $\mathbf{y}$  are unit vectors,  $\sum_{i=1}^{n} x_i^2 = 1$  and  $\sum_{i=1}^{n} y_i^2 = 1$ . Therefore:
\begin{equation}
\|\mathbf{x} - \mathbf{y}\|^2 = 1 - 2\sum_{i=1}^{n} x_i y_i + 1.
\end{equation}

Simplifying, we get:
\begin{equation}
\|\mathbf{x} - \mathbf{y}\|^2 = 2 - 2\sum_{i=1}^{n} x_i y_i.
\end{equation}

The cosine similarity between  $\mathbf{x}$  and  $\mathbf{y}$  is defined as:
\begin{equation}
\mathrm{cos}(\mathbf{x}, \mathbf{y}) = \frac{\mathbf{x} \cdot \mathbf{y}}{\|\mathbf{x}\| \|\mathbf{y}\|}.
\end{equation}

Since  $\|\mathbf{x}\| = 1$  and  $\|\mathbf{y}\| = 1$ , this simplifies to:
\begin{equation}
\mathrm{cos}(\mathbf{x}, \mathbf{y}) = \sum_{i=1}^{n} x_i y_i.
\end{equation}

Substituting this into our expression for the squared Euclidean distance, we get:
\begin{equation}
\|\mathbf{x} - \mathbf{y}\|^2 = 2 - 2 \cdot \mathrm{cos}(\mathbf{x}, \mathbf{y}).
\end{equation}

Thus:
\begin{equation}
\|\mathbf{x} - \mathbf{y}\|^2 = 2(1 - \mathrm{cos}(\mathbf{x}, \mathbf{y})).
\end{equation}

This completes the proof.
\end{proof}

\subsection{Hybrid Weighting and Robustness of Structural Entropy}
\label{app:hybrid_entropy}

In the main paper, we introduce a hybrid edge-weighting scheme that assigns weight $s_{ij} + c_{ij}$ to original edges and weight $c_{ij}$ to latent $k$-NN edges, where $c_{ij}$ denotes the cosine similarity between the multi-layer embeddings of nodes $i$ and $j$, and we omit the small bias term $\epsilon$ for simplicity.
This design reflects the empirical assumption that original edges, though possibly corrupted by noise, are typically more reliable than edges inferred solely from latent representations. In this section, we provide a theoretical analysis showing that the hybrid scheme yields a fused graph whose one-dimensional structural entropy is provably closer to that of the unknown clean graph. The key step is to show that hybrid weighting reduces the \emph{noisy-weight ratio}, which directly controls the deviation in entropy. The results below formalize this intuition.

\noindent \textbf{Role of the bias term $\epsilon$.}
While the theoretical analysis below sets $\epsilon$ aside for clarity, the bias term in Eq.~\ref{eq:hybrid_reweighted} plays a non-trivial practical role that deserves a separate explanation. Without $\epsilon$, edges with very small cosine similarity, most often $k$-NN edges that survive the top-$k$ cut but are barely better than random, carry near-zero weight in the fused graph. When such trivial-weight edges enter the structural entropy computation, their contribution to $\mathcal{H}^1$ is also vanishingly small, so adding or removing them produces almost no change in entropy. This in turn weakens the discriminative power of the entropy-based $k$ selection criterion in Sec.~\ref{sec:step1}: the convergence signal we use to stop adding latent edges becomes noisy when many candidates hover near zero weight, and small fluctuations in $\mathcal{H}^1$ may either prematurely terminate or fail to terminate the search.

The bias $\epsilon$ resolves this by uniformly lifting the weight of every edge by a small, data-dependent amount, which ensures that even low-similarity edges contribute non-negligibly to $\mathcal{H}^1$ and thereby sharpens the entropy-based stopping signal. Its specific form, $\epsilon = \frac{1}{2|\mathcal{U}|}\cdot \bar{c}$ with $\bar{c}$ being the mean cosine similarity over all edges in $\mathcal{E}\cup\mathcal{E}_{knn}$, is chosen so that three desiderata are met simultaneously:
(i) $\epsilon$ is \emph{data-adaptive}: it scales with the current embedding quality rather than being a fixed hyper-parameter, so as embeddings sharpen during training the bias automatically becomes smaller;
(ii) $\epsilon$ is \emph{order-preserving}: because the same constant is added to every edge, the relative ranking of edge weights is unchanged and the hybrid scheme's reliability prior on original edges is preserved;
(iii) $\epsilon$ is \emph{small in magnitude}: the $1/(2|\mathcal{U}|)$ factor keeps the bias well below typical edge weights (which are $O(1)$ in cosine similarity), so the bias only \emph{lifts the floor} of the weight distribution without distorting its shape.
The first two properties together explain why the theoretical analysis in this section, which omits $\epsilon$, transfers cleanly to the implemented scheme: $\epsilon$ neither changes which edges dominate $\mathcal{H}^1$ nor which subset is classified as noisy, so the qualitative robustness guarantees of the hybrid weighting (Lemma~\ref{lem:noisy_ratio_signed}, Proposition~\ref{thm:E7_entropy_signed}) carry over.

\noindent \textbf{Remark.} A limitation of this analysis is that its guarantees rely on the original-edge noise rate being moderate. When the input graph is heavily corrupted, such as when the proportion of flipped or unreliable original edges approaches that of the latent k-NN edges, the baseline advantage of original edges weakens, and the hybrid scheme may no longer ensure a reduced noisy-weight ratio. In such extreme scenarios, the theoretical bound becomes loose, and additional denoising or refinement mechanisms would be required. The results below formalize the conditions under which the hybrid strategy yields improved robustness.

\begin{definition}[Edge categories and noise decomposition]
Let $\mathcal{E}_o$ be the original edges and $\mathcal{E}_k$ the latent $k$-NN edges.
Each splits into clean and noisy subsets:
\begin{equation}
\mathcal{E}_o = \mathcal{E}_o^{\mathrm{clean}} \cup \mathcal{E}_o^{\mathrm{noisy}}, 
\qquad
\mathcal{E}_k = \mathcal{E}_k^{\mathrm{clean}} \cup \mathcal{E}_k^{\mathrm{noisy}}.
\end{equation}
Define noise rates
\begin{equation}
\rho_o = \frac{|\mathcal{E}_o^{\mathrm{noisy}}|}{|\mathcal{E}_o|}, 
\qquad
\rho_k = \frac{|\mathcal{E}_k^{\mathrm{noisy}}|}{|\mathcal{E}_k|}.
\end{equation}
\end{definition}

\begin{definition}[Uniform and hybrid weighting]
\label{def:weights_signed}
We consider two weighting schemes on the fused edge set $\mathcal{E} = \mathcal{E}_o \cup \mathcal{E}_k$:
\begin{itemize}
\item \textbf{Uniform weighting:}
    \begin{equation}
    w_{ij}^{(\mathrm{uni})} = c_{ij}, \quad \forall (i,j)\in\mathcal{E}.
    \end{equation}
    
\item \textbf{Hybrid weighting:}
    \begin{equation}
    w_{ij}^{(\mathrm{hyb})} =
    \begin{cases}
        s_{ij} + c_{ij}, & (i,j)\in\mathcal{E}_o,\\
        c_{ij}, & (i,j)\in\mathcal{E}_k,
    \end{cases}
    \end{equation}
\end{itemize}
where $s_{ij} \in \{1, -1\}$ is the link sign, $c_{ij}$ is cosine similarity, and the small bias term $\epsilon$ is omitted for simplicity. Define the total edge weight and total noisy weight:
\begin{equation}
\begin{aligned}
W^{(\tilde{t})} =& \sum_{(i,j)\in\mathcal{E}} w_{ij}^{(\tilde{t})}, \\
W_{\mathrm{noisy}}^{(\tilde{t})} =& 
\sum_{(i,j)\in\mathcal{E}_o^{\mathrm{noisy}} \cup \mathcal{E}_k^{\mathrm{noisy}}}
w_{ij}^{(\tilde{t})},
\end{aligned}
\end{equation}
for $\tilde{t}\in\{\mathrm{uni},\mathrm{hyb}\}$.
\end{definition}

To motivate the hybrid weighting scheme, we consider a uniform cosine-based weighting as a natural theoretical baseline. This uniform scheme represents the most direct formulation in which all edges, whether observed or inferred, are treated symmetrically and weighted solely according to their embedding similarity. Analyzing this baseline allows us to isolate the effect of introducing an asymmetric reliability prior. By showing that the hybrid scheme strictly reduces the noisy-weight ratio relative to the uniform formulation, we clarify that the added baseline term on original edges is not arbitrary, but serves a specific purpose: it amplifies structurally reliable information while preserving adaptivity through cosine modulation. Introducing the uniform scheme therefore provides a clean conceptual contrast that highlights the advantage of the proposed hybrid design.

\begin{assumption}[Hybrid weighting regularity]
\label{ass:hybrid_regularity}
The fused graph satisfies:

1. (\textbf{Positive sign dominance})  
Let 
\begin{equation}
S_o=\sum_{(i,j)\in\mathcal{E}_o}s_{ij},\qquad 
S_o^{\mathrm{noisy}}=\sum_{(i,j)\in\mathcal{E}_o^{\mathrm{noisy}}} s_{ij}.
\end{equation}
Assume $S_o>0$, i.e., original positive edges dominate, a condition satisfied in standard signed graph datasets (Table~\ref{tab:data-des}).

2. (\textbf{Signed reliability asymmetry})  
Noisy original edges contain proportionally weaker signed weight than the entire
original edge set:
\begin{equation}
\frac{S_o^{\mathrm{noisy}}}{S_o}
\;\le\;
\frac{W_{\mathrm{noisy}}^{(\mathrm{uni})}}{W^{(\mathrm{uni})}}.
\end{equation}
This condition is mild and is naturally satisfied in our setting because (i) the
original signed graphs used in practice exhibit a strong dominance of positive
edges (Table~\ref{tab:data-des}), and (ii) random sign-flip noise tends to
introduce more negative or weakly positive edges than the clean distribution.
Hence the noisy subset of original edges carries, in expectation, no more
positive signed mass than the original set as a whole.

3. \textbf{(Positive node cut weight $g_u>0$)}
For the one-dimensional structural entropy calculation, we assume the induced node cut weights satisfy
$g_u>0$ for all $u$. Consequently, $\mathrm{vol}(\mathcal{U})=\sum_{u} g_u>0$, and the node distribution
$p_u=g_u/\mathrm{vol}(\mathcal{U})$ is well-defined with $p_{\min}= \min_{u} p_u>0$.
Empirically, this assumption holds when computing structural entropy on the information-enriched graph,
as discussed in Sec.~\ref{sec:signed_graph_se_discussion}.
\end{assumption}

\begin{lemma}[Hybrid signed weighting reduces the noisy-weight ratio]
\label{lem:noisy_ratio_signed}
Under Assumption~\ref{ass:hybrid_regularity},
the fraction of noisy (signed) weight under hybrid weighting is no larger than
under uniform weighting:
\begin{equation}
\frac{W_{\mathrm{noisy}}^{(\mathrm{hyb})}}{W^{(\mathrm{hyb})}}
\;\le\;
\frac{W_{\mathrm{noisy}}^{(\mathrm{uni})}}{W^{(\mathrm{uni})}}.
\end{equation}
\end{lemma}

\begin{proof}
From the discussion above, we have
\begin{equation}
W^{(\mathrm{hyb})} = S_o + W^{(\mathrm{uni})},\,
W_{\mathrm{noisy}}^{(\mathrm{hyb})} = S_o^{\mathrm{noisy}} + W_{\mathrm{noisy}}^{(\mathrm{uni})}.
\end{equation}
Hence
\begin{equation}
\frac{W_{\mathrm{noisy}}^{(\mathrm{hyb})}}{W^{(\mathrm{hyb})}}
=
\frac{S_o^{\mathrm{noisy}} + W_{\mathrm{noisy}}^{(\mathrm{uni})}}
     {S_o + W^{(\mathrm{uni})}}.
\end{equation}

We want to prove
\begin{equation}
\frac{S_o^{\mathrm{noisy}} + W_{\mathrm{noisy}}^{(\mathrm{uni})}}
     {S_o + W^{(\mathrm{uni})}}
\;\le\;
\frac{W_{\mathrm{noisy}}^{(\mathrm{uni})}}{W^{(\mathrm{uni})}}.
\end{equation}

Considering the dominance of positive connections in the adopted graphs (see Table~\ref{tab:data-des}), we have $S_o>0$.
Moreover, we empirically observe that the total cosine-similarity mass is positive, i.e., $W^{(\mathrm{uni})}>0$.
Thus, we can cross-multiply without changing the inequality direction:
{\small
\begin{align*}
& \frac{S_o^{\mathrm{noisy}} + W_{\mathrm{noisy}}^{(\mathrm{uni})}}
     {S_o + W^{(\mathrm{uni})}}
\le
\frac{W_{\mathrm{noisy}}^{(\mathrm{uni})}}{W^{(\mathrm{uni})}}
\\
\Longleftrightarrow &
\big(S_o^{\mathrm{noisy}} + W_{\mathrm{noisy}}^{(\mathrm{uni})}\big)
\, W^{(\mathrm{uni})}
\;\le\;
W_{\mathrm{noisy}}^{(\mathrm{uni})}\,
\big(S_o + W^{(\mathrm{uni})}\big)\\
\Longleftrightarrow &
S_o^{\mathrm{noisy}} W^{(\mathrm{uni})}
+ W_{\mathrm{noisy}}^{(\mathrm{uni})} W^{(\mathrm{uni})}
\le
W_{\mathrm{noisy}}^{(\mathrm{uni})} S_o
+ W_{\mathrm{noisy}}^{(\mathrm{uni})} W^{(\mathrm{uni})}\\
\Longleftrightarrow &
S_o^{\mathrm{noisy}}\, W^{(\mathrm{uni})}
\;\le\;
W_{\mathrm{noisy}}^{(\mathrm{uni})}\, S_o.
\end{align*}
}
Dividing both sides by $S_o\, W^{(\mathrm{uni})} > 0$ yields
\begin{equation}
\frac{S_o^{\mathrm{noisy}}}{S_o}
\;\le\;
\frac{W_{\mathrm{noisy}}^{(\mathrm{uni})}}{W^{(\mathrm{uni})}},
\end{equation}
Therefore the desired inequality holds.
\end{proof}

\begin{lemma}[L$_1$ deviation of node weight distributions]
\label{lem:E6_node_signed}
Let $\mathbf{g},\mathbf{g}'\in\mathbb{R}^n$ be two node cut weight vectors of the same node set, with each entry $g_u\in\mathbf{g}, g_u>0$ and $g'_u\in\mathbf{g}', g'_u>0$ for all $u$.
Let $V= \sum_u g_u$ and $V'= \sum_u g'_u$, and define 
\begin{equation}
p_u = \frac{g_u}{V},\qquad q_u = \frac{g'_u}{V'}.
\end{equation}
Then
\begin{equation}
\|p-q\|_1 \;\le\; \frac{2\|\mathbf{g}-\mathbf{g}'\|_1}{\min\{V,V'\}}.
\label{eq:E6_node_signed_main}
\end{equation}

Moreover, if $\mathbf{g}$ and $\mathbf{g}'$ are induced by a weighted signed graphs that differ only by removing a set of edges $E_r$,
then
\begin{equation}
\|\mathbf{g}-\mathbf{g}'\|_1 \;\le\; \sum_{e\in E_r} 2|w_e|.
\label{eq:E6_node_signed_edge}
\end{equation}
Combining Eqs.~\eqref{eq:E6_node_signed_main}--\eqref{eq:E6_node_signed_edge} yields
\begin{equation}
\|p-q\|_1 \;\le\; \frac{4\sum_{e\in E_r}|w_e|}{\min\{V,V'\}}.
\label{eq:E6_node_signed_final}
\end{equation}
\end{lemma}

\begin{proof}
Let $\delta = \mathbf{g}-\mathbf{g}'$ and $\Delta = V-V'=\sum_u \delta_u$.
For each $u$,
\begin{equation}
p_u-q_u=\frac{g_u}{V}-\frac{g'_u}{V'}=\frac{\delta_u}{V} + g'_u\Big(\frac{1}{V}-\frac{1}{V'}\Big).
\end{equation}
Taking absolute values and summing gives
\begin{equation}
\begin{aligned}
\|p-q\|_1 & \le \frac{\|\delta\|_1}{V} + \Big|\frac{1}{V}-\frac{1}{V'}\Big|\sum_u g'_u \\
 & = \frac{\|\delta\|_1}{V} + \frac{|V-V'|}{V} \\
 & = \frac{\|\delta\|_1 + |\Delta|}{V}.
\end{aligned}
\end{equation}
Since $|\Delta|=\big|\sum_u \delta_u\big|\le \sum_u |\delta_u|=\|\delta\|_1$, we obtain
$\|p-q\|_1 \le \frac{2\|\delta\|_1}{V}$.
By symmetry, we also have
$\|p-q\|_1 \le \frac{2\|\delta\|_1}{V'}$, hence Eq.~\eqref{eq:E6_node_signed_main} follows.

For Eq.~\eqref{eq:E6_node_signed_edge}, removing one edge $e=(i,j)$ with weight $w_e$ changes at most two cut weights: $g_i$ and $g_j$, each by $\pm w_e$.
Thus, this edge contributes at most $|w_e|+|w_e|=2|w_e|$ to $\|\mathbf{g}-\mathbf{g}'\|_1$.
Summing over all removed edges gives Eq.~\eqref{eq:E6_node_signed_edge}.
Finally, Eq.~\eqref{eq:E6_node_signed_final} follows by substitution.
\end{proof}

\begin{proposition}[Hybrid weighting stabilizes one-dimensional structural entropy]
\label{thm:E7_entropy_signed}
Let $\mathcal{G}$ be an information-enriched graph, and
$\mathcal{G}^{(\mathrm{clean})}$ is obtained from $\mathcal{G}$ by removing the noise edge set $\mathcal{E}_{\mathrm{noisy}}$.
With Assumption~\ref{ass:hybrid_regularity}, we have $p_u,q_u\ge p_{\min}=min\{p_u, q_u\}>0$.
Let
\begin{equation}
C \;=\; 1+\log\!\Big(\frac{1}{p_{\min}}\Big).
\end{equation}
Then
\begin{equation}
\begin{aligned}
\big|\mathcal{H}^1(\mathcal{G})-\mathcal{H}^1(\mathcal{G}^{(\mathrm{clean})})\big|
\;\le\;& C\|p-q\|_1 \\
\;\le\;& \frac{4C\sum_{e\in \mathcal{E}_{\mathrm{noisy}}}|w_e|}{\min\{\sum_u g_u,\sum_u g_u^{(\mathrm{clean})}\}}.
\end{aligned}
\label{eq:E7_entropy_signed_bound}
\end{equation}
\end{proposition}

\begin{algorithm}[!th]
\caption{Essential structural decoding.}
\label{code:coding_tree}
\SetAlgoRefName{2}
\KwIn{Signed graph $\mathcal{G} = \{\mathcal{U}, \mathcal{E}\}$ and edge weight matrix $W$ from Step 1, a positive integer $K > 1$}
\KwOut{Encoding tree $\mathcal{T}$}
\SetKwFunction{Fuse}{Fuse}
\SetKwFunction{Squeeze}{Squeeze}

\textbf{Define:} \Fuse$(u_i, u_j)$ on $\mathcal{T}$ to merge any two children $u_i$ and $u_j$ of $u_r$ into a new node $u_k$ \;
\textbf{Define:} \Squeeze$(u_p, u_c)$ on $\mathcal{T}$ to squeeze the link between $u_p$ and $u_c$, then $u_p$ adopts $u_c.children$ \;

Initialize $\mathcal{T}$ with a root node $u_r$ and set $u_r.children = \mathcal{U}$\;

\tcc{Raise the full-height binary encoding tree}
\While{$|u_r.children| > 2$}{
  Select $u_i$ and $u_j$ from $u_r.children$ such that\\
  \Indp
  $(u_i, u_j) = \arg\max\limits_{(u_i, u_j)} \left\{ \mathcal{H}^\mathcal{T}(\mathcal{G}) - \mathcal{H}^{\mathcal{T}_{\Fuse(u_i, u_j)}}(\mathcal{G}) \right\}$\;
  \Indm
  Execute \Fuse$(u_i, u_j)$; set $u_i^\dag = u_k$, $u_j^\dag = u_k$, $u_k^\dag = u_r$\;
}

\tcc{Squeeze encoding tree to height $K$}
\While{Height($\mathcal{T}$) $> K$}{
  Select $u_p$ and $u_c$ from $\mathcal{T}$ such that\\
  \Indp
  $(u_p, u_c) = \arg\min\limits_{(u_p, u_c)} \left\{ \mathcal{H}^{\mathcal{T}_{\Squeeze(u_p, u_c)}}(\mathcal{G}) - \mathcal{H}^\mathcal{T}(\mathcal{G}) \right\}$\;
  \Indm
  Execute \Squeeze$(u_p, u_c)$\;
}

\Return{$\mathcal{T}$}\;
\end{algorithm}

\begin{figure*}[!th]
\centering
 \centering
  \begin{subfigure}{0.9\linewidth}
    \centering
    \includegraphics[width=\linewidth]{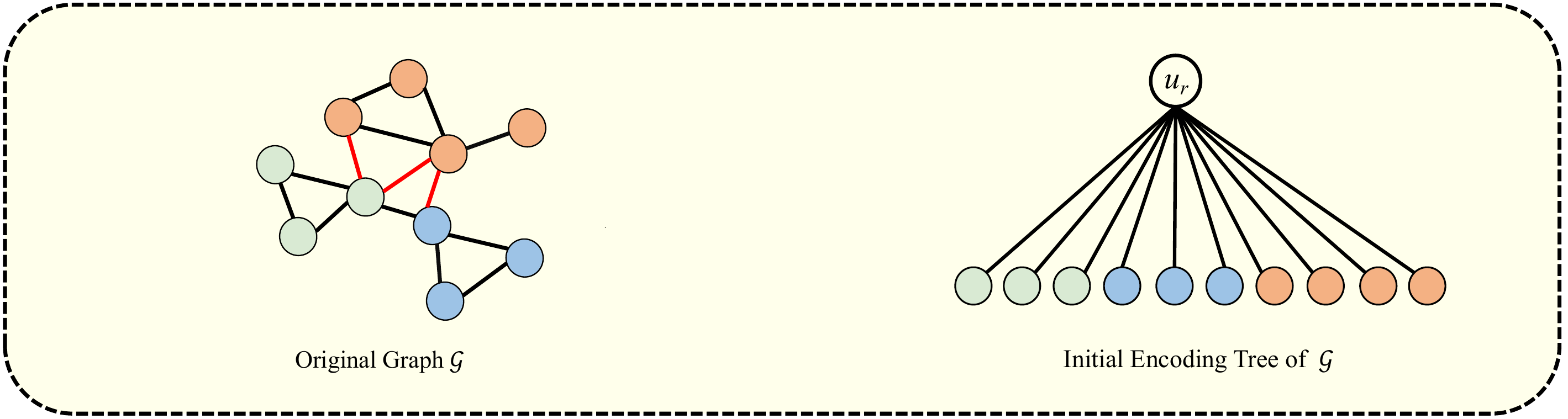}
    \caption{Input and encoding tree initialization.}
    \label{fig:algo_ct_s1}
  \end{subfigure} \\
  \begin{subfigure}{0.9\linewidth}
    \centering
    \includegraphics[width=\linewidth]{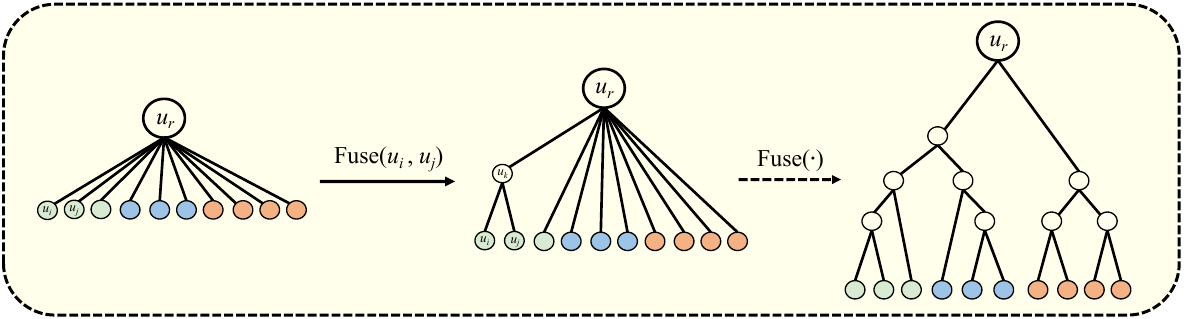}
    \caption{Construct encoding tree (Line 4-7): Raise the full-height binary encoding tree.}
    \label{fig:algo_ct_s2}
  \end{subfigure} 
  \begin{subfigure}{0.9\linewidth}
    \centering
    \includegraphics[width=\linewidth]{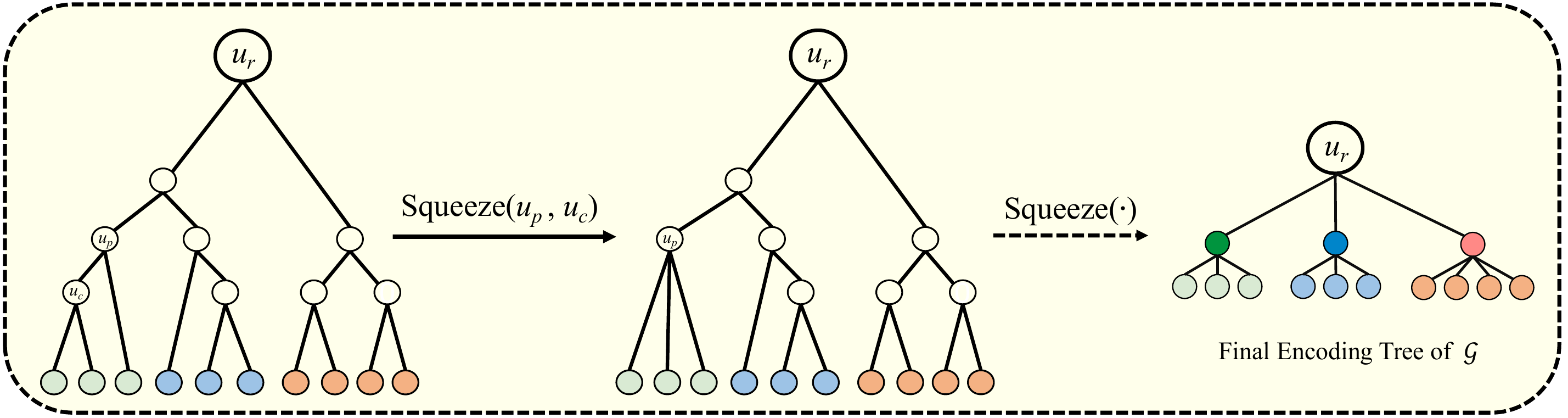}
    \caption{Form final encoding tree (Line 8-11): Squeeze full-height binary encoding tree to fixed height K.}
    \label{fig:algo_ct_s3}
  \end{subfigure}
\caption{An illustration of the running process of Algorithm~\ref{code:coding_tree}.}
\label{fig:fusesqueeze}
\end{figure*}

\begin{proof}
Write $\mathcal{H}^1(\mathcal{G})=-\sum_u p_u\log p_u$ with $p_u=g_u/\sum_u g_u$, and similarly define $q$ for
$\mathcal{G}^{(\mathrm{clean})}$.
Since $p_u,q_u\ge p_{\min}>0$,
\begin{equation}
\left|\frac{\partial \mathcal{H}^1}{\partial p_u}\right|=\big|-(1+\log p_u)\big|
\le 1+\log\!\Big(\frac{1}{p_{\min}}\Big)=C.
\end{equation}
By the mean value theorem, $|\mathcal{H}^1(p)-\mathcal{H}^1(q)|\le C\|p-q\|_1$.
Applying Lemma~\ref{lem:E6_node_signed} yields the second inequality in Eq.~\eqref{eq:E7_entropy_signed_bound}.
\end{proof}

\section{Supplementary Methodology}
\label{sec:supp_method}

\subsection{Algorithm for Essential Structure Decoding}
\label{sec:algo_coding_tree}

Algorithm~\ref{code:coding_tree} proceeds in two phases. The procedure starts from the trivial flat tree in which the root $u_r$ is the parent of every vertex (Line 3). The first phase (Lines 4--7) raises this flat tree into a \emph{full-height binary} encoding tree by repeatedly identifying the pair of root-children whose fusion yields the largest drop in structural entropy and merging them. Once binary, the second phase (Lines 8--11) compresses the tree to the prescribed height $K$ by iteratively removing the internal node whose removal causes the smallest increase in structural entropy. The output is a height-$K$ encoding tree $\mathcal{T}=(\mathcal{U}_\tau, \mathcal{E}_\tau)$ with vertex layers $\mathcal{U}_\tau=(\mathcal{U}_\tau^0, \dots, \mathcal{U}_\tau^K)$ and $\mathcal{U}_\tau^0=\mathcal{U}$.

\begin{figure*}[!ht]
  \centering
  \begin{subfigure}{.24\linewidth}
    \centering
    \includegraphics[width=\linewidth]{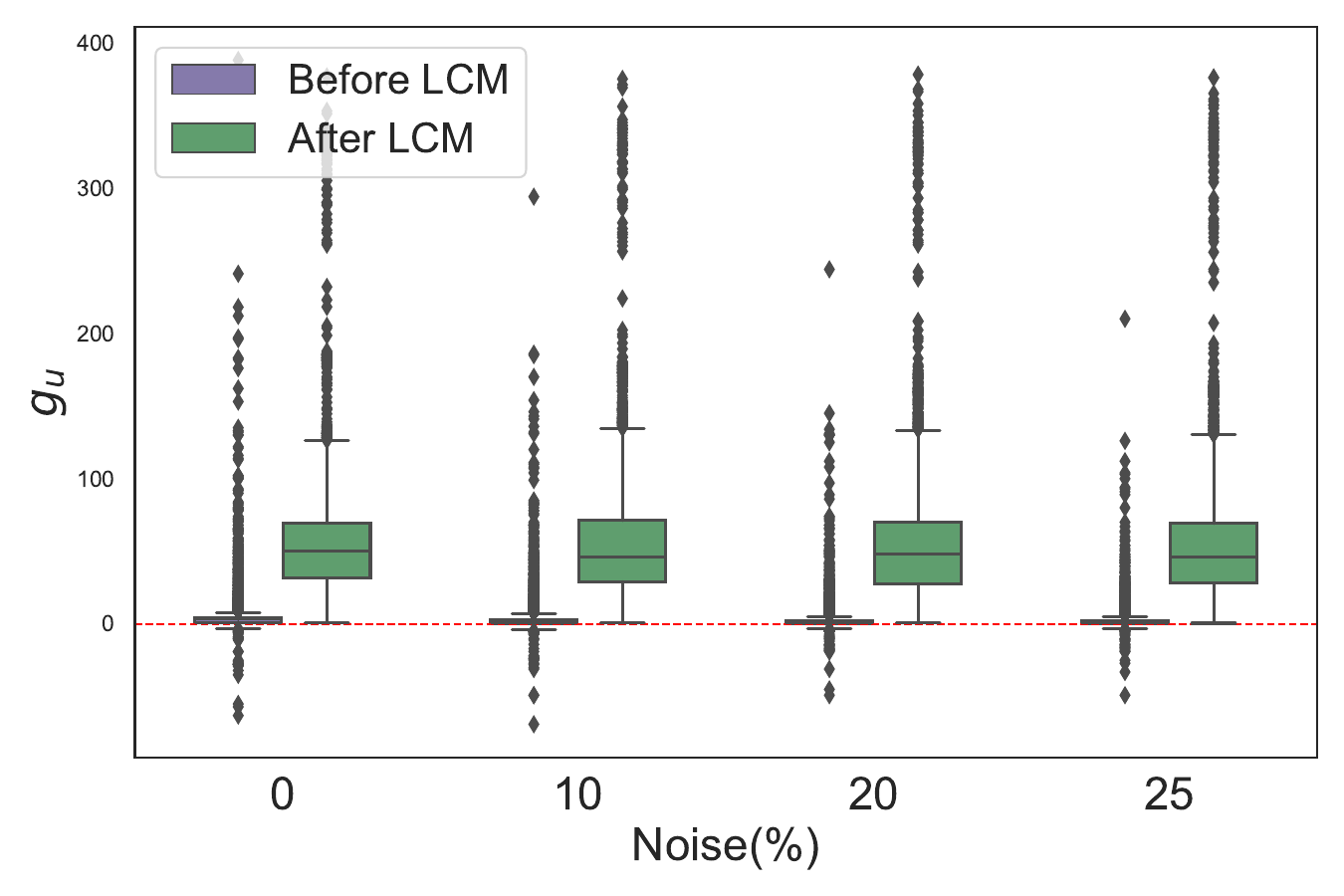}
    \vspace{-15pt}
    \caption{Bitcoin\_OTC.}
    \label{fig:vol_otc}
  \end{subfigure} 
  \begin{subfigure}{.24\linewidth}
    \centering
    \includegraphics[width=\linewidth]{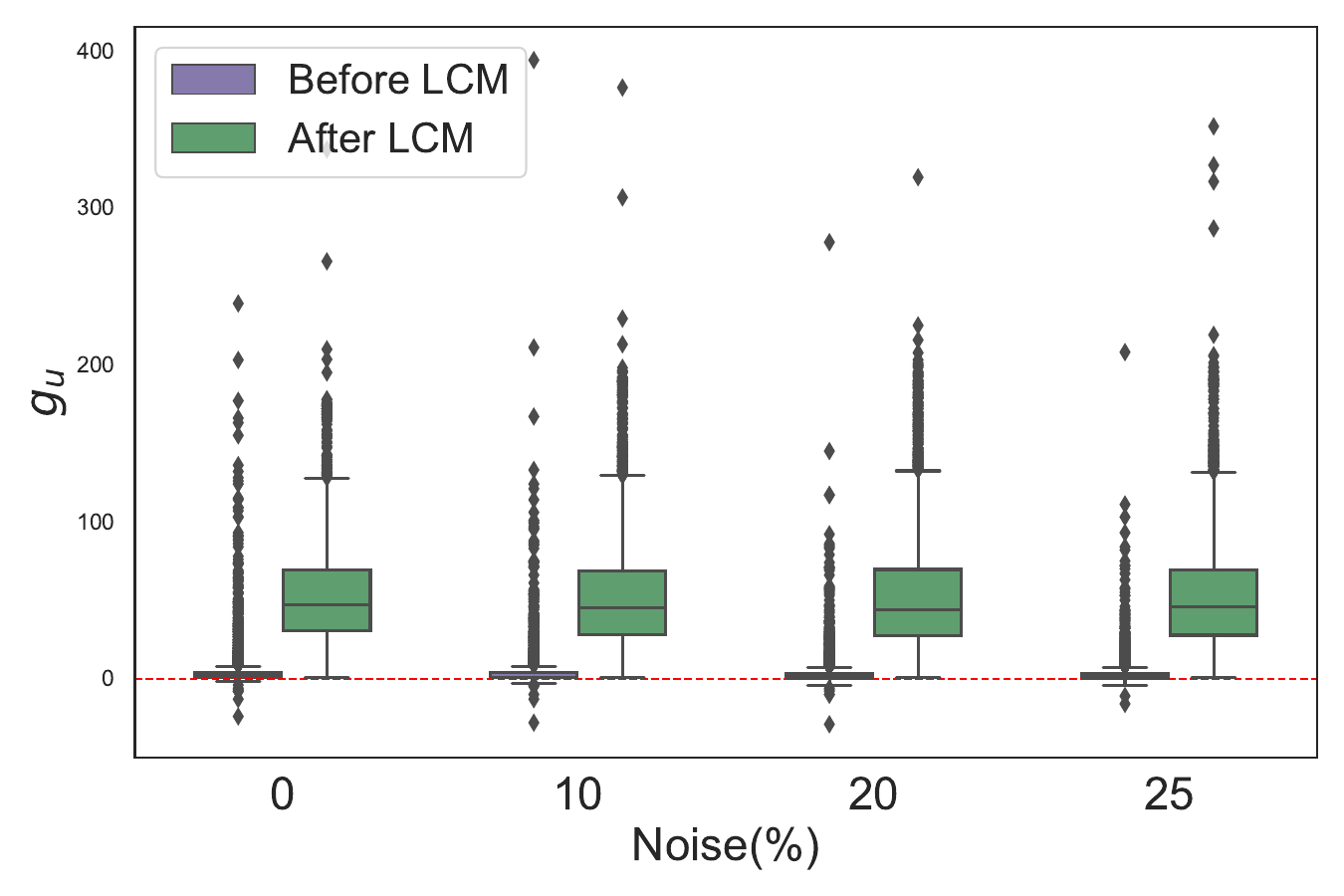}
    \vspace{-15pt}
    \caption{Bitcoin\_Alpha.}
    \label{fig:vol_alpha}
  \end{subfigure}
  \begin{subfigure}{.24\linewidth}
    \centering
    \includegraphics[width=\linewidth]{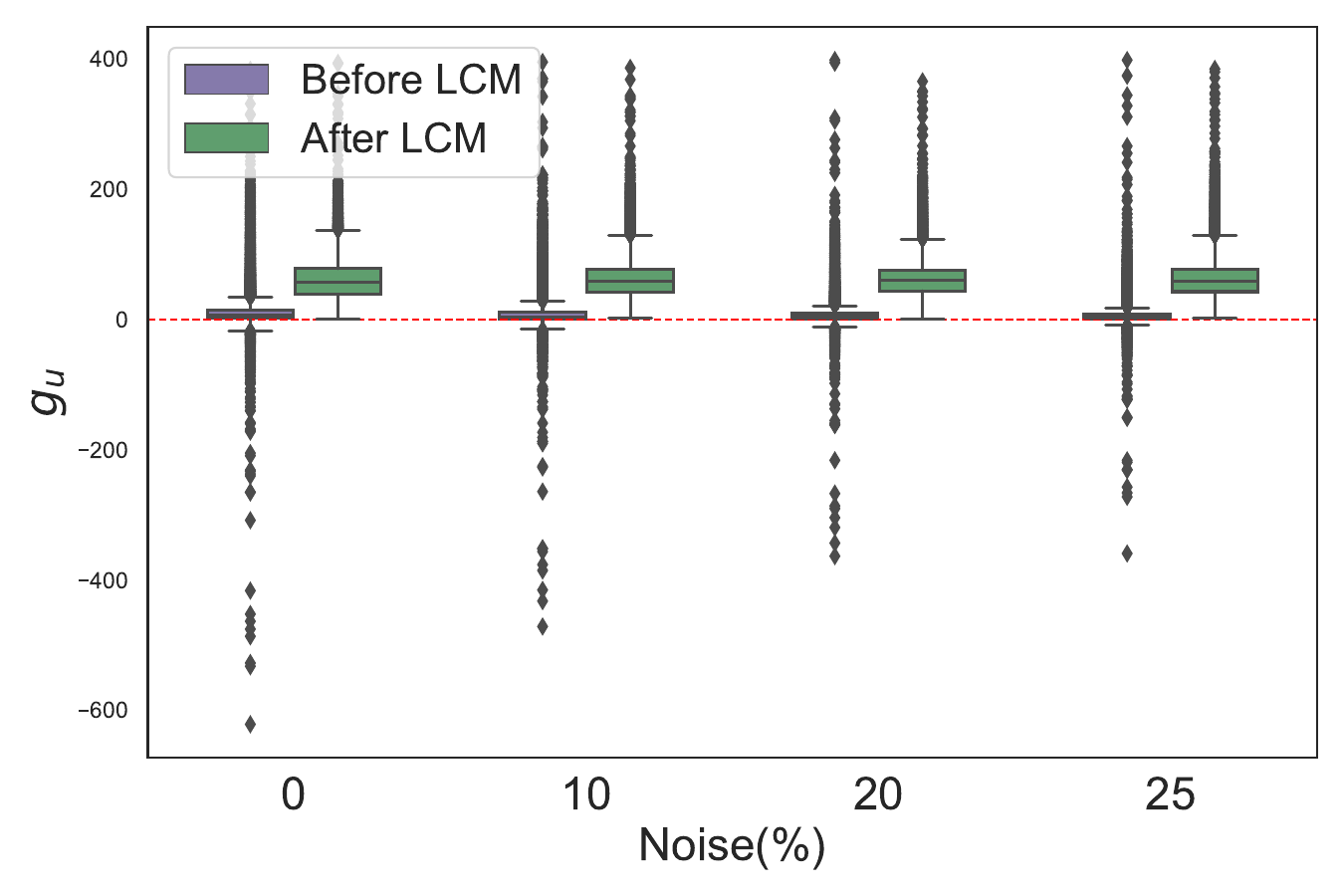}
    \vspace{-15pt}
    \caption{Epinions.}
    \label{fig:vol_epininos}
  \end{subfigure} 
  \begin{subfigure}{.24\linewidth}
    \centering
    \includegraphics[width=\linewidth]{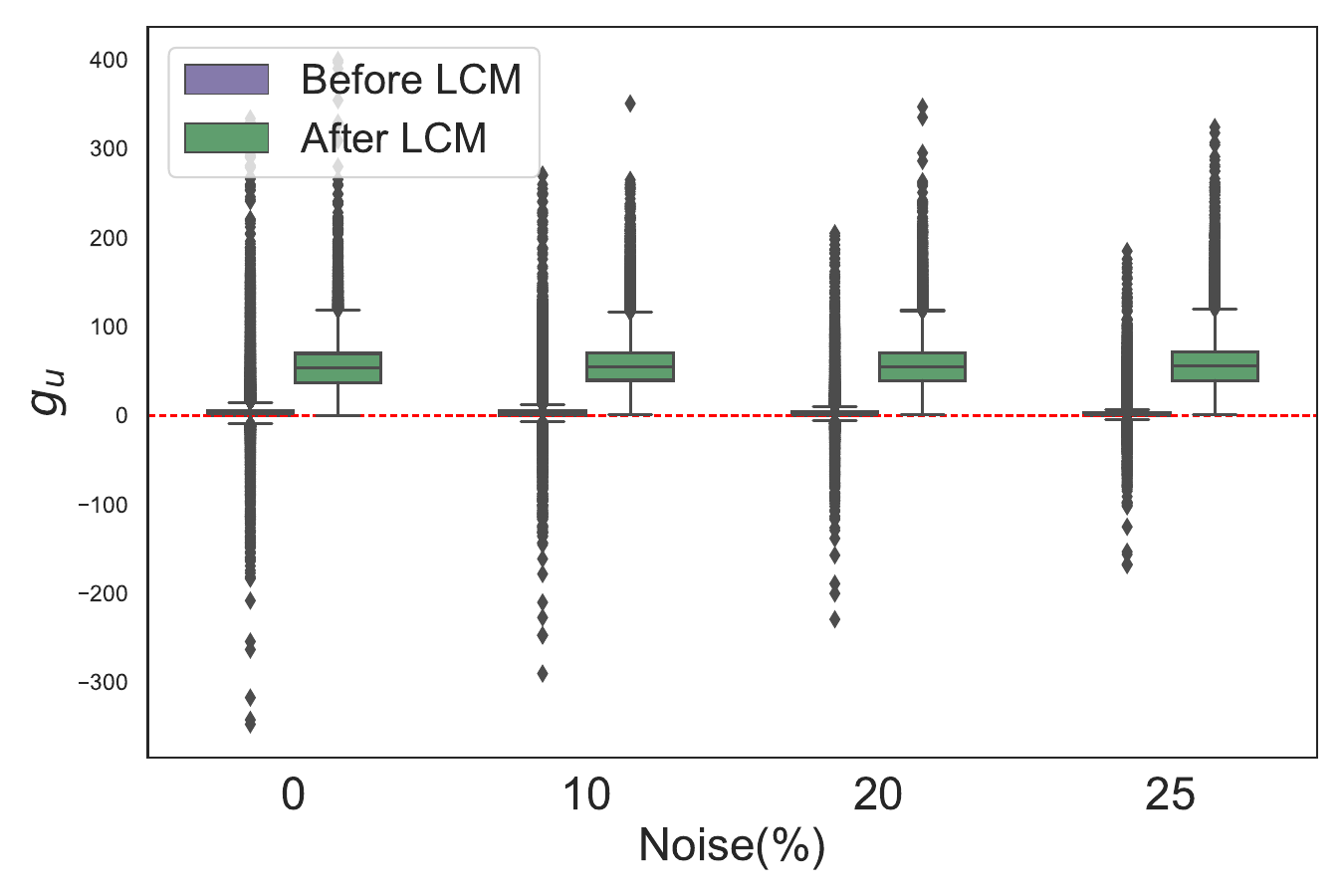}
    \vspace{-15pt}
    \caption{Slashdot.}
    \label{fig:vol_slashdot}
  \end{subfigure}
  
  \caption{The $g_u$ distribution before and after latent connection mining.}
  \label{fig:vol_comparision}
\end{figure*}

\noindent \textbf{Runtime complexity.} Phase-1 runs in $O((m+n)\log n)$ time, while Phase-2 costs $O(n\log n)$. The overall decoding complexity is thus $O((m+n)\log n)$. 



\noindent \textbf{Illustration of essential structural decoding.}
Fig.~\ref{fig:fusesqueeze} walks through Algorithm~\ref{code:coding_tree} step by step on an example graph with a target height of $K=2$. Panel (a) shows the initial state: the input graph alongside a flat encoding tree consisting of the root $u_r$ as parent of all vertices viewed as leaves. Panel (b) traces Phase 1; at each iteration we identify the two children of the current root whose merging maximizes the drop in structural entropy and fuse them, and repeating this bottom-up yields a full-height binary tree. Panel (c) traces Phase 2; starting from this full-height tree, we iteratively remove the internal node whose removal incurs the smallest increase in structural entropy until the height constraint $K$ is reached. The output is a height-$K$ encoding tree that captures the essential community structure of $\mathcal{G}$ while suppressing residual structural uncertainty (i.e., noise).

\subsection{Essential Structure Decoding for Sign Graphs}
\label{sec:signed_graph_se_discussion}
A key challenge in applying structural entropy to signed graphs is that
cut weights and volumes (i.e., $g_u$ and $\mathrm{vol}(\cdot)$ in
Eq.~\ref{eq:structural_entropy}) may become negative due to the
coexistence of positive and negative relations.
This violates the positivity requirement of structural entropy and
renders entropy minimization ill-defined.

To empirically investigate this issue, we analyze the distribution of cut weights $g_u$ before and after latent connection mining
(LCM) on four signed graph datasets.
Before LCM, $g_u$ is computed directly from the original signed input as
$\sum_j s_{ij}$, where $s_{ij}\in\{-1,1\}$.
After LCM, $g_u$ is computed on all nodes within the encoding tree using the hybrid edge weights introduced in latent connection mining, i.e., $\sum_j w_{ij}$ as defined in Eq.~\ref{eq:hybrid_reweighted}.
\emph{Note that, under the definition of $\mathrm{vol}(\cdot)$ in
Eq.~\ref{eq:structural_entropy}, a positive cut weight $g_u$ implies
that the corresponding volume terms involved in
Eq.~\ref{eq:structural_entropy} also remain positive, ensuring that
structural entropy is well defined.}

The resulting distributions are shown in Fig.~\ref{fig:vol_comparision}.
For clarity of visualization, the maximum value of the $y$-axis is capped
at 400, as a small number of nodes exhibit extremely large weight sums;
this truncation does not affect the presence or absence of negative
values, which is the focus of this analysis.
As shown in the figure, before LCM, a non-negligible fraction of nodes
exhibits negative cut weights, indicating that directly performing
essential structure decoding on the original signed graph would lead to
invalid structural entropy values.
\textbf{In contrast, after LCM, all cut weights are shifted to
the positive domain.}
\emph{This effect is primarily due to the introduction of a large number
of positively correlated latent connections, which is consistent with
the $k$-selection behavior analyzed in the main text and the dominance of
positive edges reported in Table~\ref{tab:data-des}.}

\begin{table}[!th]
\centering
\resizebox{\linewidth}{!}{%
\begin{tabular}{lcccc}
\hline 
Dataset       & \#Node & \#Edges & \#Positive Edges & \#Negative Edges \\\hline 
Bitcoin\_Alpha & 3,784  & 14,145  & 12,729           & 1,416            \\
Bitcoin\_OTC   & 5,901  & 21,522  & 18,390           & 3,132            \\
Epinions      & 16,992 & 327,227 & 276,309          & 50,918           \\
Slashdot      & 33,586 & 396,003 & 295,201          & 100,802    \\ \hline 
\end{tabular}%
}
\caption{Statistics of the signed graph datasets.}
\label{tab:data-des}
\end{table}


Overall, this analysis demonstrates that the proposed LCM design
effectively resolves the negative-weight issue in signed graphs,
thereby enabling valid and stable essential structure decoding based on
structural entropy.
We note that this solution is empirical in nature.
The original structural entropy formulation~\cite{li2016structural}
addresses negative edge weights by applying an exponential
transformation $\hat{w}_{ij}=\exp(w_{ij})$ to ensure non-negativity.
Exploring principled theoretical extensions of structural entropy for
signed graphs remains a promising direction for future work.

\subsection{Training Algorithm of \framework}
\label{sec:algo_selsp}
The training process of \framework is presented in Algorithm~\ref{algorithm:train}. To maintain training stability, we retain connections from the previous iteration. Specifically, edges in the reconstructed graph with high weights are preserved in each iteration.

\begin{algorithm}[htb!]
\caption{Training process of \framework.}
\label{algorithm:train}
\SetAlgoRefName{3}
\SetAlgoVlined
\KwIn{The input signed graph $\mathcal{G} = \{\mathcal{U}, \mathcal{E}^+, \mathcal{E}^-\}$, corresponding link signs $Y$, training iteration $I$, encoding tree height $K$, sample ratio $\eta$ of each node, signed graph encoder $f_{sgnn}(\cdot)$;}
\KwOut{The optimized graph $\mathcal{G}^{'}=\{\mathcal{U}, \mathcal{E}^{+'}, \mathcal{E}^{-'}\}$, learned signed graph encoder $f_{sgnn}(\cdot)$;}
Initialize $i=1$; \\
\While{$i \leq I$}{
    Initialize node representation $X =\text{Truncated-SVD}(\mathcal{G}^{'})$; \\
    Train the signed graph encoder $f_{sgnn}(\cdot)$ with $\mathcal{G}$ and node input $X$; \\
    Generate the node representation $H=f_{sgnn}(\mathcal{G})$; \\
    Obtain the positive information-enriched graph $\mathcal{G}_f^+$ via Algorithm 1; \\ 
    Obtain the negative information-enriched graph $\mathcal{G}_f^-$ via Algorithm 1; \\ 
    Produce the information-enriched graph $\mathcal{G}_f$ via merging $\mathcal{G}_f^+$ and $\mathcal{G}_f^-$; \\
    Obtain the encoding tree $\mathcal{T}$ of $\mathcal{G}_f$ for essential structure decoding via Algorithm~\ref{code:coding_tree}; \\
    \For{ each non-root node $u_\tau$ of $\mathcal{T}$}{
            Calculate $\mathcal{H}^{\mathcal{T}}\left(\mathcal{G}_f ;[u_\tau, u_r)\right)$ through Eq.7, $u_r$ is the root node of encoding tree $\mathcal{T}$; \\
            Assign sample weight $\mathbb{P}(u_\tau)$ to node $u_\tau$ through Eq.~8;\\}
    \For{each subtree rooted at $u_\tau$ in $\mathcal{T}$}{
        Obtain the sample number $s=\eta \times |u_\tau.children|$;\\
        Initialize $j=1$ \\
        \While{$j \leq s$}{
            Sample a leaf node pair $\left(u_m, u_n\right)$ through traversal in \S~3.4;\\
            \If{$u_m.parent == u_n.parent$} {
            $\mathcal{E}^{+'} = \mathcal{E}^{+'} \cup \{e_{mn}\}$;}
            \ElseIf{$u_m.parent\, != u_n.parent$} {
            $\mathcal{E}^{-'} = \mathcal{E}^{-'} \cup \{e_{mn}\}$;}
            $j$++;
        }
    }
    Update graph structure $\mathcal{G} \leftarrow \mathcal{G}^{'}$; \\ 
    $i$++; \\
}
Return $\mathcal{G}^{'}$, $f_{sgnn}(\cdot)$;\\
\end{algorithm}

\noindent \textbf{Runtime complexity of \framework.}
The overall time complexity is $O(n^2+(m+n)\log{n}+n)$, in which $n$ is the number of nodes and $m$ is the number of edges. 
Separately, in Sec. 3.2, the time complexity of calculating similarity matrix is $O(n^2)$ and of $k$ selection is $O(n)$. 
As analyzed in the main text, the runtime complexity of essential structure decoding in Sec. 3.3 is approximately $O((m+n)\log n)$.
As for the sampling process in Sec. 3.4, the time complexity can be proved as $O(2n)$.

\begin{table*}[!th]
\centering
\resizebox{\textwidth}{!}{%
\begin{tabular}{ll|cccc|cccc|cccc|cccc}
\hline \hline
\multicolumn{2}{l|}{Dataset} & \multicolumn{4}{c|}{Bitcoin\_OTC} & \multicolumn{4}{c|}{Bitcoin\_Alpha} & \multicolumn{4}{c|}{Epinions} & \multicolumn{4}{c}{Slashdot} \\ \hline
\multicolumn{2}{l|}{Noise (\%)} & 0 & 10 & 20 & 25 & 0 & 10 & 20 & 25 & 0 & 10 & 20 & 25 & 0 & 10 & 20 & 25 \\ \hline \hline
\multicolumn{1}{l|}{\multirow{2}{*}{SGCN}} & AUC & 84.56 & 78.43 & 74.33 & 69.65 & 84.30 & 75.49 & 71.57 & 69.57 & 79.81 & 75.70 & 72.12 & 69.53 & 85.83 & 77.32 & 73.20 & 70.16 \\ 
\multicolumn{1}{l|}{} & F1 & 94.17 & 81.95 & 78.56 & 73.48 & 94.43 & 82.58 & 76.21 & 73.34 & 92.43 & 84.19 & 77.54 & 72.88 & 88.21 & 80.17 & 73.22 & 71.54 \\ \hdashline
\multicolumn{1}{l|}{\multirow{2}{*}{RSGNN {\tiny(SGCN)}}} & AUC & 85.01 & 82.00 & 77.77 & 74.66 & 83.47 & 77.68 & 72.15 & 70.82 & 80.35 & 77.56 & 74.02 & 71.39 & 85.27 & 82.09 & 75.31 & 71.54 \\ 
\multicolumn{1}{l|}{} & F1 & 93.69 & 89.96 & 84.96 & 80.60 & 94.57 & 88.11 & 85.25 & 83.36 & 93.51 & 88.31 & 83.65 & 81.49 & 89.32 & 85.37 & 80.87 & 79.81 \\ \hdashline
\multicolumn{1}{l|}{\multirow{2}{*}{LRWSB {\tiny(SGCN)}}}& AUC & 86.11 & 81.98 & 77.92 & 75.04 & 84.74 & 77.39 & 72.48 & 70.60 & 80.53 & 77.15 & 73.32 & 70.84 & 85.02 & 81.39 & 74.76 & 70.51 \\ 
\multicolumn{1}{l|}{} & F1 & 94.39 & 90.03 & 85.61 & 82.42 & 94.62 & 88.57 & 85.33 & 83.18 & 93.43 & 87.86 & 81.55 & 80.35 & 88.64 & 83.49 & 78.57 & 76.68 \\ \hdashline
\multicolumn{1}{l|}{\multirow{2}{*}{RIDGE {\tiny(SGCN)}}} & AUC & 86.51 & 82.48 & 78.39 & 76.57 & 85.98 & 79.57 & 75.90 & 73.36 & 80.82 & 78.94 & 76.18 & 73.89 & 86.82 & 84.18 & 79.19 & 74.99 \\ 
\multicolumn{1}{l|}{} & F1 & 94.75 & 91.71 & 87.97 & 86.05 & 95.18 & 90.01 & 87.01 & 85.41 & 94.57 & 90.35 & 85.48 & 83.73 & 89.71 & 86.35 & 83.52 & 81.04 \\ \hdashline
\multicolumn{1}{l|}{\multirow{2}{*}{\textbf{\framework} {\tiny(SGCN)}}} & AUC & \textbf{87.96} & \textbf{82.87} & \textbf{79.36} & \textbf{76.73} & \textbf{86.32} & \textbf{79.89} & \textbf{76.45} & \textbf{73.84} & \textbf{82.97} & \textbf{80.09} & \textbf{76.64} & \textbf{74.39} & \textbf{86.85} & \textbf{85.61} & \textbf{79.48} & \textbf{75.76} \\ 
\multicolumn{1}{l|}{} & F1 & \textbf{95.33} & \textbf{91.89} & \textbf{88.74} & \textbf{86.68} & \textbf{95.87} & \textbf{91.13} & \textbf{88.45} & \textbf{86.73} & \textbf{95.20} & \textbf{90.98} & \textbf{86.85} & \textbf{83.91} & \textbf{90.67} & \textbf{86.99} & \textbf{84.05} & \textbf{81.84} \\ \hline \hline
\multicolumn{1}{l|}{\multirow{2}{*}{SNEA}} & AUC & 86.10 & 77.32 & 71.72 & 68.32 & 85.10 & 74.92 & 70.37 & 67.32 & 85.47 & 80.66 & 72.17 & 68.91 & 80.12 & 75.33 & 71.09 & 68.51 \\ 
\multicolumn{1}{l|}{} & F1 & 91.42 & 86.95 & 75.81 & 71.31 & 92.45 & 81.33 & 74.22 & 71.25 & 92.27 & 83.22 & 78.32 & 73.11 & 86.46 & 81.22 & 74.21 & 72.10 \\ \hdashline
\multicolumn{1}{l|}{\multirow{2}{*}{RSGNN {\tiny(SNEA)}}} & AUC & 87.32 & 80.32 & 75.69 & 73.26 & 83.47 & 78.27 & 72.69 & 70.33 & 85.33 & 82.39 & 78.05 & 74.22 & 80.03 & 77.48 & 73.28 & 71.99 \\ 
\multicolumn{1}{l|}{} & F1 & 92.35 & 89.21 & 83.26 & 80.20 & 93.34 & 86.23 & 83.24 & 80.32 & 92.78 & 88.32 & 84.62 & 80.49 & 87.21 & 83.21 & 80.77 & 78.42 \\ \hdashline
\multicolumn{1}{l|}{\multirow{2}{*}{LRWSB {\tiny(SNEA)}}} & AUC & 86.97 & 79.78 & 75.86 & 74.03 & 84.67 & 77.92 & 73.27 & 69.90 & 85.57 & 81.85 & 77.64 & 73.71 & 80.49 & 76.86 & 73.63 & 70.91 \\ 
\multicolumn{1}{l|}{} & F1 & 93.13 & 89.41 & 83.85 & 81.33 & 93.73 & 86.55 & 83.63 & 80.06 & 93.24 & 87.68 & 82.73 & 80.09 & 86.89 & 82.12 & 79.31 & 76.64 \\ \hdashline
\multicolumn{1}{l|}{\multirow{2}{*}{RIDGE {\tiny(SNEA)}}}  & AUC & 87.19 & 81.96 & 77.31 & 75.68 & 85.42 & 79.66 & 75.23 & 72.20 & 88.12 & 84.86 & 81.00 & 76.34 & 82.73 & 79.18 & 73.84 & 72.78 \\ 
\multicolumn{1}{l|}{} & F1 & 94.23 & 90.53 & 86.84 & 84.20 & 93.56 & 88.21 & 87.20 & 85.29 & 94.24 & 90.18 & 86.73 & 84.65 & 87.13 & 84.33 & 81.32 & 80.12 \\ \hdashline
\multicolumn{1}{l|}{\multirow{2}{*}{\textbf{\framework} {\tiny(SNEA)}}} & AUC & \textbf{88.09} & \textbf{82.84} & \textbf{77.73} & \textbf{75.91} & \textbf{86.18} & \textbf{80.91} & \textbf{77.58} & \textbf{73.48} & \textbf{88.39} & \textbf{85.08} & \textbf{81.32} & \textbf{78.63} & \textbf{83.44} & \textbf{79.86} & \textbf{74.59} & \textbf{73.57} \\ 
\multicolumn{1}{l|}{} & F1 & \textbf{95.54} & \textbf{91.09} & \textbf{86.91} & \textbf{84.38} & \textbf{94.82} & \textbf{90.39} & \textbf{87.52} & \textbf{85.69} & \textbf{95.27} & \textbf{91.94} & \textbf{89.41} & \textbf{86.43} & \textbf{88.75} & \textbf{85.44} & \textbf{82.93} & \textbf{80.27} \\ \hline \hline
\end{tabular}
}
\caption{\textbf{Variants of \framework~with different backbones.} \textbf{Bold} means the best performance within the same backbone. Std. is omitted for simplicity. F1 is the abbreviation of Binary-F1.}
\label{tab:backbones_all}
\end{table*}

\section{Detailed Experiment Setup}
\label{sec:experiment_setup}

\subsection{Summary of Datasets}
\label{sec:app_data}

We follow the standard signed graph robustness benchmark suite~\cite{derr2018signed,zhang2023rsgnn} and use four publicly released real-world signed networks spanning three distinct domains.

\noindent \textbf{Bitcoin trading platforms.}
\textit{Bitcoin\_Alpha}~\footnote{\url{http://www.btc-alpha.com}} and \textit{Bitcoin\_OTC}~\footnote{\url{http://www.bitcoin-otc.com}} are derived from two over-the-counter Bitcoin marketplaces. Because participants transact under pseudonyms, both platforms ask users to express their trust opinion of counterparties through scored ratings; an edge $(u_i, u_j)$ thus records whether user $u_i$ vouches for or distrusts user $u_j$, providing the polarity information used for sign prediction.

\noindent \textbf{Consumer review platform.}
\textit{Epinions}~\footnote{\url{http://www.epinions.com}} is collected from a general-purpose product review site, where each registered member maintains a personal ``web of trust'': directed declarations of which other members produce reliable reviews and which do not. The resulting graph captures opinion-based trust at population scale.

\noindent \textbf{Technology news/discussion platform.}
\textit{Slashdot}~\footnote{\url{http://www.slashdot.com}} is sampled from an online news aggregator centered on technology and science, where users may explicitly mark fellow members as \emph{friends} (positive tie) or \emph{foes} (negative tie). The network reflects social affinities formed through prolonged community participation.

For the Bitcoin datasets, raw user-to-user ratings are integer scores in $[-10, +10]$; following the established convention~\cite{derr2018signed}, we treat strictly positive scores as positive edges and strictly negative scores as negative edges. Summary statistics are reported in Table~\ref{tab:data-des}.

\subsection{Detailed Information for Baselines}
\label{sec:app_baseline}

\begin{itemize}
  \item \textbf{SGCN}~\cite{derr2018signed} is a foundational signed-graph encoder that adapts the GCN message-passing paradigm with a balance-theoretic neighbor aggregator distinguishing positive from negative neighbors; we also use it as the default backbone in our main experiments.
  \item \textbf{SNEA}~\cite{li2020learning} brings learned attention into the signed setting by re-weighting positive and negative neighbor messages with attention coefficients constrained to respect balance theory, in the spirit of GAT.
  \item \textbf{SDGNN}~\cite{huang2021sdgnn} targets signed \emph{directed} graphs by combining status theory and balance theory to derive direction-aware propagation rules.
  \item \textbf{MSGNN}~\cite{he2022msgnn} unifies the signed Laplacian and the magnetic Laplacian into a single magnetic signed Laplacian, enabling spectral message passing on signed directed graphs.
  \item \textbf{SE-SGformer}~\cite{li2025se} is a transformer-style signed-graph encoder with built-in interpretability that combines signed random-walk positional encodings with a $k$-NN-based decision head for explainable link sign prediction.
  \item \textbf{SGCL}~\cite{shu2021sgcl} adapts graph contrastive learning to signed graphs and relies on graph augmentations to expose the encoder to mild structural perturbations during training.
  \item \textbf{GS-GNN}~\cite{liu2021signed} departs from the strict two-camp prior of balance theory and uses a dual-channel GNN that fuses local and global signals; the authors report partial robustness as a side effect.
  \item \textbf{SBGCL}~\cite{zhang2023contrastive} specializes contrastive learning to the signed \emph{bipartite} graph setting and treats the contrastive objective as an additional robustness mechanism.
  \item \textbf{RSGNN}~\cite{zhang2023rsgnn} is the first explicitly robustness-oriented SGNN; it leverages three empirical signed-graph regularities to guide structure learning under random sign noise.
  \item \textbf{LRWSB}~\cite{minici2024link} is a semi-supervised pipeline that propagates polarity through multiscale social-balance constraints to support link sign prediction with sparse and noisy labels.
  \item \textbf{RIDGE}~\cite{wu2025toward} casts robust signed learning as a graph-information-bottleneck problem and jointly denoises both the input topology and the supervision targets.
\end{itemize}

\begin{table*}[!th]
\centering
\resizebox{\textwidth}{!}{%
\begin{tabular}{l|l|cccc|cccc|cccc|cccc}
\hline \hline
\multicolumn{2}{l|}{Dataset} & \multicolumn{4}{c|}{Bitcoin\_OTC} & \multicolumn{4}{c|}{Bitcoin\_Alpha} & \multicolumn{4}{c|}{Epinions} & \multicolumn{4}{c}{Slashdot} \\
\hline
\multicolumn{2}{l|}{Noise (\%)}
& 0 & 10 & 20 & 25
& 0 & 10 & 20 & 25
& 0 & 10 & 20 & 25
& 0 & 10 & 20 & 25 \\
\hline
\multirow{2}{*}{\framework}
& AUC & 87.96 & 82.87 & 79.36 & 76.73 & 86.32 & 79.89 & 76.45 & 73.84 & 82.97 & 80.09 & 76.64 & 74.39 & 86.85 & 85.61 & 79.48 & 75.76 \\
& F1  & 95.33 & 91.89 & 88.74 & 86.68 & 95.87 & 91.13 & 88.45 & 86.73 & 95.20 & 90.98 & 86.85 & 83.91 & 90.67 & 86.99 & 84.05 & 81.84 \\
\hline
\multirow{2}{*}{w/o~LCM}
& AUC & 86.71 & 80.86 & 77.54 & 73.39 & 84.74 & 76.78 & 72.69 & 70.33 & 81.38 & 77.62 & 73.85 & 71.12 & 85.02 & 82.74 & 76.92 & 73.01 \\
& F1  & 93.86 & 88.45 & 85.13 & 82.77 & 94.79 & 87.48 & 85.45 & 83.63 & 93.72 & 87.95 & 83.02 & 80.46 & 88.94 & 84.35 & 80.12 & 77.55 \\
\hline
\multirow{2}{*}{w/o~ESD\&UASO}
& AUC & 84.88 & 78.71 & 74.69 & 70.12 & 84.57 & 75.96 & 71.93 & 69.81 & 80.16 & 76.08 & 72.53 & 69.96 & 86.08 & 77.73 & 73.56 & 70.48 \\
& F1  & 94.46 & 82.34 & 79.08 & 74.11 & 94.71 & 83.06 & 76.78 & 73.92 & 92.86 & 84.73 & 78.11 & 73.46 & 88.63 & 80.86 & 74.02 & 72.15 \\
\hline
\multirow{2}{*}{\S3.2r/RandomAdd}
& AUC & 63.18 & 61.24 & 58.97 & 57.42 & 64.02 & 61.86 & 59.11 & 57.74 & 76.21 & 74.88 & 73.15 & 72.04 & 79.44 & 77.62 & 75.31 & 74.26 \\
& F1  & 71.30 & 67.31 & 62.98 & 60.40 & 73.95 & 69.23 & 63.92 & 61.27 & 88.67 & 83.71 & 78.35 & 75.43 & 82.13 & 79.56 & 76.50 & 75.07 \\
\hline
\multirow{2}{*}{\S3.3r/RBBT}
& AUC & 84.56 & 78.06 & 72.97 & 68.02 & 84.16 & 75.12 & 70.95 & 67.68 & 79.42 & 74.38 & 70.12 & 67.45 & 83.78 & 79.06 & 73.94 & 70.18 \\
& F1  & 93.05 & 80.69 & 76.76 & 72.49 & 93.46 & 82.24 & 75.33 & 70.55 & 91.84 & 83.02 & 78.05 & 74.17 & 87.22 & 79.45 & 74.08 & 70.93 \\
\hline
\multirow{2}{*}{\S3.3r/SPM}
& AUC & 85.48 & 77.74 & 72.84 & 70.73 & 86.04 & 81.82 & 77.49 & 73.99 & 81.92 & 78.75 & 75.04 & 72.41 & 85.89 & 83.42 & 78.12 & 74.36 \\
& F1  & 95.15 & 89.01 & 85.04 & 83.34 & 94.34 & 90.17 & 85.58 & 82.79 & 94.12 & 88.94 & 84.02 & 81.06 & 89.86 & 85.72 & 81.33 & 78.95 \\
\hline
\multirow{2}{*}{\S3.4r/RandSamp}
& AUC & 85.44 & 76.08 & 72.35 & 70.70 & 85.14 & 80.40 & 75.68 & 71.95 & 81.55 & 77.28 & 73.46 & 70.85 & 85.37 & 82.01 & 76.85 & 73.22 \\
& F1  & 94.66 & 88.38 & 82.97 & 80.79 & 94.32 & 89.22 & 83.11 & 79.70 & 93.68 & 87.15 & 81.94 & 78.88 & 89.75 & 84.22 & 79.46 & 76.88 \\
\hline \hline
\end{tabular}}
\caption{\textbf{Ablation study.} \texttt{w/o~LCM}: removes latent connection mining. \texttt{w/o~ESD\&UASO}: disables explicit denoising after LCM (the LCM-enhanced graph is fed directly to SGCN). \S3.2\texttt{r/RandomAdd}: replaces LCM with random link addition at a matched edge budget. \S3.3\texttt{r/RBBT}: replaces the entropy-guided encoding tree with a randomly constructed balanced binary tree. \S3.3\texttt{r/SPM}: replaces structural-entropy minimization with spectral clustering. \S3.4\texttt{r/RandSamp}: replaces uncertainty-aware sampling with random node-pair sampling. Std.\ omitted for clarity.}
\label{tab:ablation_full}
\end{table*}

\subsection{Runtime Complexity Comparison Among Robust SGNNs} 
\label{app:complexity_comp}
Omitting the complexity of the common signed graph encoder,
\begin{itemize}
    \item \textbf{RSGNN}: The runtime complexity of RSGNN can be simplified to $\mathcal{O}(n^3)$, as the $O(n^3)$ is derived from the training objective of high balance degree.

    \item \textbf{LRWSB}: The runtime complexity of LRWSB can be simplified to $\mathcal{O}(n^3+m)$, the main complexity comes from enumerating all transitive triads, which is also the main time consumed by LRWSB in experiments.
    
    \item \textbf{RIDGE}: The runtime complexity is $\mathcal{O}(n^2+m)$.
    
    \item \textbf{\framework}: The runtime complexity is $O(n^2+(m+n)\log{n}+n)$.
\end{itemize}

\begin{table*}[!th]
\centering
\resizebox{\linewidth}{!}{%
\begin{tabular}{lll|cccc|cccc|cccc|cccc}
\hline \hline
\multicolumn{3}{l|}{Dataset} & \multicolumn{4}{c|}{Bitcoin\_OTC} & \multicolumn{4}{c|}{Bitcoin\_Alpha} & \multicolumn{4}{c|}{Epinions} & \multicolumn{4}{c}{Slashdot} \\ \hline
\multicolumn{3}{l|}{Noise(\%)} & 5 & 10 & 15 & 20 & 5 & 10 & 15 & 20 & 5 & 10 & 15 & 20 & 5 & 10 & 15 & 20 \\ \hline
\multicolumn{1}{l|}{\multirow{24}{*}{basic SGNN}} & \multicolumn{1}{l|}{\multirow{4}{*}{SiNE}} & AUC & 76.17 & 74.98 & 71.55 & 68.17 & 74.18 & 68.73 & 67.12 & 65.17 & 78.12 & 74.25 & 72.77 & 69.17 & 73.27 & 69.17 & 64.17 & 62.15 \\
\multicolumn{1}{l|}{} & \multicolumn{1}{l|}{} & Macro-F1 & 66.17 & 62.37 & 57.94 & 55.84 & 58.15 & 52.17 & 49.15 & 47.58 & 65.05 & 61.18 & 58.84 & 57.17 & 64.24 & 58.15 & 54.17 & 51.68 \\
\multicolumn{1}{l|}{} & \multicolumn{1}{l|}{} & Micro-F1 & 77.35 & 73.15 & 69.43 & 67.27 & 71.35 & 65.95 & 61.57 & 59.85 & 76.27 & 69.17 & 66.13 & 63.77 & 70.12 & 64.15 & 60.15 & 58.55 \\
\multicolumn{1}{l|}{} & \multicolumn{1}{l|}{} & Binary-F1 & 85.23 & 83.04 & 80.94 & 78.43 & 82.43 & 75.77 & 74.82 & 72.93 & 84.45 & 78.74 & 76.85 & 74.46 & 79.85 & 74.64 & 69.17 & 69.14 \\ \cline{2-19} 
\multicolumn{1}{l|}{} & \multicolumn{1}{l|}{\multirow{4}{*}{SGCN}} & AUC & 77.58 & 75.08 & 72.75 & 69.82 & 73.58 & 69.17 & 68.52 & 65.32 & 77.15 & 73.87 & 71.47 & 68.85 & 74.37 & 68.97 & 64.92 & 63.44 \\
\multicolumn{1}{l|}{} & \multicolumn{1}{l|}{} & Macro-F1 & 64.75 & 61.47 & 58.18 & 56.25 & 56.43 & 51.28 & 48.32 & 47.08 & 66.07 & 61.22 & 58.47 & 56.02 & 63.37 & 57.14 & 54.08 & 52.02 \\
\multicolumn{1}{l|}{} & \multicolumn{1}{l|}{} & Micro-F1 & 78.25 & 74.77 & 70.63 & 68.36 & 72.65 & 66.04 & 62.02 & 60.25 & 77.37 & 70.35 & 67.14 & 64.56 & 71.95 & 65.15 & 60.22 & 59.35 \\
\multicolumn{1}{l|}{} & \multicolumn{1}{l|}{} & Binary-F1 & 86.64 & 84.05 & 81.07 & 79.22 & 81.37 & 76.82 & 75.65 & 73.43 & 85.25 & 79.73 & 77.04 & 74.94 & 80.94 & 75.25 & 70.96 & 70.25 \\ \cline{2-19} 
\multicolumn{1}{l|}{} & \multicolumn{1}{l|}{\multirow{4}{*}{SNEA}} & AUC & 78.18 & 75.15 & 73.55 & 70.42 & 74.25 & 69.98 & 69.17 & 66.97 & 78.37 & 74.25 & 71.52 & 68.95 & 75.28 & 69.94 & 65.95 & 64.12 \\
\multicolumn{1}{l|}{} & \multicolumn{1}{l|}{} & Macro-F1 & 65.18 & 62.82 & 59.38 & 56.94 & 57.98 & 52.35 & 49.82 & 48.85 & 67.28 & 62.35 & 58.92 & 56.74 & 64.77 & 58.28 & 55.67 & 52.54 \\
\multicolumn{1}{l|}{} & \multicolumn{1}{l|}{} & Micro-F1 & 79.55 & 75.35 & 71.55 & 69.85 & 73.22 & 67.34 & 63.05 & 61.34 & 78.45 & 71.15 & 68.35 & 65.73 & 72.03 & 66.45 & 61.93 & 60.65 \\
\multicolumn{1}{l|}{} & \multicolumn{1}{l|}{} & Binary-F1 & 87.72 & 85.34 & 82.55 & 80.97 & 82.73 & 77.55 & 76.36 & 74.84 & 86.34 & 80.97 & 78.46 & 75.83 & 81.34 & 76.45 & 71.86 & 71.35 \\ \cline{2-19} 
\multicolumn{1}{l|}{} & \multicolumn{1}{l|}{\multirow{4}{*}{BESIDE}} & AUC & 83.77 & 80.34 & 77.17 & 74.15 & 79.78 & 75.64 & 73.24 & 69.72 & 80.78 & 74.74 & 72.07 & 69.92 & 78.37 & 76.27 & 73.97 & 71.57 \\
\multicolumn{1}{l|}{} & \multicolumn{1}{l|}{} & Macro-F1 & 72.32 & 64.52 & 59.18 & 55.62 & 63.38 & 60.42 & 54.92 & 51.34 & 69.54 & 66.02 & 63.34 & 60.72 & 68.77 & 67.47 & 64.34 & 60.52 \\
\multicolumn{1}{l|}{} & \multicolumn{1}{l|}{} & Micro-F1 & 88.42 & 82.65 & 78.75 & 74.05 & 89.57 & 85.82 & 80.85 & 76.32 & 83.63 & 79.35 & 76.92 & 73.35 & 83.67 & 80.97 & 78.35 & 74.23 \\
\multicolumn{1}{l|}{} & \multicolumn{1}{l|}{} & Binary-F1 & 93.54 & 90.43 & 87.12 & 84.24 & 92.13 & 91.46 & 89.83 & 87.94 & 90.02 & 88.17 & 84.15 & 81.44 & 87.85 & 85.15 & 82.12 & 80.17 \\ \cline{2-19} 
\multicolumn{1}{l|}{} & \multicolumn{1}{l|}{\multirow{4}{*}{SDGNN}} & AUC & 85.62 & 82.62 & 79.64 & 75.65 & 80.34 & 77.95 & 74.62 & 71.82 & 82.65 & 79.85 & 78.17 & 75.87 & 82.82 & 76.95 & 73.95 & 69.77 \\
\multicolumn{1}{l|}{} & \multicolumn{1}{l|}{} & Macro-F1 & 69.24 & 63.22 & 58.28 & 53.97 & 64.85 & 57.48 & 54.74 & 51.24 & 70.37 & 68.94 & 65.94 & 63.62 & 68.62 & 63.38 & 59.84 & 57.02 \\
\multicolumn{1}{l|}{} & \multicolumn{1}{l|}{} & Micro-F1 & 86.74 & 81.45 & 76.54 & 70.85 & 87.56 & 83.05 & 79.64 & 73.72 & 86.15 & 83.77 & 80.94 & 76.93 & 85.75 & 80.53 & 77.07 & 73.23 \\
\multicolumn{1}{l|}{} & \multicolumn{1}{l|}{} & Binary-F1 & 92.27 & 88.94 & 85.65 & 81.74 & 92.44 & 89.84 & 87.15 & 83.95 & 91.93 & 90.35 & 88.34 & 85.54 & 91.64 & 88.15 & 85.65 & 82.83 \\ \cline{2-19} 
\multicolumn{1}{l|}{} & \multicolumn{1}{l|}{\multirow{4}{*}{SDGCN}} & AUC & 84.17 & 81.08 & 78.54 & 73.02 & 80.07 & 77.87 & 74.35 & 69.28 & 80.57 & 78.27 & 76.57 & 74.28 & 80.12 & 74.02 & 70.94 & 67.02 \\
\multicolumn{1}{l|}{} & \multicolumn{1}{l|}{} & Macro-F1 & 68.42 & 63.82 & 57.42 & 52.34 & 64.22 & 56.84 & 53.93 & 50.74 & 65.87 & 63.62 & 61.02 & 60.72 & 67.78 & 62.52 & 58.22 & 56.64 \\
\multicolumn{1}{l|}{} & \multicolumn{1}{l|}{} & Micro-F1 & 86.45 & 80.45 & 76.65 & 71.72 & 87.37 & 82.17 & 78.85 & 73.25 & 85.36 & 82.25 & 79.77 & 75.24 & 84.23 & 79.87 & 76.34 & 72.83 \\
\multicolumn{1}{l|}{} & \multicolumn{1}{l|}{} & Binary-F1 & 92.73 & 88.46 & 85.76 & 82.72 & 92.78 & 88.92 & 86.95 & 82.72 & 90.77 & 90.57 & 88.57 & 84.93 & 90.83 & 87.72 & 84.25 & 81.15 \\ \hline

\multicolumn{1}{l|}{\multirow{20}{*}{Attack-tolerant SGNN}} & \multicolumn{1}{l|}{\multirow{4}{*}{RSGNN}} & AUC & 79.58 & 74.57 & 69.27 & 66.07 & 74.59 & 70.68 & 61.94 & 60.22 & 75.32 & 74.14 & 72.52 & 69.85 & 71.88 & 65.68 & 63.72 & 59.72 \\
\multicolumn{1}{l|}{} & \multicolumn{1}{l|}{} & Macro-F1 & 65.78 & 58.44 & 54.82 & 51.98 & 58.42 & 53.27 & 50.18 & 48.32 & 67.34 & 64.37 & 62.05 & 59.67 & 64.88 & 58.17 & 55.52 & 52.12 \\
\multicolumn{1}{l|}{} & \multicolumn{1}{l|}{} & Micro-F1 & 79.74 & 71.37 & 67.84 & 64.27 & 75.65 & 68.05 & 66.02 & 63.05 & 77.33 & 73.45 & 70.65 & 68.35 & 74.47 & 67.15 & 63.75 & 60.05 \\
\multicolumn{1}{l|}{} & \multicolumn{1}{l|}{} & Binary-F1 & 87.64 & 81.55 & 79.05 & 76.22 & 85.36 & 79.87 & 78.65 & 76.34 & 85.45 & 82.37 & 80.13 & 78.33 & 82.22 & 77.64 & 74.63 & 71.62 \\ \cline{2-19} 
\multicolumn{1}{l|}{} & \multicolumn{1}{l|}{\multirow{4}{*}{SGCL}} & AUC & 84.54 & 80.95 & 78.22 & 74.02 & 80.78 & 76.19 & 72.52 & 69.14 & 80.38 & 78.85 & 74.47 & 71.32 & 81.52 & 74.62 & 69.14 & 65.84 \\
\multicolumn{1}{l|}{} & \multicolumn{1}{l|}{} & Macro-F1 & 72.14 & 66.15 & 60.95 & 57.12 & 65.42 & 60.52 & 56.85 & 53.17 & 66.65 & 65.32 & 61.62 & 58.77 & 65.02 & 56.15 & 50.04 & 50.05 \\
\multicolumn{1}{l|}{} & \multicolumn{1}{l|}{} & Micro-F1 & 90.77 & 85.45 & 81.32 & 77.34 & 91.62 & 88.45 & 85.62 & 80.54 & 84.75 & 82.15 & 77.55 & 73.82 & 82.84 & 75.75 & 72.24 & 70.05 \\
\multicolumn{1}{l|}{} & \multicolumn{1}{l|}{} & Binary-F1 & 94.44 & 91.97 & 89.43 & 86.62 & 93.55 & 91.72 & 90.05 & 87.34 & 91.22 & 89.54 & 86.33 & 83.74 & 89.92 & 85.56 & 83.34 & 81.66 \\ \cline{2-19} 
\multicolumn{1}{l|}{} & \multicolumn{1}{l|}{\multirow{4}{*}{UGCL}} & AUC & 86.07 & 83.24 & 79.55 & 76.58 & 82.62 & 78.47 & 74.82 & 72.48 & 83.57 & 81.22 & 78.75 & 77.15 & 84.74 & 77.75 & 73.62 & 69.15 \\
\multicolumn{1}{l|}{} & \multicolumn{1}{l|}{} & Macro-F1 & 75.54 & 68.67 & 64.07 & 59.48 & 67.23 & 62.22 & 57.72 & 54.22 & 68.42 & 67.84 & 66.37 & 64.62 & 69.44 & 66.54 & 63.92 & 58.75 \\
\multicolumn{1}{l|}{} & \multicolumn{1}{l|}{} & Micro-F1 & 91.53 & 86.65 & 82.37 & 77.55 & 92.12 & 88.35 & 84.55 & 79.95 & 87.23 & 86.75 & 85.35 & 83.25 & 87.35 & 85.36 & 83.04 & 78.23 \\
\multicolumn{1}{l|}{} & \multicolumn{1}{l|}{} & Binary-F1 & 95.34 & 92.35 & 89.67 & 86.45 & 95.76 & 93.67 & 91.32 & 87.54 & 92.84 & 92.45 & 91.55 & 90.15 & 92.75 & 91.53 & 90.14 & 87.07 \\ \cline{2-19} 
\multicolumn{1}{l|}{} & \multicolumn{1}{l|}{\multirow{4}{*}{BA-SGCL}} & AUC & 87.78 & 84.72 & 81.38 & 79.22 & 84.65 & 79.92 & 77.12 & 74.74 & 85.27 & 84.48 & 80.32 & 78.82 & 85.65 & 80.12 & 77.05 & 76.47 \\
\multicolumn{1}{l|}{} & \multicolumn{1}{l|}{} & Macro-F1 & 78.18 & 69.88 & 64.52 & 61.15 & 69.04 & 65.23 & 59.98 & 57.47 & 72.07 & 73.25 & 70.37 & 67.77 & 74.82 & 73.24 & 68.47 & 65.85 \\
\multicolumn{1}{l|}{} & \multicolumn{1}{l|}{} & Micro-F1 & 92.27 & 85.93 & 81.37 & 77.46 & 92.94 & 90.34 & 84.32 & 80.85 & 87.15 & 86.05 & 84.54 & 82.15 & 87.44 & 87.05 & 83.94 & 78.14 \\
\multicolumn{1}{l|}{} & \multicolumn{1}{l|}{} & Binary-F1 & 95.74 & 91.85 & 88.93 & 86.33 & 96.23 & 94.58 & 91.63 & 88.05 & 92.75 & 91.84 & 90.87 & 89.35 & 92.65 & 91.06 & 90.57 & 86.34 \\ \cline{2-19}

\multicolumn{1}{l|}{} & \multicolumn{1}{l|}{\multirow{4}{*}{RIDGE}} & AUC & 89.12 & 86.25 & 83.15 & 81.05 & 86.34 & 81.52 & 78.95 & 76.82 & 86.85 & 85.66 & 82.17 & 80.56 & 87.21 & 81.85 & 78.94 & 77.65 \\
\multicolumn{1}{l|}{} & \multicolumn{1}{l|}{} & Macro-F1 & 79.35 & 71.25 & 66.53 & 63.18 & 70.85 & 67.15 & 61.88 & 59.54 & 72.85 & 72.44 & 70.92 & 69.27 & 75.27 & 74.95 & 70.25 & 67.47 \\
\multicolumn{1}{l|}{} & \multicolumn{1}{l|}{} & Micro-F1 & 93.13 & 87.45 & 82.87 & 79.15 & 93.59 & 91.23 & 85.95 & 82.13 & 87.36 & 86.75 & 85.71 & 83.65 & 87.75 & 87.15 & 85.26 & 79.85 \\
\multicolumn{1}{l|}{} & \multicolumn{1}{l|}{} & Binary-F1 & 96.15 & 92.54 & 90.12 & 87.85 & 96.75 & 95.24 & 92.45 & 89.26 & 93.01 & 92.56 & 91.62 & 90.18 & 93.05 & 91.84 & 91.22 & 88.63 \\ \hline

\multicolumn{1}{l|}{\multirow{4}{*}{Ours}} & \multicolumn{1}{l|}{\multirow{4}{*}{\framework}} & AUC & \textbf{89.74} & \textbf{86.93} & \textbf{84.12} & \textbf{81.90} & \textbf{87.18} & \textbf{82.03} & \textbf{79.67} & \textbf{77.80} & \textbf{87.76} & \textbf{86.42} & \textbf{82.74} & \textbf{81.15} & \textbf{87.78} & \textbf{82.56} & \textbf{79.64} & \textbf{78.24} \\
\multicolumn{1}{l|}{} & \multicolumn{1}{l|}{} & Macro-F1 & \textbf{80.13} & \textbf{72.04} & \textbf{67.03} & \textbf{63.88} & \textbf{72.45} & \textbf{67.76} & \textbf{62.51} & \textbf{60.16} & \textbf{73.68} & \textbf{73.38} & \textbf{71.58} & \textbf{70.14} & \textbf{75.90} & \textbf{75.01} & \textbf{71.87} & \textbf{68.86} \\
\multicolumn{1}{l|}{} & \multicolumn{1}{l|}{} & Micro-F1 & \textbf{93.66} & \textbf{88.30} & \textbf{83.98} & \textbf{80.07} & \textbf{94.22} & \textbf{91.95} & \textbf{86.89} & \textbf{83.94} & \textbf{88.32} & \textbf{87.37} & \textbf{86.35} & \textbf{84.24} & \textbf{88.29} & \textbf{88.05} & \textbf{86.81} & \textbf{82.47} \\
\multicolumn{1}{l|}{} & \multicolumn{1}{l|}{} & Binary-F1 & \textbf{96.71} & \textbf{93.25} & \textbf{90.95} & \textbf{88.72} & \textbf{97.49} & \textbf{95.90} & \textbf{93.29} & \textbf{89.83} & \textbf{93.73} & \textbf{93.10} & \textbf{92.52} & \textbf{90.68} & \textbf{93.94} & \textbf{92.36} & \textbf{91.33} & \textbf{89.20} \\
\hline \hline
\end{tabular}%
}
\caption{Results of \framework along with baselines under adversarial noise. Bold indicates the best performance over all methods.}
\label{tab:ad_results}
\end{table*}

As can be seen, the runtime complexity of our method is comparable to the other robust SGNNs and consistent with the computation resource consumption in detailed training usage analysis.

\subsection{Experiment Environment}
\label{sec:experiment_env}
The software framework includes Python 3.8.12, Pytorch 1.12, CUDA 11.0, and Pytorch-Geometric 2.5.2.
The hardware includes Intel(R) Xeon(R) Silver 4214R CPU, 128GB RAM, and NVIDIA RTX 3090 GPU.

\section{Additional Experiments and Analysis}
\label{sec:more_experiment}
\subsection{Variants with Different Backbones}
\label{sec:backbones_all}
Table~\ref{tab:backbones_all} shows the average AUC and Binary-F1 of \framework~incorporating with SGCN and SNEA on link sign prediction. As can be seen, \framework~consistently enhances performance compared to the basic encoder under various levels of noise. 
Moreover, while other robust SGNNs also demonstrate robustness in mitigating noise, \framework~still shows significant performance improvement even in the absence of noise. In summary, through structural entropy-guided essential structural optimization, \framework~not only shows significant robustness in noisy environments but also demonstrates strong capabilities in signed graph representation learning.

\subsection{Ablation Study}
\label{sec-app:ablation_study}
Table~\ref{tab:ablation_full} reports the full ablation results across all four datasets, extending the main-text analysis (Bitcoin\_OTC and Bitcoin\_Alpha) to Epinions and Slashdot. Consistent trends are observed across all four datasets and noise levels. (i) Removing latent connection mining (\texttt{w/o LCM}) leads to a systematic performance drop, confirming its role in enriching structural information prior to decoding. (ii) Disabling explicit denoising after LCM (\texttt{w/o ESD\&UASO}) produces only marginal gains over vanilla SGCN, showing that latent connection mining alone is insufficient and that the main robustness gains come from the subsequent explicit denoising stage. (iii) Replacing LCM with random link addition at a matched edge budget (\S3.2\texttt{r/RandomAdd}) severely degrades performance, indicating that the gains of \framework arise from \emph{informative} latent connections guided by structural entropy rather than from densification alone; the downstream denoising modules cannot recover from indiscriminate random augmentation. (iv) Replacing the entropy-guided encoding tree with a randomly constructed balanced binary tree (\S3.3\texttt{r/RBBT}) or with spectral clustering (\S3.3\texttt{r/SPM}) further degrades performance, with \texttt{r/RBBT} consistently exhibiting the largest decline, highlighting the importance of entropy-guided hierarchy construction. (v) Substituting uncertainty-aware sampling with random node-pair sampling (\S3.4\texttt{r/RandSamp}) results in notable degradation, particularly under higher noise ratios, demonstrating the necessity of entropy-driven sampling in structure recovery. Overall, these results consistently validate the contribution of each component in \framework across diverse datasets and robustness settings.



\subsection{Adversarial Noise}
\label{sec:adv_noise}
Beyond the random sign-flip noise studied in the main text, we further evaluate \framework against an \emph{adversarially} corrupted topology. Standard adversarial-attack tools developed for unsigned graphs, such as Nettack~\cite{zugner2018adversarial} and Metattack~\cite{zugner2019adversarial}, depend on labeled nodes and node features and therefore do not transfer to signed graph benchmarks, which carry only topology. We instead adopt the Balance Attack of~\cite{zhou2024black}, which is purpose-built for signed graphs and degrades the structure by lowering its balance-theoretic balance degree.

\begin{figure*}[!htbp]
\centering
\includegraphics[width=\linewidth]{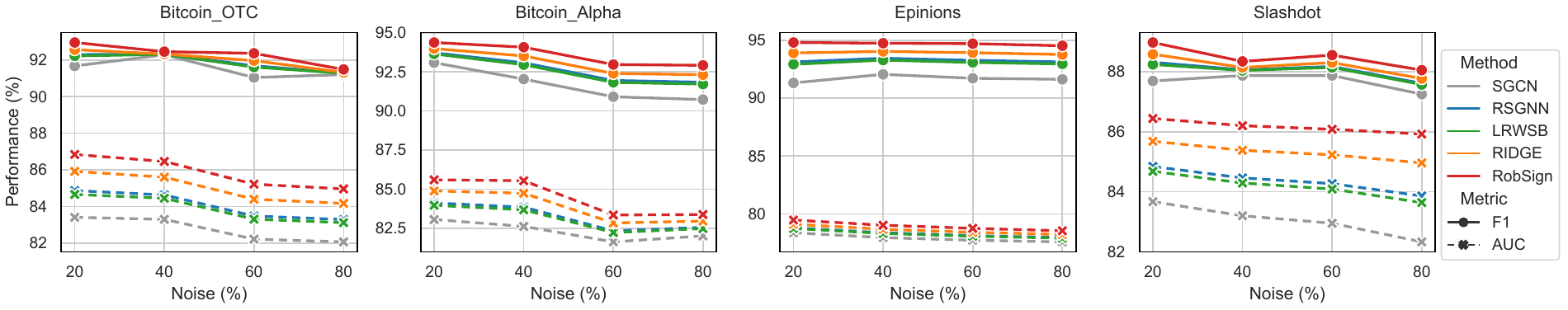}
\caption{AUC (dashed) and Binary-F1 (solid) under \textbf{random edge addition} across four datasets. Noise level (\%) denotes the ratio of randomly inserted edges relative to the original edge count.}
\label{fig:edge_add}
\end{figure*}

\begin{figure*}[!htbp]
\centering
\includegraphics[width=\linewidth]{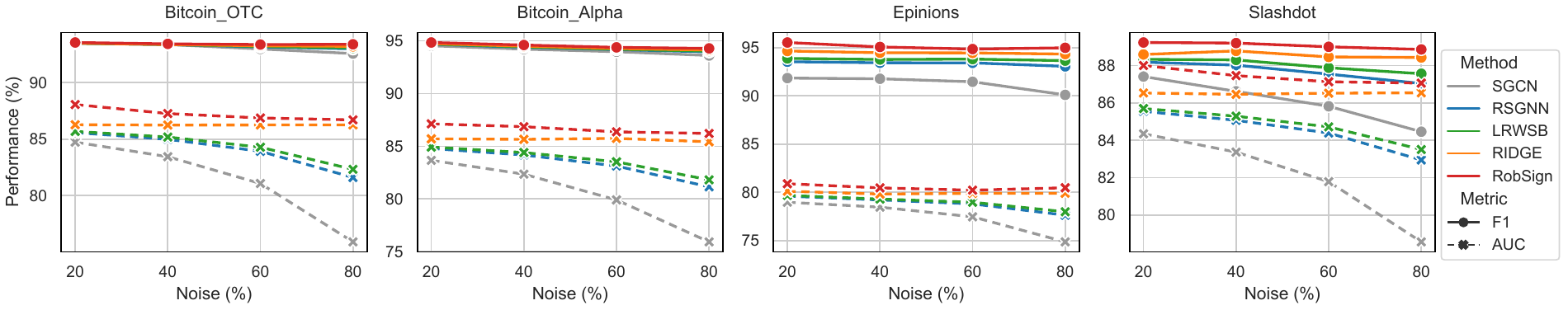}
\caption{AUC (dashed) and Binary-F1 (solid) under \textbf{random edge deletion} across four datasets. Noise level (\%) denotes the ratio of randomly removed edges relative to the original edge count.}
\label{fig:edge_del}
\end{figure*}

\begin{figure*}[!htbp]
  \centering
  \begin{subfigure}{.24\linewidth}
    \centering
    \includegraphics[width=\linewidth]{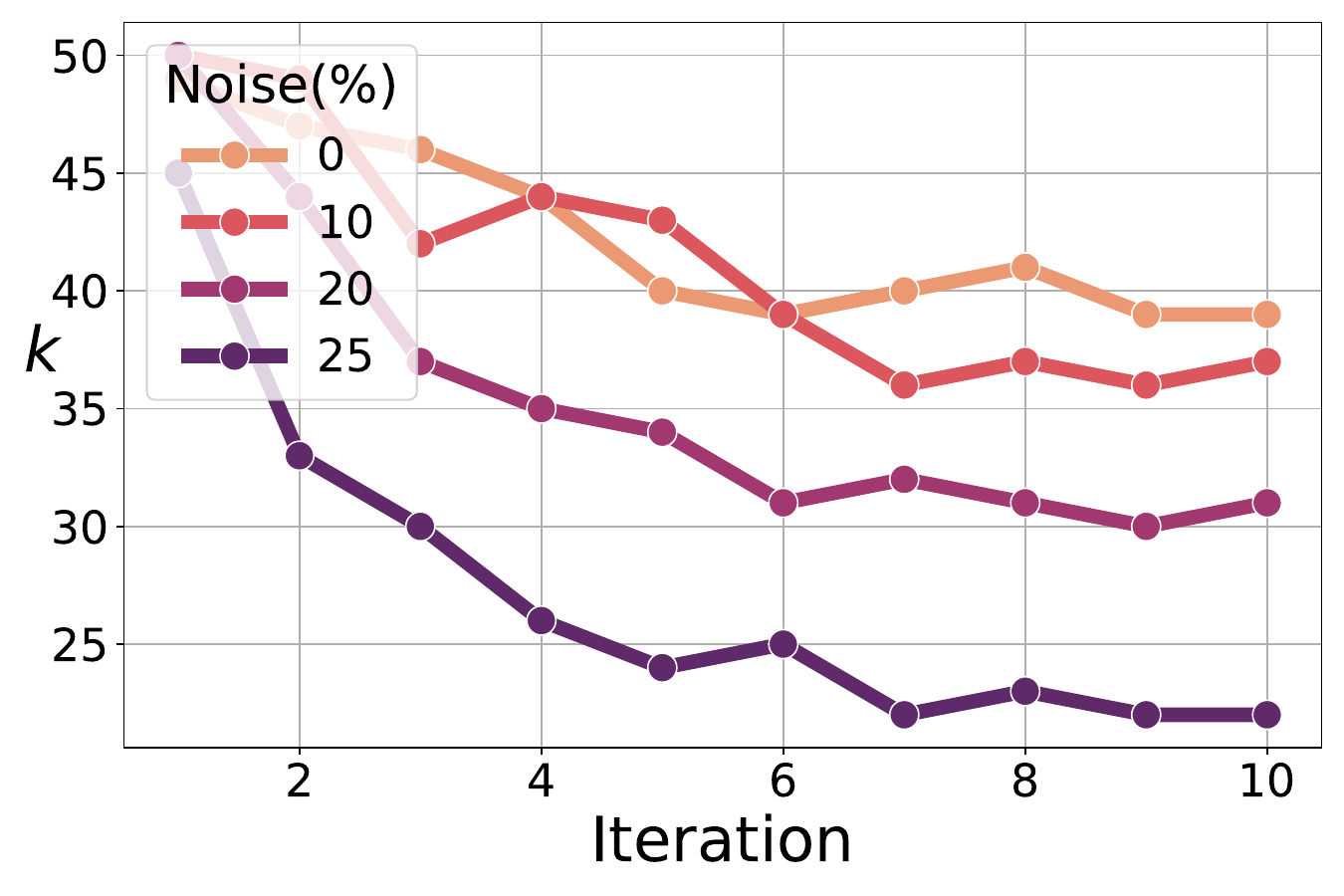}
    \label{fig:posk_otc_2}
    \vspace{-15pt}
    \caption{Bitcoin\_OTC.}
  \end{subfigure} 
  \begin{subfigure}{.24\linewidth}
    \centering
    \includegraphics[width=\linewidth]{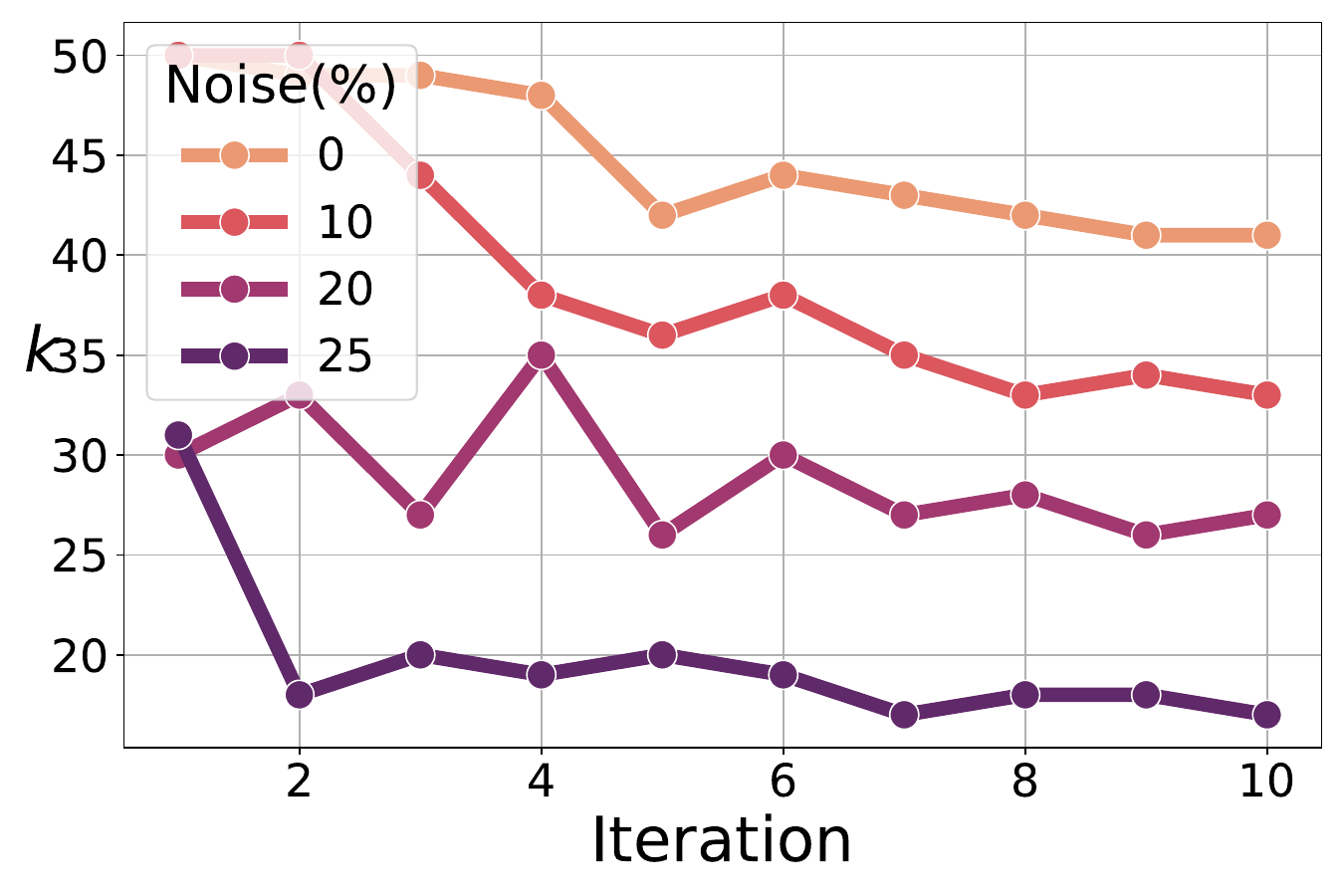}
    \label{fig:posk_alpha_2}
    \vspace{-15pt}
    \caption{Bitcoin\_Alpha.}
  \end{subfigure}
  \begin{subfigure}{.24\linewidth}
    \centering
    \includegraphics[width=\linewidth]{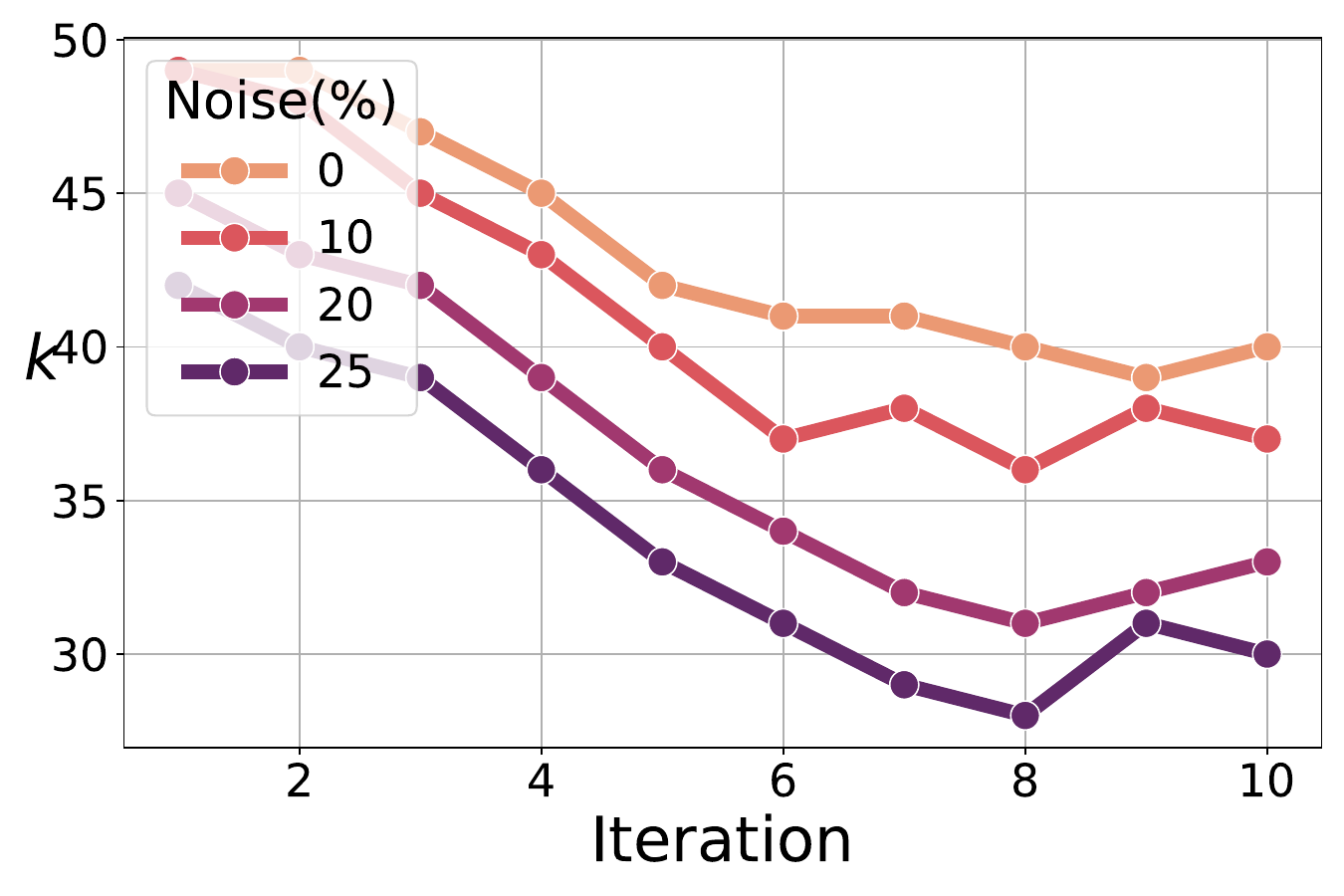}
    \label{fig:posk_epininos_2}
    \vspace{-15pt}
    \caption{Epinions.}
  \end{subfigure} 
  \begin{subfigure}{.24\linewidth}
    \centering
    \includegraphics[width=\linewidth]{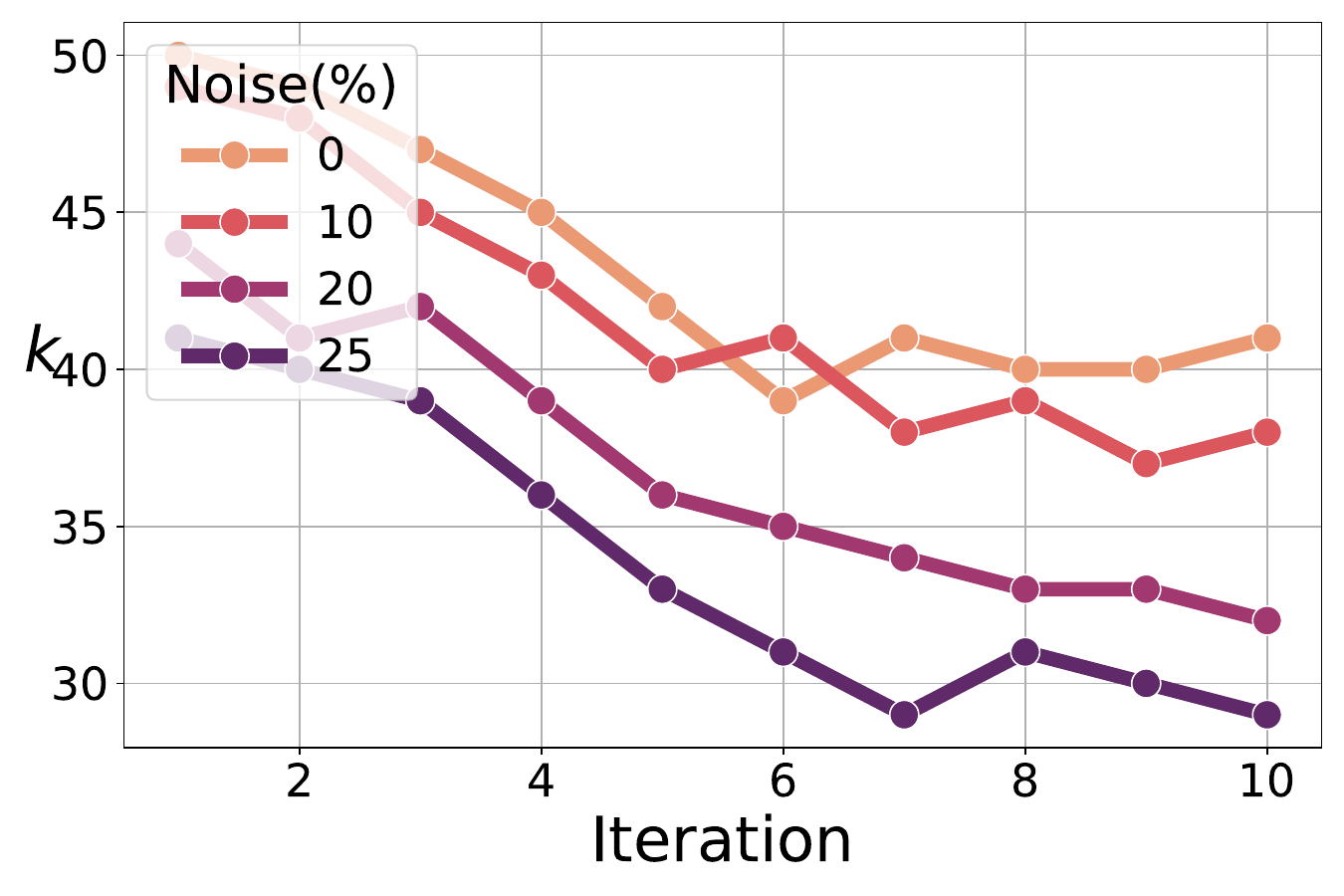}
    \label{fig:posk_slashdot_2}
    \vspace{-15pt}
    \caption{Slashdot.}
  \end{subfigure}
  \caption{The $k$ selection for positive neighbors in \S\ref{sec:step1}.}
  \label{fig:k_select_app}
\end{figure*}

\begin{figure*}[!htbp]
  \centering
  \begin{subfigure}{0.5\linewidth}
    \centering
    \includegraphics[width=\linewidth]{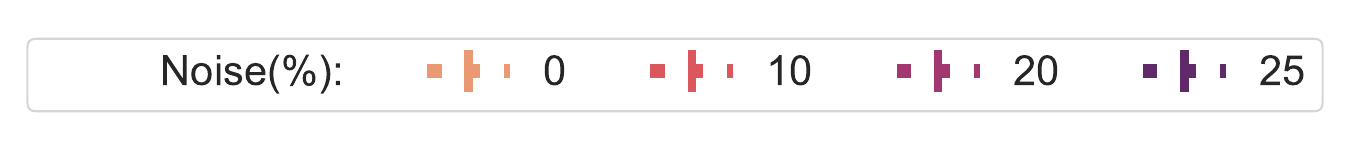}
    \label{fig:treeK_legend_2}
    \vspace{-15pt}
  \end{subfigure} \\
  \begin{subfigure}{.24\linewidth}
    \centering
    \includegraphics[width=\linewidth]{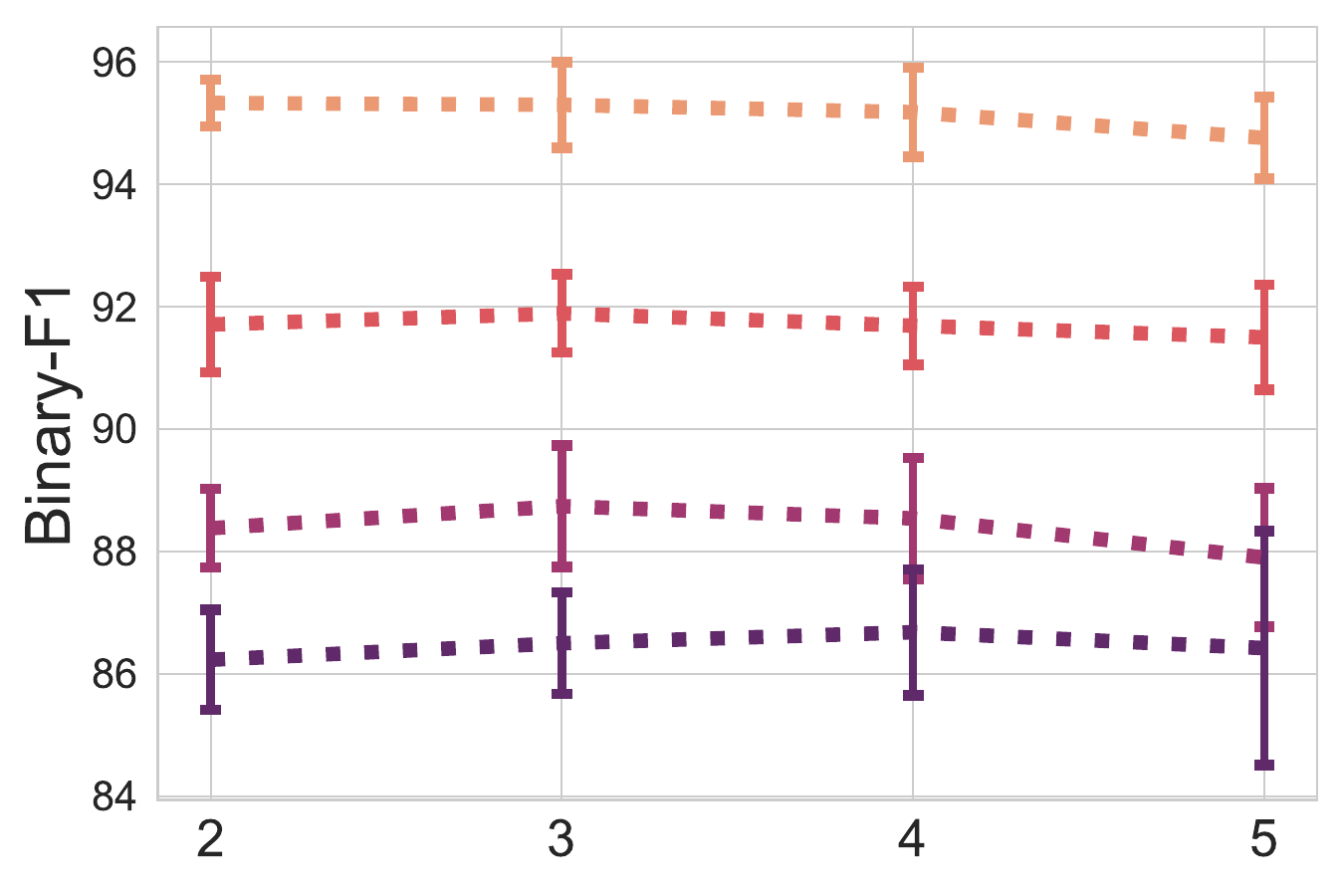}
    \label{fig:treek_otc_2}
    \vspace{-15pt}
    \caption{Bitcoin\_OTC.}
  \end{subfigure} 
  \begin{subfigure}{.24\linewidth}
    \centering
    \includegraphics[width=\linewidth]{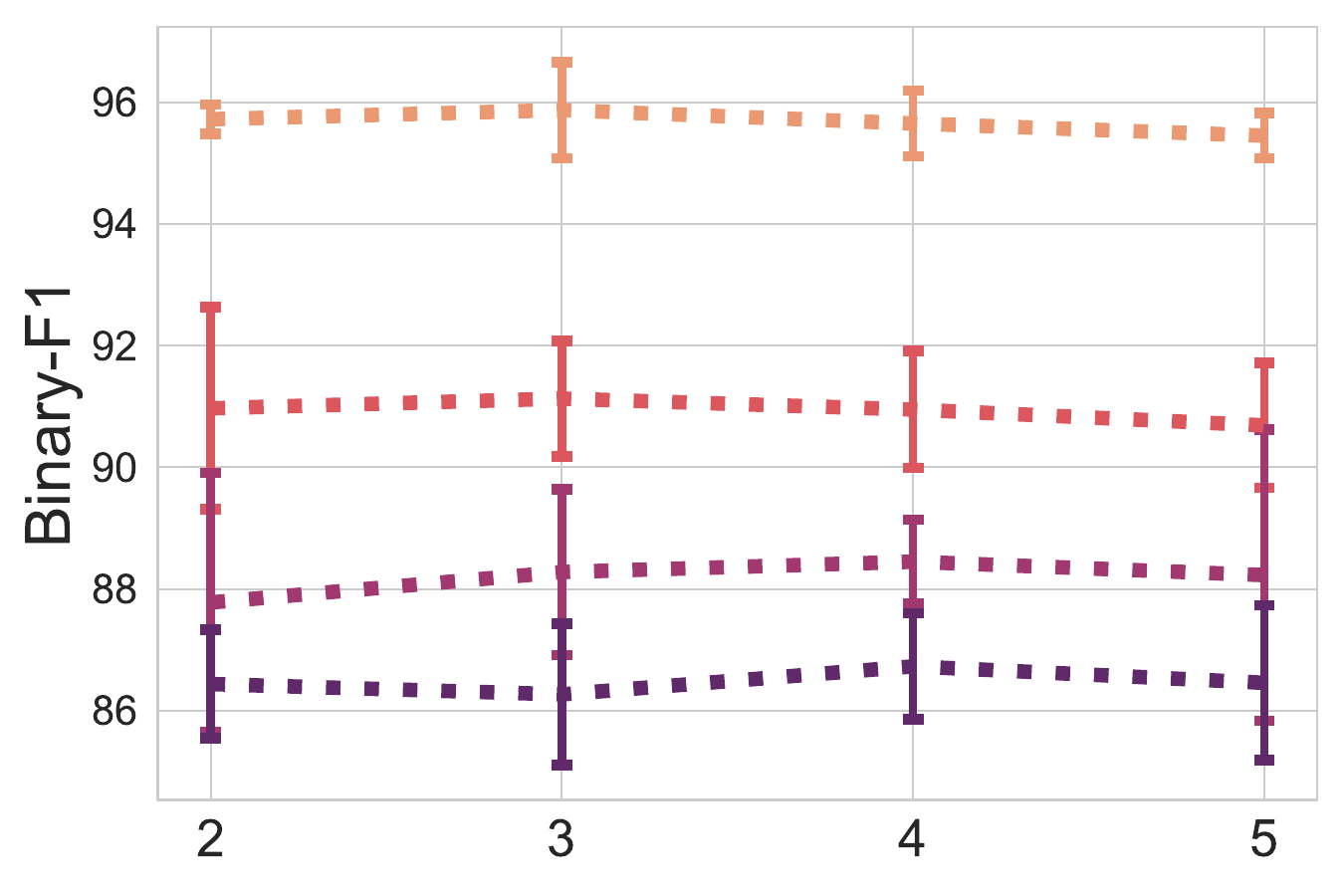}
    \label{fig:treek_alpha_2}
    \vspace{-15pt}
    \caption{Bitcoin\_Alpha.}
  \end{subfigure}
  \begin{subfigure}{.24\linewidth}
    \centering
    \includegraphics[width=\linewidth]{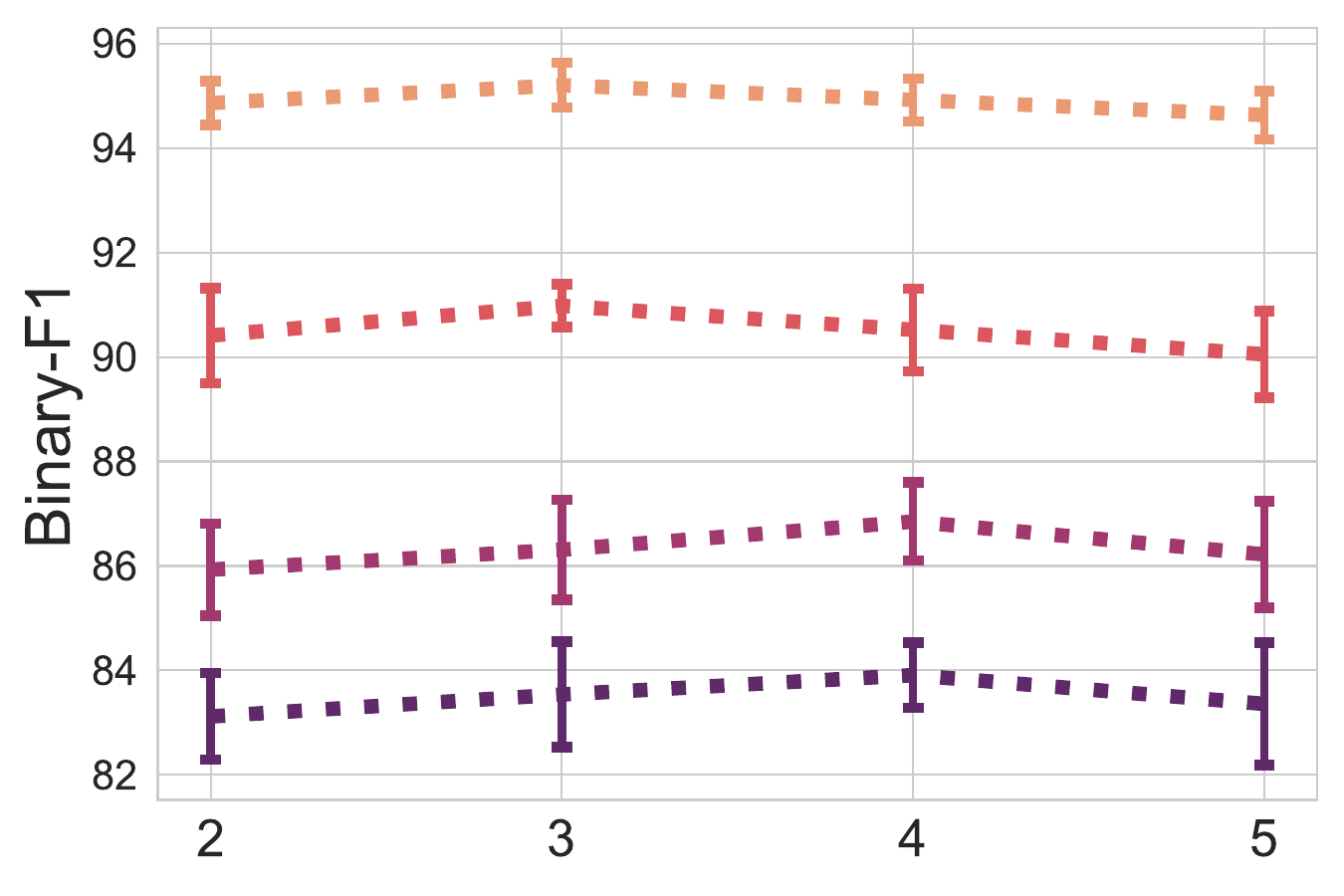}
    \label{fig:treek_epinions_2}
    \vspace{-15pt}
    \caption{Epinions.}
  \end{subfigure} 
  \begin{subfigure}{.24\linewidth}
    \centering
    \includegraphics[width=\linewidth]{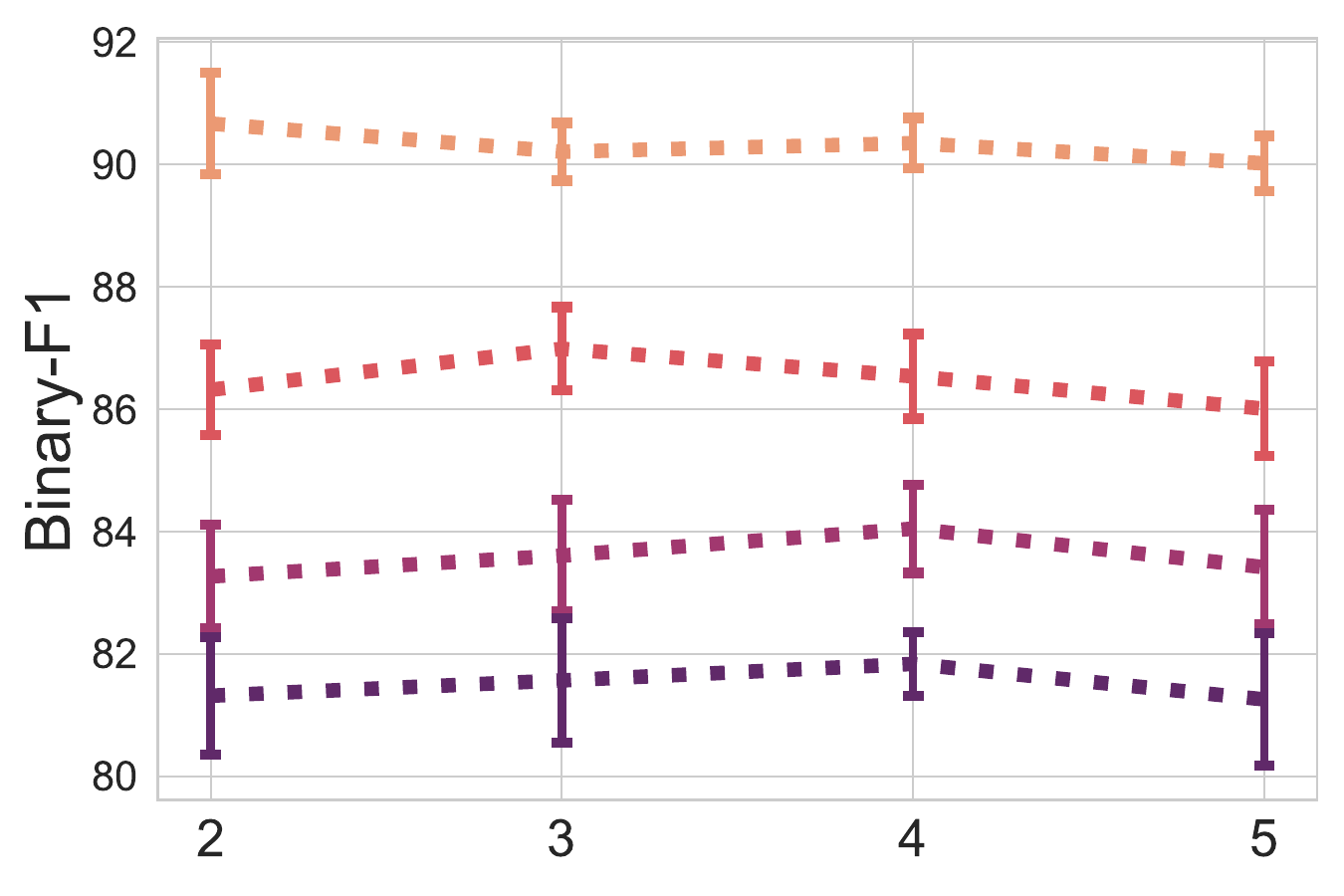}
    \label{fig:treek_slashdot_2}
    \vspace{-15pt}
    \caption{Slashdot.}
  \end{subfigure}
  \vspace{-5pt}
  \caption{Encoding tree height $K$ sensitivity of Binary-F1.}
  \label{fig:tree_K_app}
\end{figure*}

\noindent \textbf{Experiment setup.}
To make the comparison directly compatible with the existing adversarial-defense literature, we follow the protocol of BA-SGCL~\cite{zhou2024adversarially}: SDGCN~\cite{ko2023spectral} is the underlying signed graph encoder, the dataset split is fixed across runs, and adversarial perturbations span 5\%--20\% of the total edges. Each configuration is averaged over five runs, and we report AUC, Micro-F1, Macro-F1, and Binary-F1.

\noindent \textbf{Baselines.}
The compared methods are SiNE~\cite{wang2017signed}, SGCN~\cite{derr2018signed}, SNEA~\cite{li2020learning}, BESIDE~\cite{chen2018bridge}, SDGNN~\cite{huang2021sdgnn}, SDGCN~\cite{ko2023spectral}, RSGNN~\cite{zhang2023rsgnn}, SGCL~\cite{shu2021sgcl}, UGCL~\cite{ko2023universal}, and BA-SGCL~\cite{zhou2024adversarially}. The numbers for these baselines are taken from BA-SGCL~\cite{zhou2024adversarially} and RIDGE~\cite{wu2025toward}.

\noindent \textbf{Results.}
Table~\ref{tab:ad_results} summarizes performance under Balance Attack. Across every perturbation level, \framework retains the leading position, indicating that the information-principle-guided refinement remains effective even when corruption is crafted by an adversary rather than sampled at random. Notably, the Balance Attack is built upon balance theory, which assumes that a clean signed graph admits a simplified two-camp structural model: nodes are partitioned into two disjoint sets, with positive edges appearing within each set and negative edges only across sets. However, this two-camp assumption is overly idealized and seldom holds for real-world signed graphs. Defenses that try to reinforce a higher balance degree therefore inherit a brittle prior, whereas \framework promotes robust representations through information principle guided structure refinement, which does not hard-code such a partition assumption.

\subsection{Random Edge Addition/Deletion Noise}
\label{sec:app_edge_add_del}

The main text studies sign-flip noise, the standard adversarial setting in the signed graph robustness literature. We additionally evaluate \framework under two structurally distinct noise models: \emph{random edge addition} and \emph{random edge deletion}. Edge addition tests robustness against spurious extra connections, while edge deletion tests robustness against incomplete topology.

\noindent \textbf{Experiment setup.} For edge addition, we randomly insert new edges into the original graph at noise levels $\{20\%, 40\%, 60\%, 80\%\}$ of the original edge count.
For edge deletion, we randomly remove $\{20\%, 40\%, 60\%, 80\%\}$ of the original edges while preserving the global positive/negative ratio. 
All other settings (encoder, optimizer, splits, runs) follow the random sign-flip protocol in Sec.~\ref{sec:exp}. We compare \framework against the robust SGNN baselines used in the main text (RSGNN, LRWSB, RIDGE) and against the vanilla SGCN encoder, reporting both AUC and Binary-F1.

\noindent \textbf{Results.}
Figs.~\ref{fig:edge_add} and~\ref{fig:edge_del} report AUC (dashed) and Binary-F1 (solid) across all four datasets under the two noise types. \framework attains the highest performance at every noise level on every dataset under both noise types. The two underlying mechanisms are complementary: under edge addition, structural entropy guided refinement suppresses spurious edges, while under edge deletion, latent connection mining (Sec.~\ref{sec:step1}) recovers missing topology by adding entropy-justified $k$-NN edges. Together these two stages give \framework consistent robustness across both structurally distinct noise types.

\begin{figure*}[!htbp]
  \centering
  \begin{subfigure}{0.5\linewidth}
    \centering
    \includegraphics[width=\linewidth]{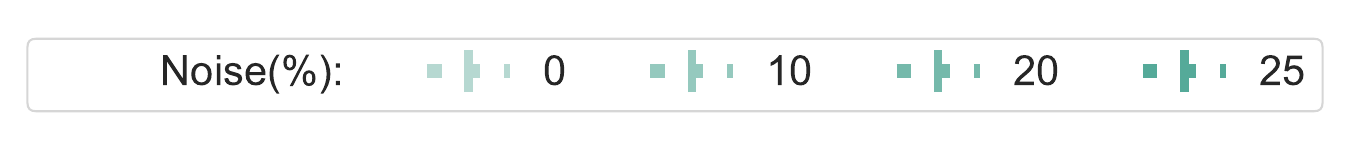}
    \label{fig:treeK_legend_auc}
    \vspace{-15pt}
  \end{subfigure} \\
  \begin{subfigure}{.24\linewidth}
    \centering
    \includegraphics[width=\linewidth]{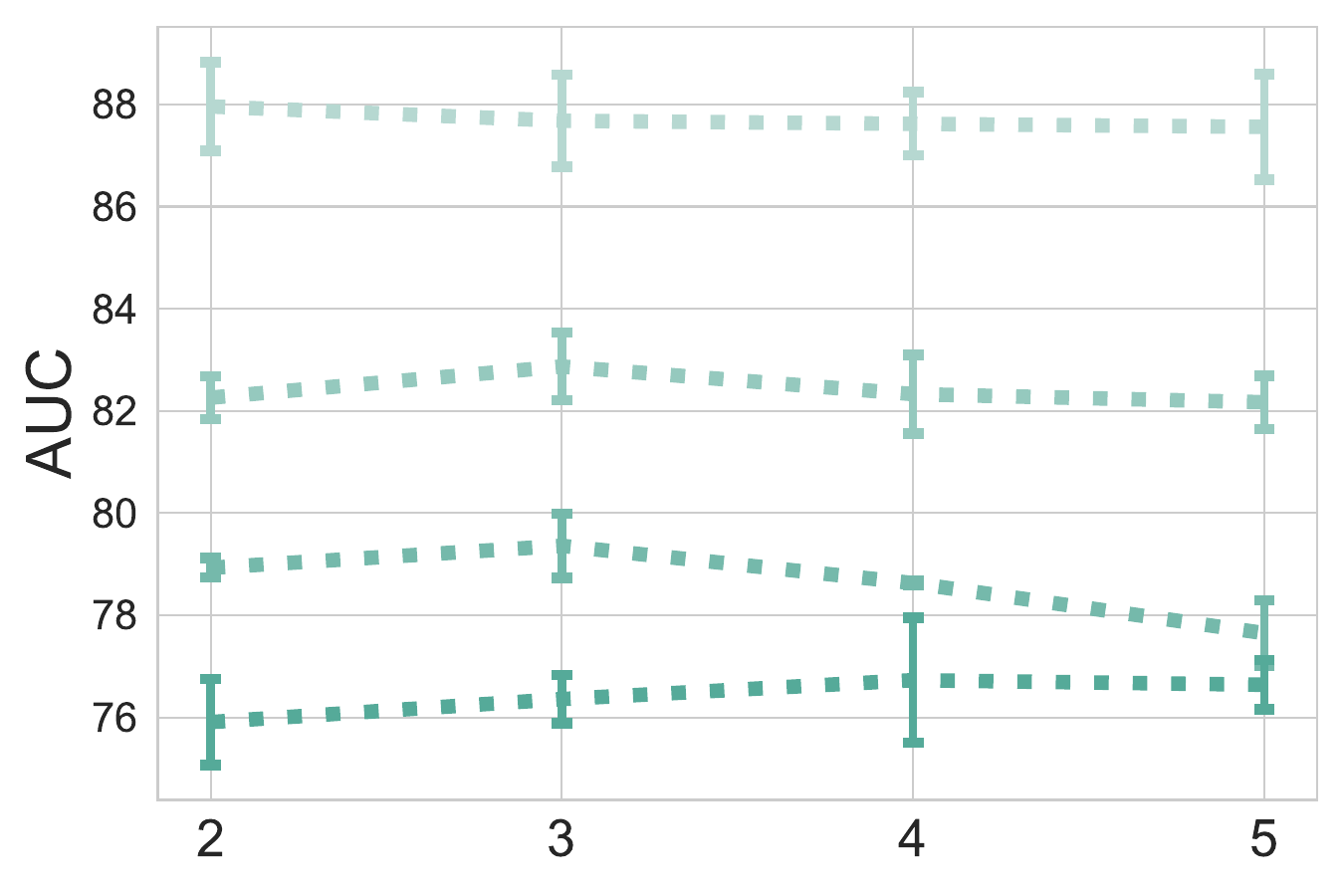}
    \label{fig:treek_otc_auc_2}
    \vspace{-15pt}
    \caption{Bitcoin\_OTC.}
  \end{subfigure} 
  \begin{subfigure}{.24\linewidth}
    \centering
    \includegraphics[width=\linewidth]{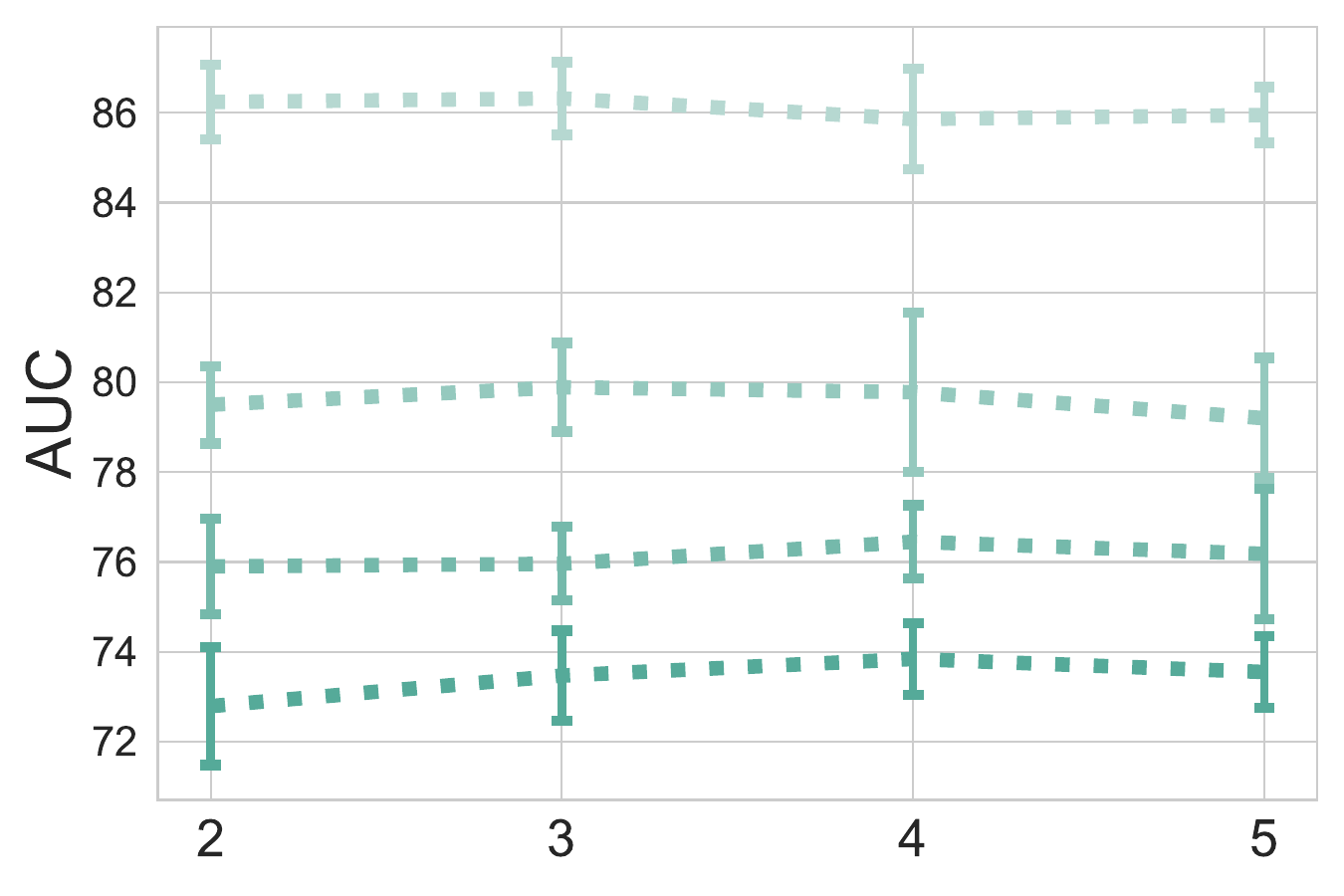}
    \label{fig:treek_alpha_auc_2}
    \vspace{-15pt}
    \caption{Bitcoin\_Alpha.}
  \end{subfigure}
  \begin{subfigure}{.24\linewidth}
    \centering
    \includegraphics[width=\linewidth]{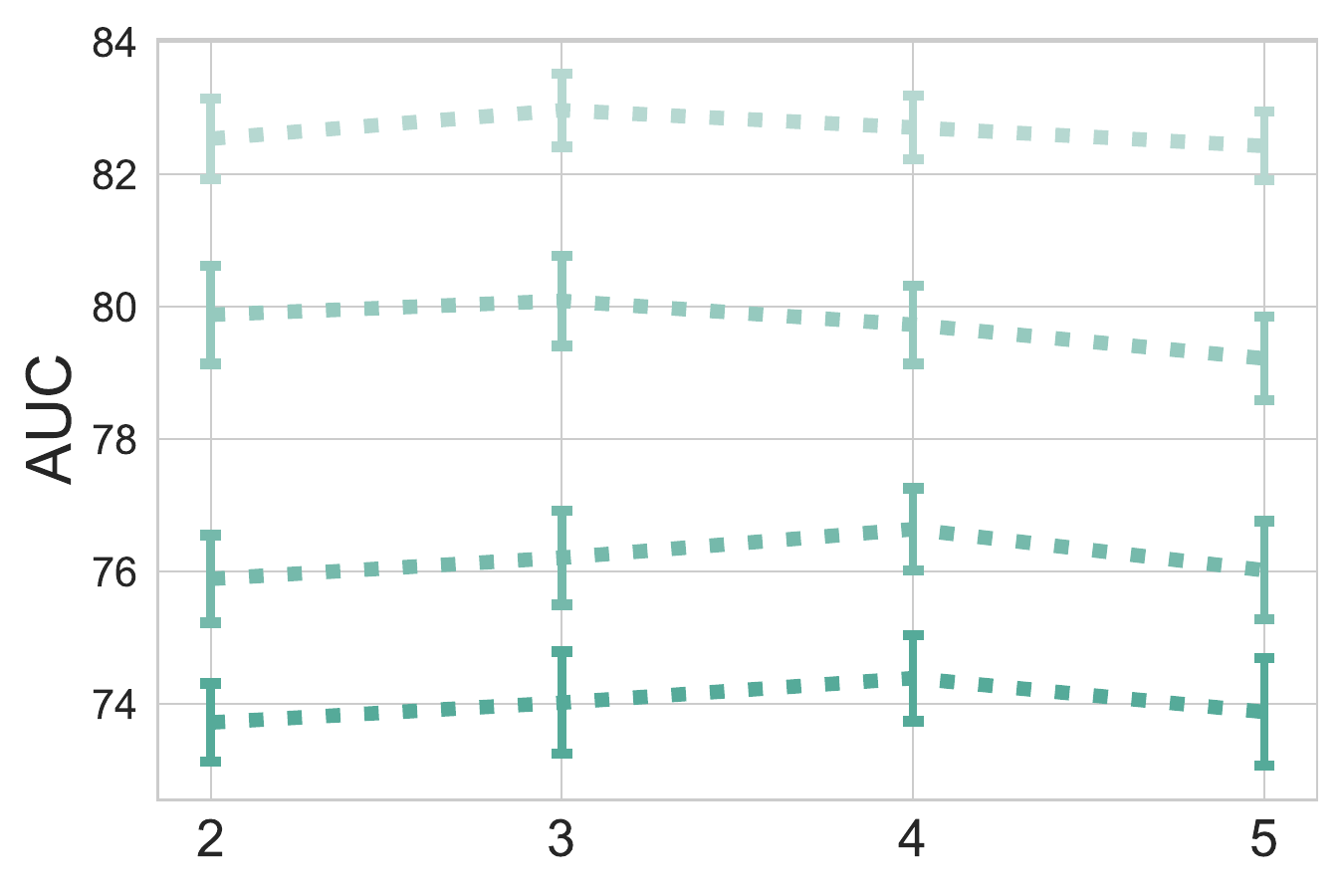}
    \label{fig:treek_epinions_auc_2}
    \vspace{-15pt}
    \caption{Epinions.}
  \end{subfigure} 
  \begin{subfigure}{.24\linewidth}
    \centering
    \includegraphics[width=\linewidth]{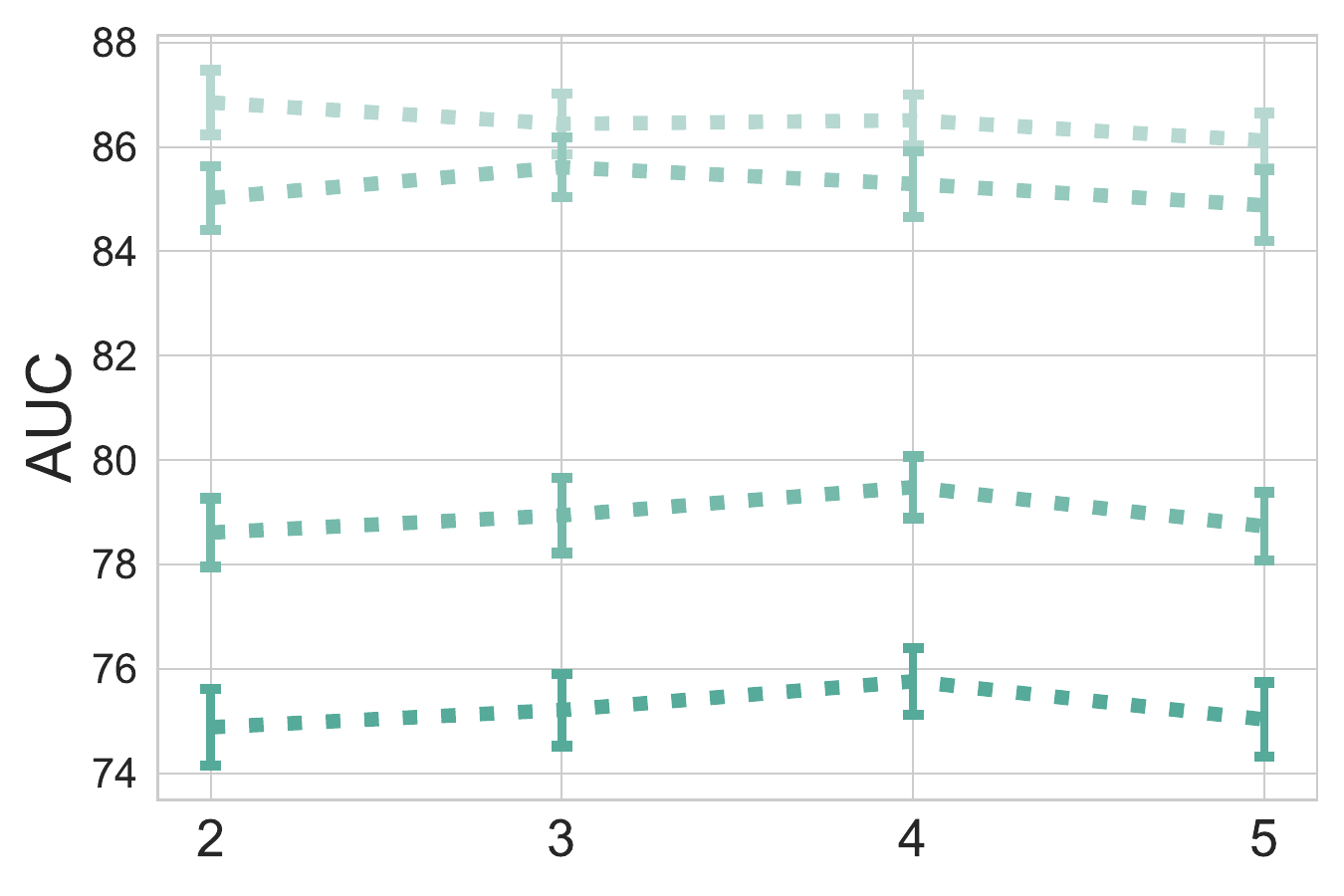}
    \label{fig:treek_slashdot_auc_2}
    \vspace{-15pt}
    \caption{Slashdot.}
  \end{subfigure}
  \vspace{-5pt}
  \caption{Encoding tree height $K$ sensitivity of AUC.}
  \label{fig:tree_K_auc_app}
  \vspace{-5pt}
\end{figure*}

\begin{figure*}[!htbp]
  \centering
  \begin{subfigure}{0.5\linewidth}
    \centering
    \includegraphics[width=\linewidth]{figs/treeK-legend.pdf}
    \label{fig:eta_legend_2}
    \vspace{-15pt}
  \end{subfigure} \\
  \begin{subfigure}{.24\linewidth}
    \centering
    \includegraphics[width=\linewidth]{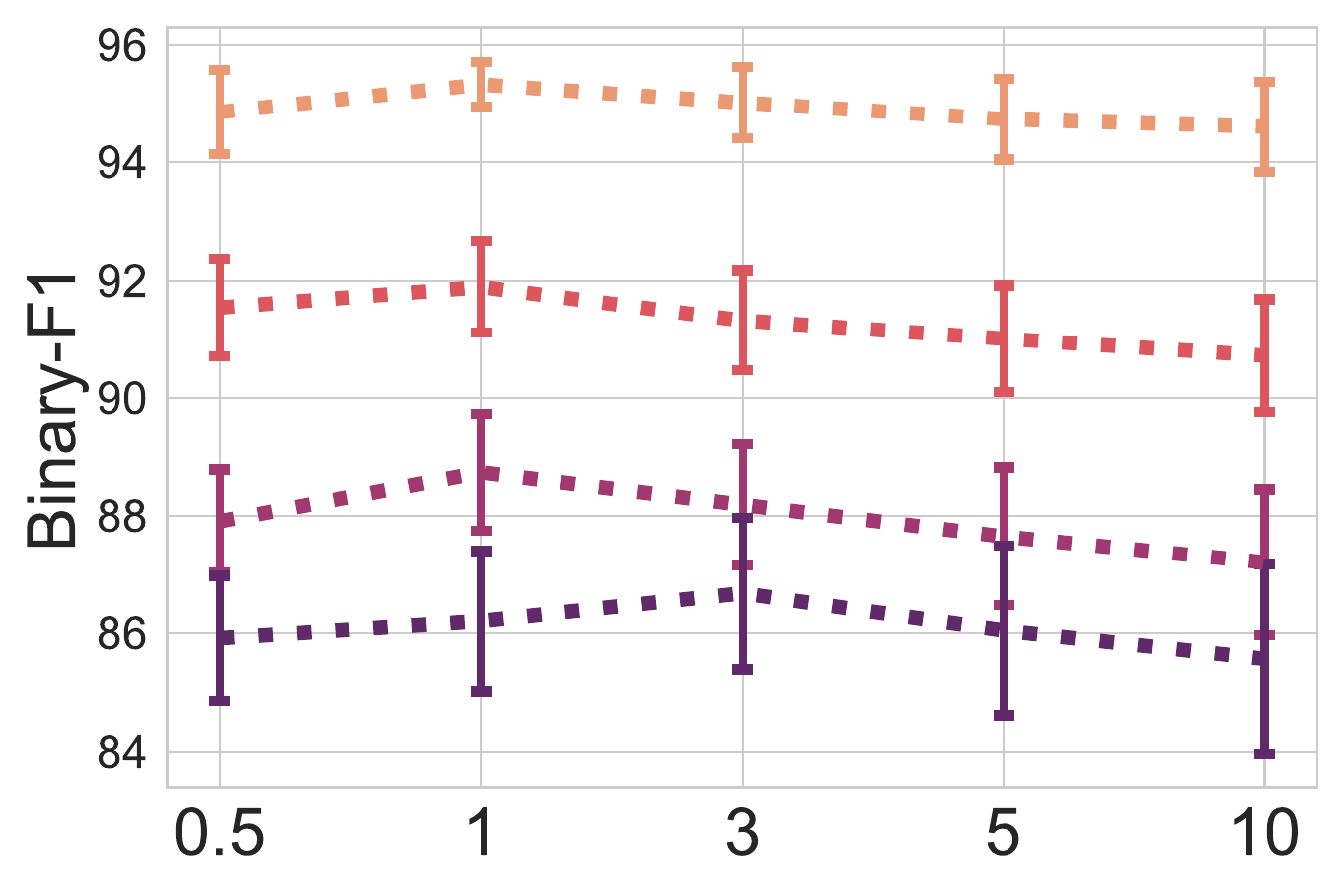}
    \label{fig:eta_otc_2}
    \vspace{-15pt}
    \caption{Bitcoin\_OTC.}
  \end{subfigure} 
  \begin{subfigure}{.24\linewidth}
    \centering
    \includegraphics[width=\linewidth]{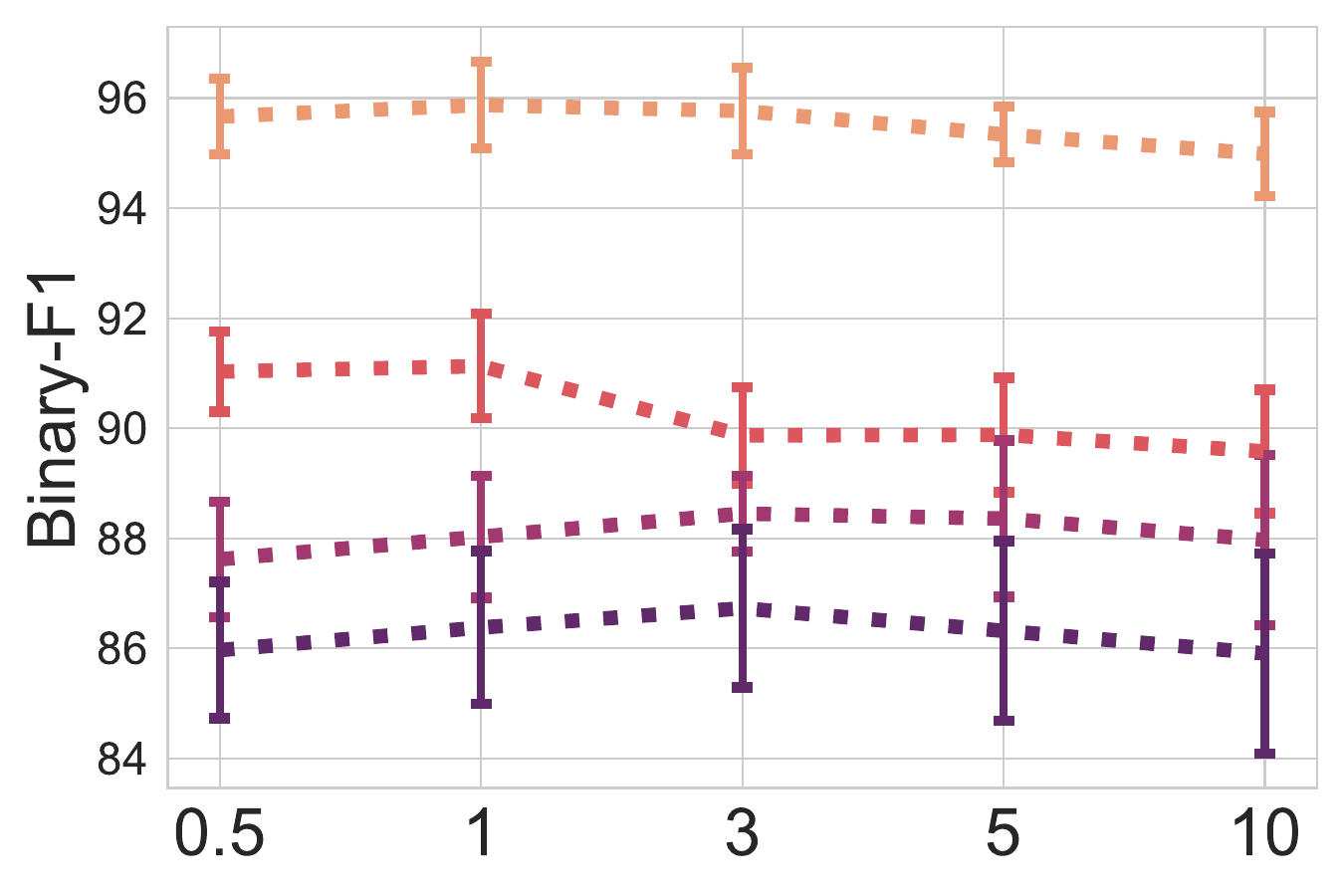}
    \label{fig:eta_alpha_2}
    \vspace{-15pt}
    \caption{Bitcoin\_Alpha.}
  \end{subfigure}
  \begin{subfigure}{.24\linewidth}
    \centering
    \includegraphics[width=\linewidth]{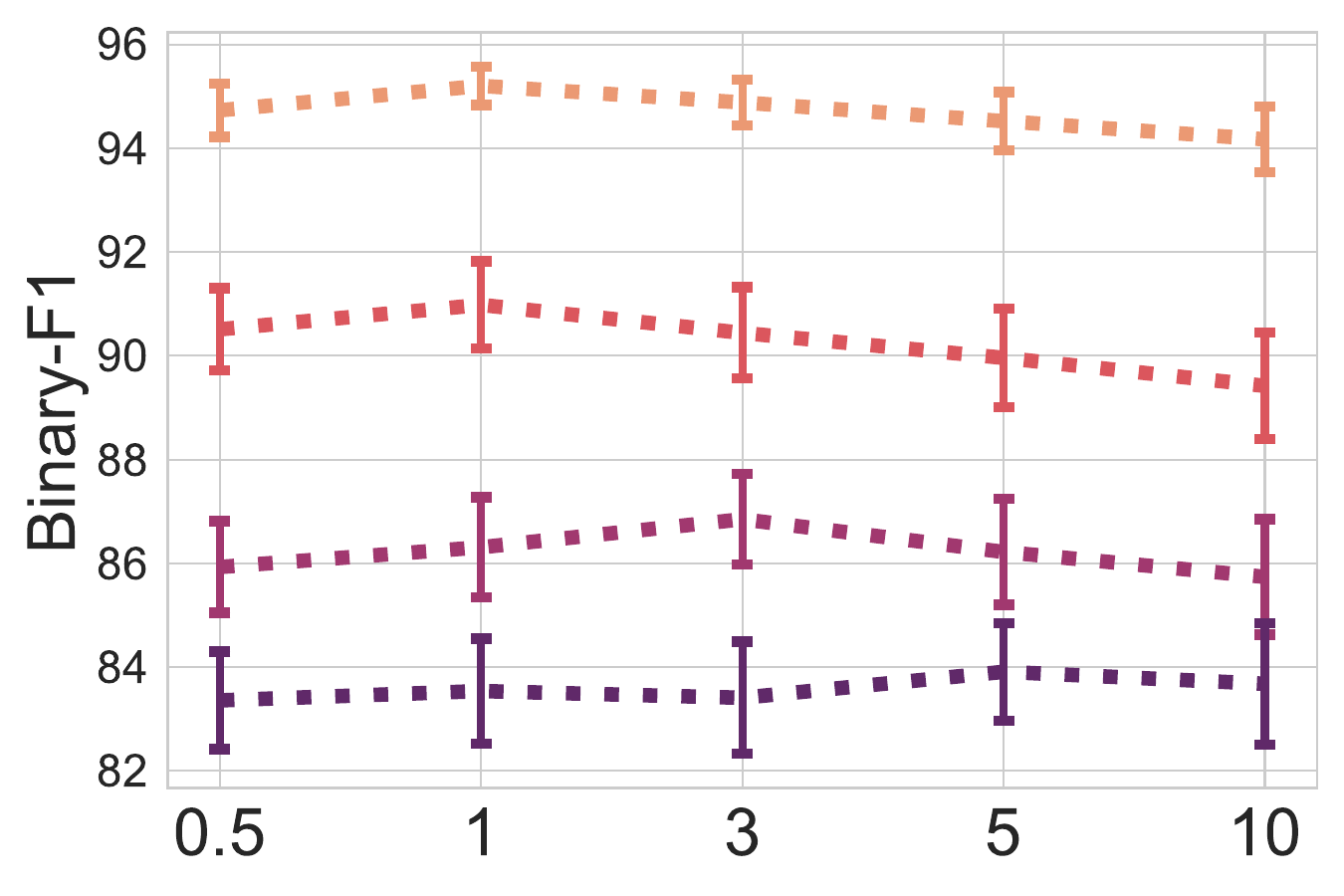}
    \label{fig:eta_epinions_2}
    \vspace{-15pt}
    \caption{Epinions.}
  \end{subfigure} 
  \begin{subfigure}{.24\linewidth}
    \centering
    \includegraphics[width=\linewidth]{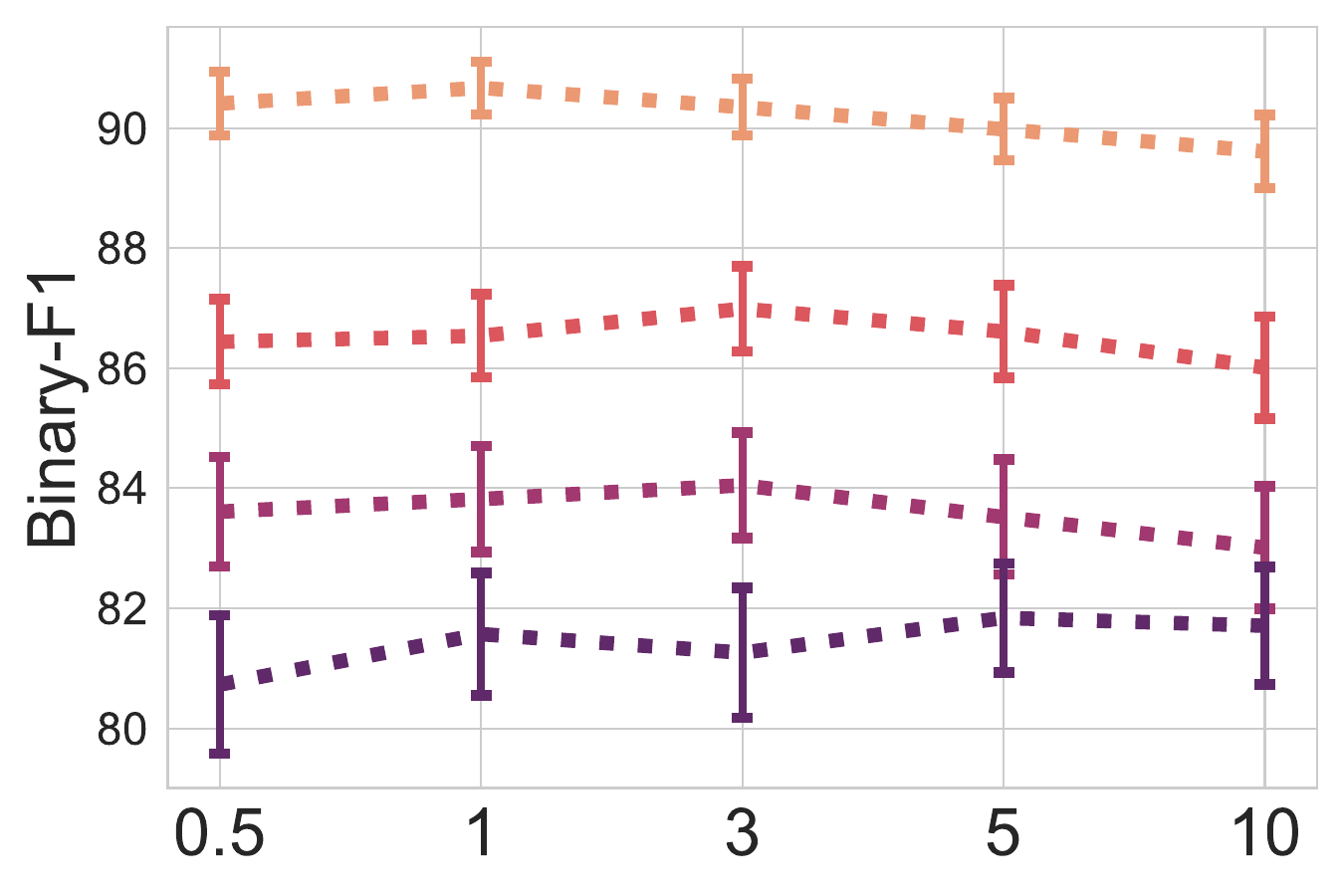}
    \label{fig:eta_slashdot_2}
    \vspace{-15pt}
    \caption{Slashdot.}
  \end{subfigure}
  \vspace{-5pt}
  \caption{Sampling ratio $\eta$ sensitivity of Binary-F1.}
  \label{fig:eta_app}
\end{figure*}

\subsection{$k$ Selection}
\label{sec:app_k_select_full}

Here, we visualize the one-dimensional structural entropy-guided $k$ selection
for \emph{positive} neighbors on all four datasets (Bitcoin\_OTC, Bitcoin\_Alpha,
Epinions, and Slashdot) under different noise ratios.
As shown in Fig.~\ref{fig:k_select_app}, consistent trends are observed across datasets.
As the iterative optimization proceeds, the selected $k$ decreases
rapidly in early iterations and then converges to a stable plateau, indicating
that an information-sufficient structure is identified without redundantly
adding edges.
When the noise level increases, the converged $k$ value consistently
decreases, since random sign flipping removes essential structural
signals and reduces the amount of reliable information measurable by structural
entropy.
Moreover, we observe that the convergence process becomes slower as the dataset
scale increases.
Compared to Bitcoin\_OTC and Bitcoin\_Alpha, the Epinions and Slashdot datasets
exhibit a more gradual decrease of $k$ across iterations before reaching a
stable plateau.
This indicates that larger signed graphs with more complex topology require
additional iterations for structural entropy to effectively identify and
suppress redundant latent connections, leading to more thorough structure
refinement. 
Concretely, $k$ stabilizes around iteration~7 on Bitcoin\_OTC and
Bitcoin\_Alpha and around iteration~8 on Epinions and Slashdot, all comfortably
within our default budget of 10 training iterations. The convergence of $k$
itself thus serves as a natural early-stopping signal: for larger datasets that
may need more iterations, monitoring $\mathcal{H}^1$ stabilization provides a
principled way to set the iteration count without an additional hyperparameter.


\subsection{Hyperparameter Analysis w.r.t. Encoding Tree Height $K$}
\label{sec:app_tree_height}
We analyze the impact of encoding tree height $K$ on structure refinement
across all four datasets.
Figs.~\ref{fig:tree_K_app} and \ref{fig:tree_K_auc_app} report the Binary-F1 and AUC under different values of $K \in \{2,3,4,5\}$.
Despite variations in the encoding tree height, \framework consistently exhibits strong robustness across different noise levels.
When the noise level is low, a relatively small tree height is sufficient to capture node correlations, since the underlying structure is less perturbed.
As the noise level increases, the optimal $K$ consistently shifts to larger values (typically $K=4$), indicating that finer-grained hierarchical partitioning is required to separate reliable relationships from noise.

\subsection{Hyperparameter Analysis w.r.t. Sampling Ratio $\eta$}
\label{sec:app_eta}

We analyze the sensitivity of \framework with respect to the sampling
ratio $\eta$ on all four datasets.
Figs.~\ref{fig:eta_app} and~\ref{fig:eta_auc_app} report the Binary-F1 and AUC results under different values of $\eta \in \{0.5, 1, 3, 5, 10\}$.
Despite variations in the sampling ratio, \framework consistently exhibits strong robustness across different noise levels.
Under low noise levels, a relatively small sampling ratio (e.g., $\eta=1$) is sufficient to recover reliable structures, since the underlying graph topology is less perturbed.
As the noise level increases, the optimal $\eta$ consistently shifts to larger values, indicating that sampling a larger pool of candidate connections is beneficial for identifying essential links. 

\begin{figure*}[!htbp]
  \centering
  \begin{subfigure}{0.5\linewidth}
    \centering
    \includegraphics[width=\linewidth]{figs/treeK-legend-auc.pdf}
    \label{fig:eta_legend_auc}
    \vspace{-15pt}
  \end{subfigure} \\
  \begin{subfigure}{.24\linewidth}
    \centering
    \includegraphics[width=\linewidth]{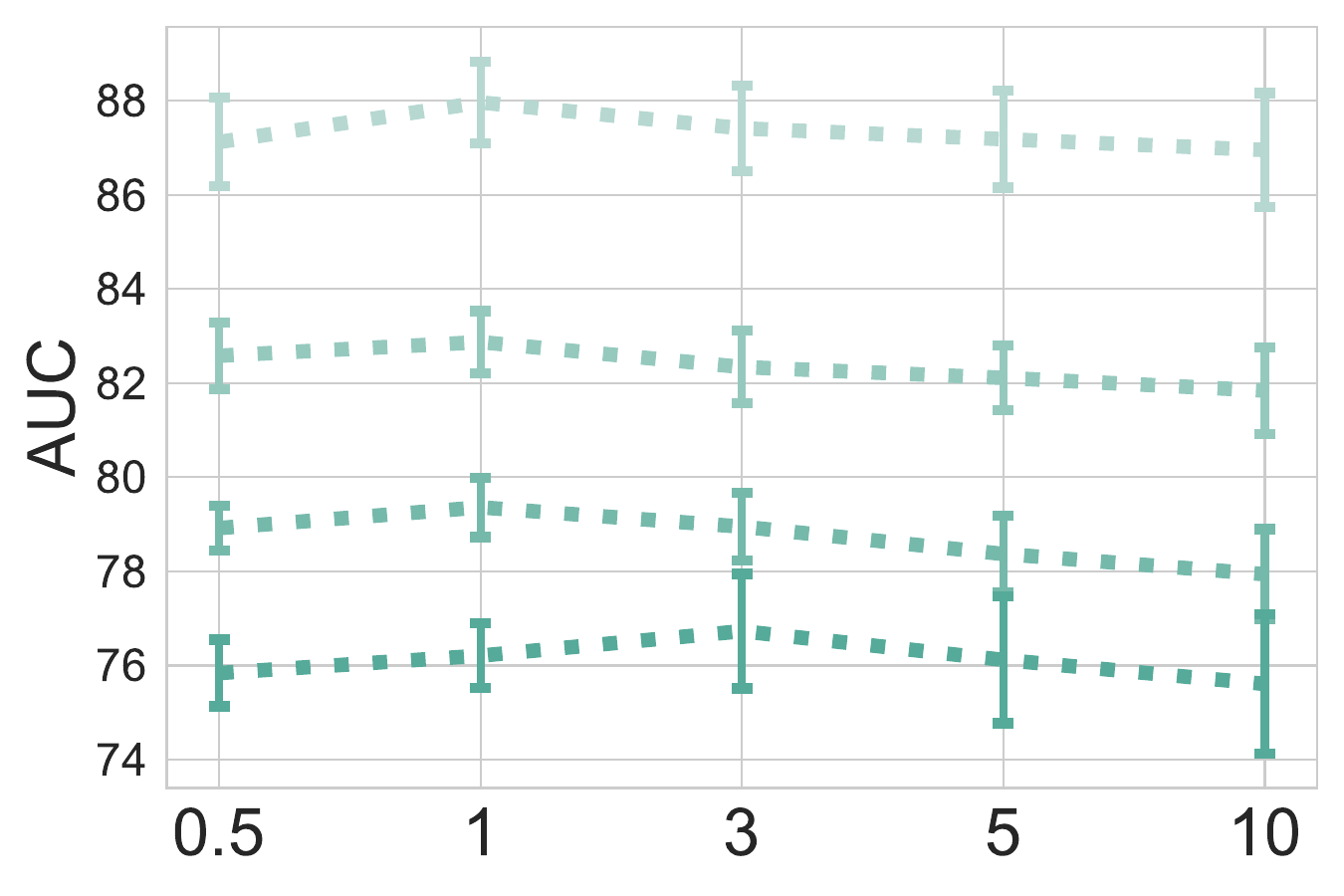}
    \label{fig:eta_otc_auc_2}
    \vspace{-15pt}
    \caption{Bitcoin\_OTC.}
  \end{subfigure} 
  \begin{subfigure}{.24\linewidth}
    \centering
    \includegraphics[width=\linewidth]{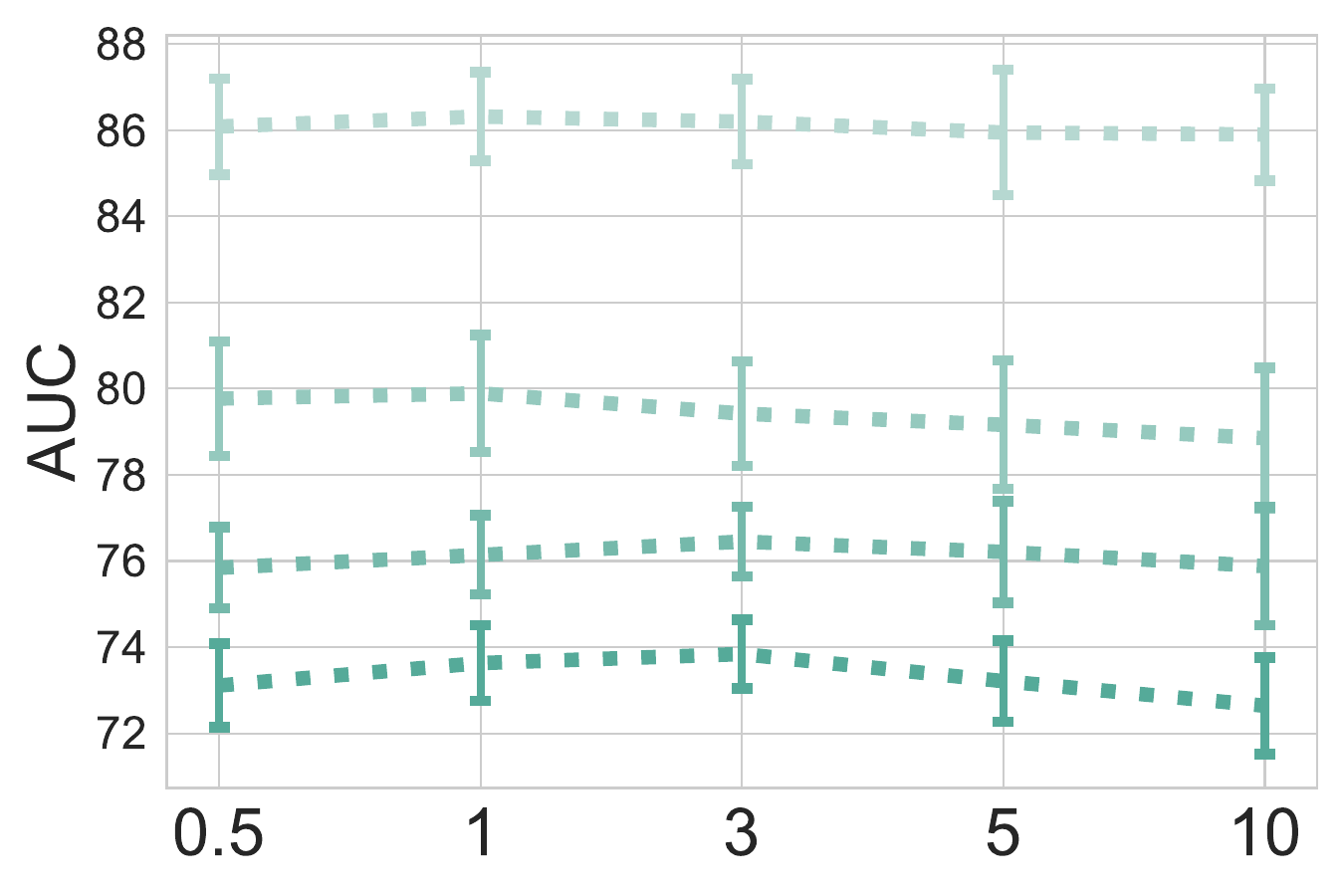}
    \label{fig:eta_alpha_auc_2}
    \vspace{-15pt}
    \caption{Bitcoin\_Alpha.}
  \end{subfigure}
  \begin{subfigure}{.24\linewidth}
    \centering
    \includegraphics[width=\linewidth]{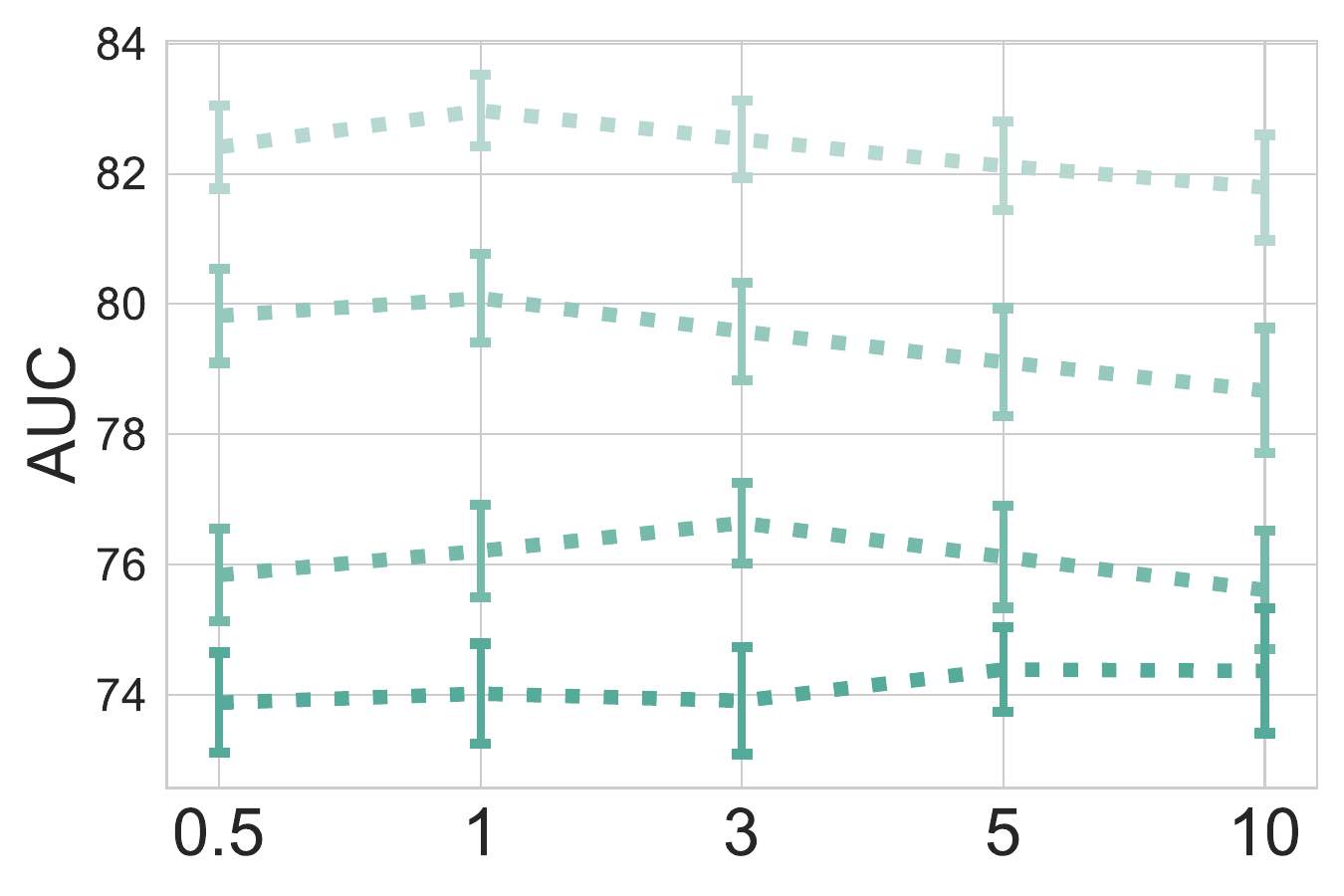}
    \label{fig:eta_epinions_auc_2}
    \vspace{-15pt}
    \caption{Epinions.}
  \end{subfigure} 
  \begin{subfigure}{.24\linewidth}
    \centering
    \includegraphics[width=\linewidth]{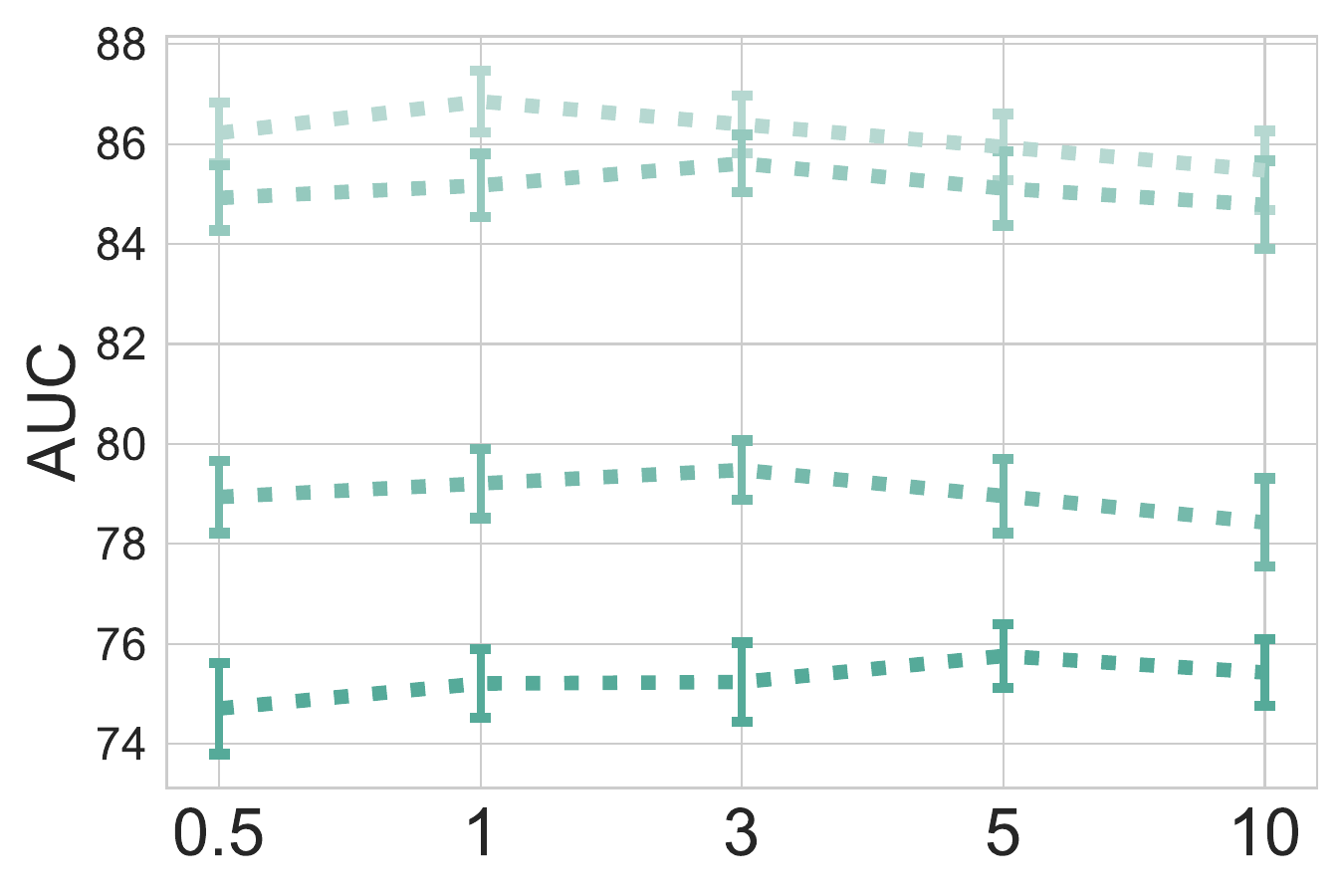}
    \label{fig:eta_slashdot_auc_2}
    \vspace{-15pt}
    \caption{Slashdot.}
  \end{subfigure}
  \vspace{-5pt}
  \caption{Sampling ratio $\eta$ sensitivity of AUC.}
  \label{fig:eta_auc_app}
  \vspace{-5pt}
\end{figure*}

\subsection{Computational Resource Analysis}
\label{sec:effi}

In addition to the runtime complexity analysis presented in Sec.~\ref{sec:algo_selsp}, we further evaluate the actual computational resource consumption of our method, including GPU memory usage and time in training stage, in comparison to the adopted signed graph encoder (i.e., SGCN~\cite{derr2018signed}) and robust SGNNs (i.e., RSGNN, LRWSB and RIDGE).
Since random noise (i.e., edge sign flipping) does not alter the dataset size, we measured GPU memory usage during model training under a noise ratio of 0. 
The memory comparison, presented in Fig.~\ref{fig:efficiency}(\subref{fig:efficiency_gpu}), shows that our method has superior memory consumption compared to robust SGNNs and requires only 12\% more GPU memory than the base encoder while delivering significantly superior performance. The training time analysis among robust SGNNs is shown in Fig.~\ref{fig:efficiency}(\subref{fig:efficiency_time}).
We note that \framework is designed as an offline robustness-oriented framework that iteratively alternates between representation learning and information-guided structure refinement.
As a result, its training time is higher than single-pass SGNN baselines, reflecting a deliberate trade-off for explicit structure denoising rather than implementation inefficiency.

\begin{figure*}[!tbp]
  \centering
  \begin{minipage}[t]{0.56\linewidth}
    \centering
    \begin{subfigure}{.48\linewidth}
      \centering
      \includegraphics[width=\linewidth]{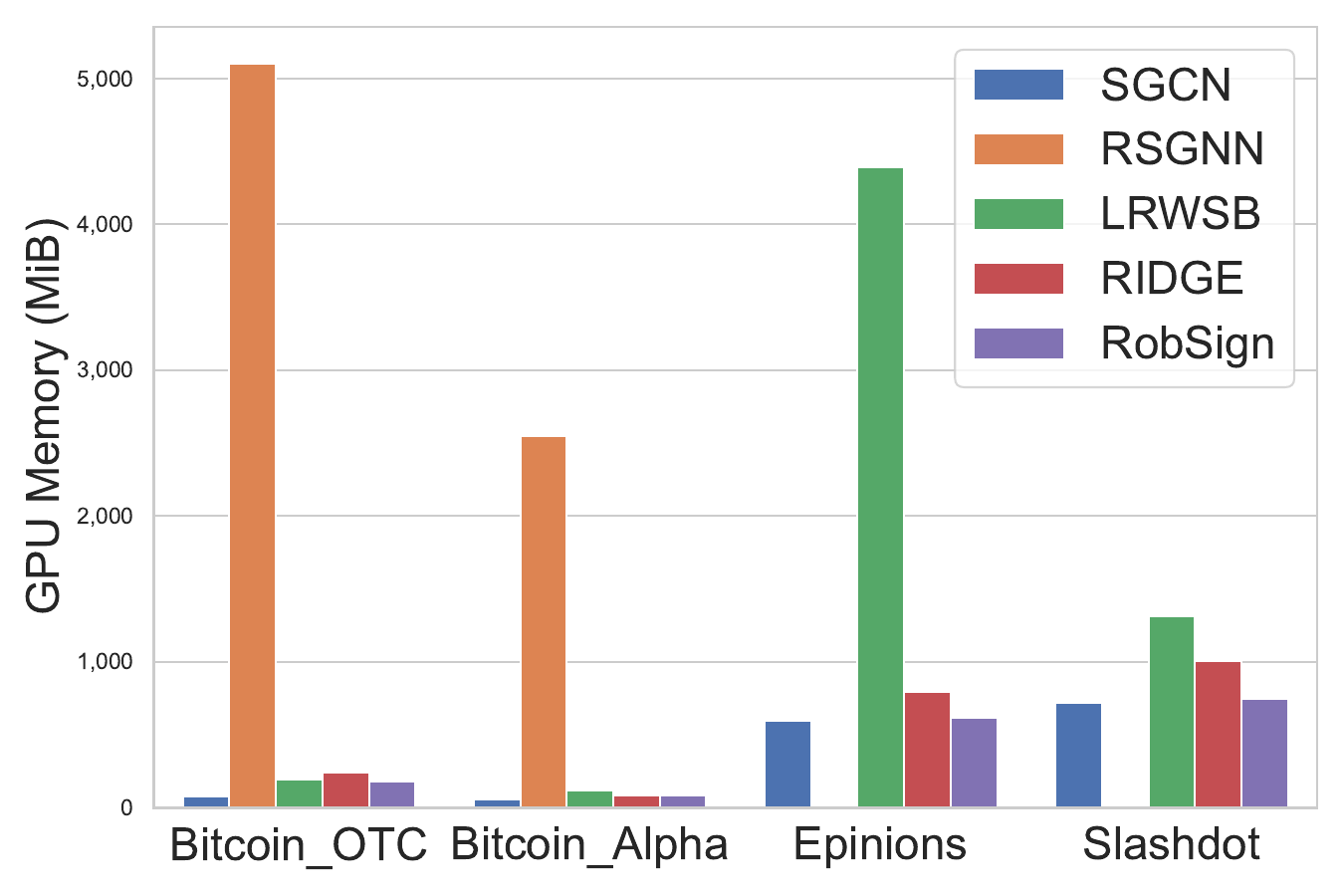}
      \vspace{-15pt}
      \caption{GPU memory usage.}
      \label{fig:efficiency_gpu}
    \end{subfigure} 
    \begin{subfigure}{.48\linewidth}
      \centering
      \includegraphics[width=\linewidth]{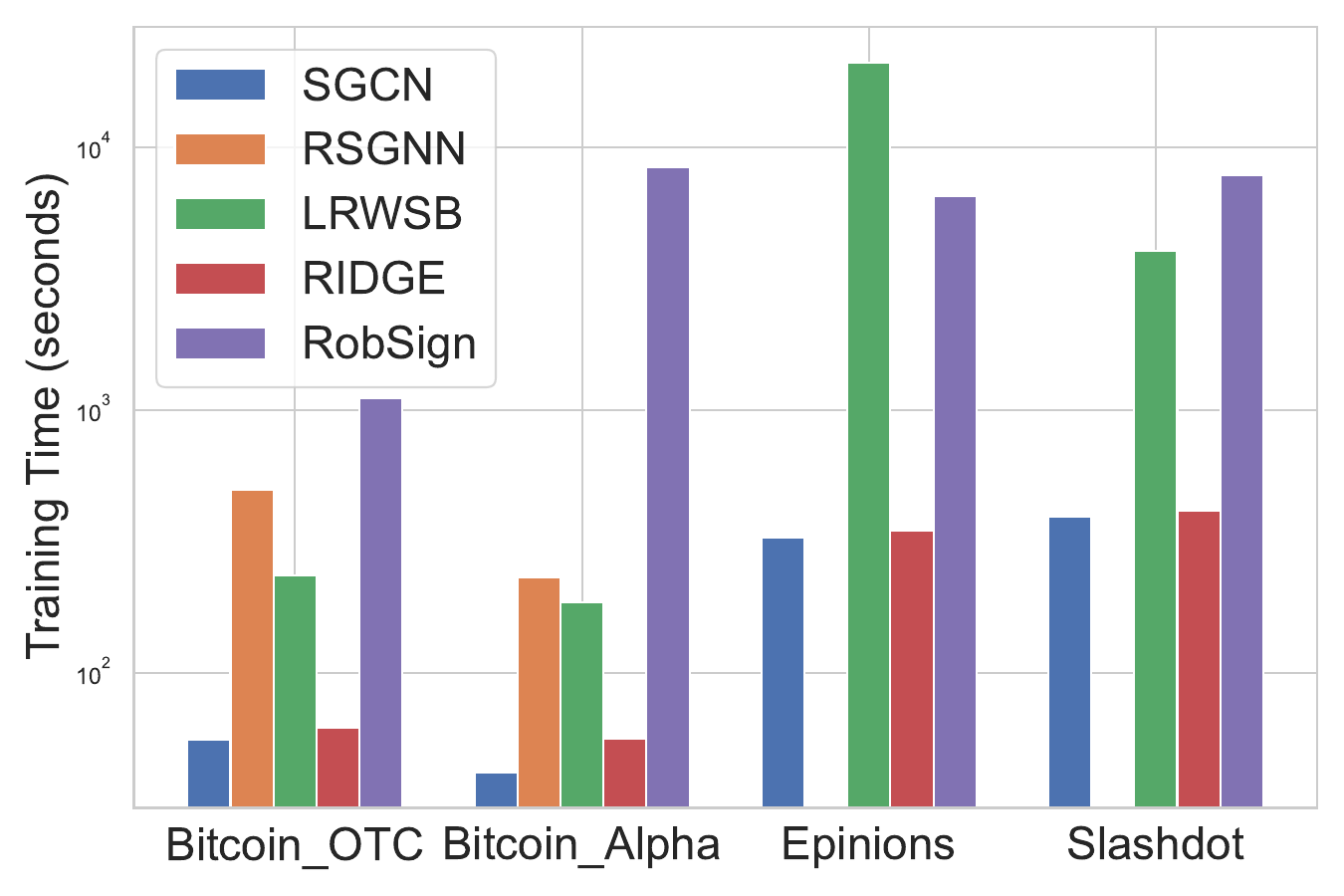}
      \vspace{-15pt}
      \caption{Training time.}
      \label{fig:efficiency_time}
    \end{subfigure}
    \addtocounter{figure}{-1}
    \captionof{figure}{Computation resource analysis. RSGNN is out of memory on Epinions and Slashdot with 3090 24GiB.}
    \label{fig:efficiency}
  \end{minipage}
  \hfill
  \begin{minipage}[t]{0.38\linewidth}
    \centering
    \includegraphics[width=0.82\linewidth]{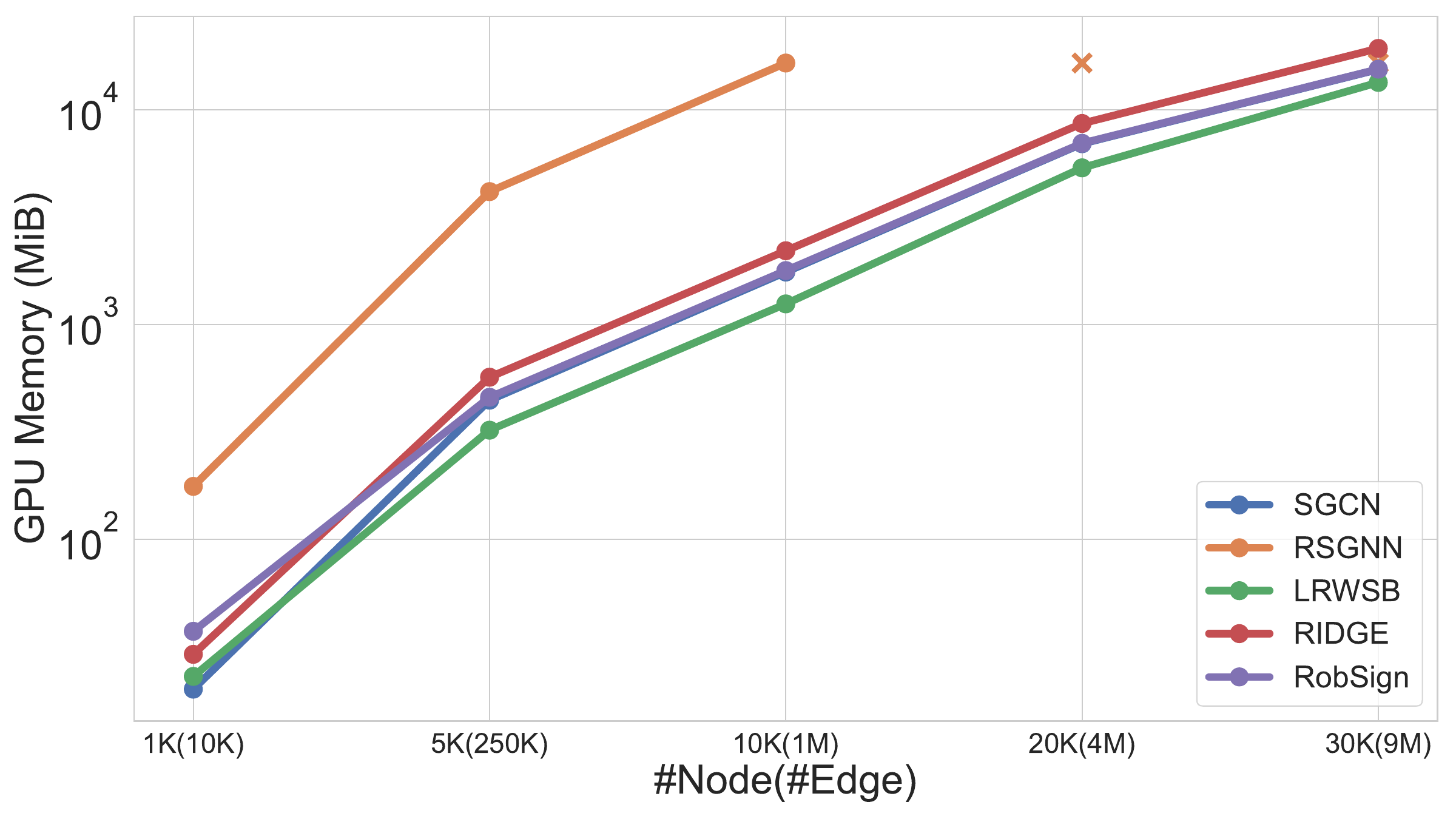}
    \captionof{figure}{Scalability on SSBM ($n=\#Node, K=5, p=0.01, \rho=1.5$). X indicates out of memory.}
    \label{fig:ssbm-gpu-mem}
  \end{minipage}
\end{figure*}

\begin{figure*}[!htbp]
  \centering
  \begin{subfigure}{0.23\linewidth}
    \centering
    \includegraphics[width=0.95\linewidth]{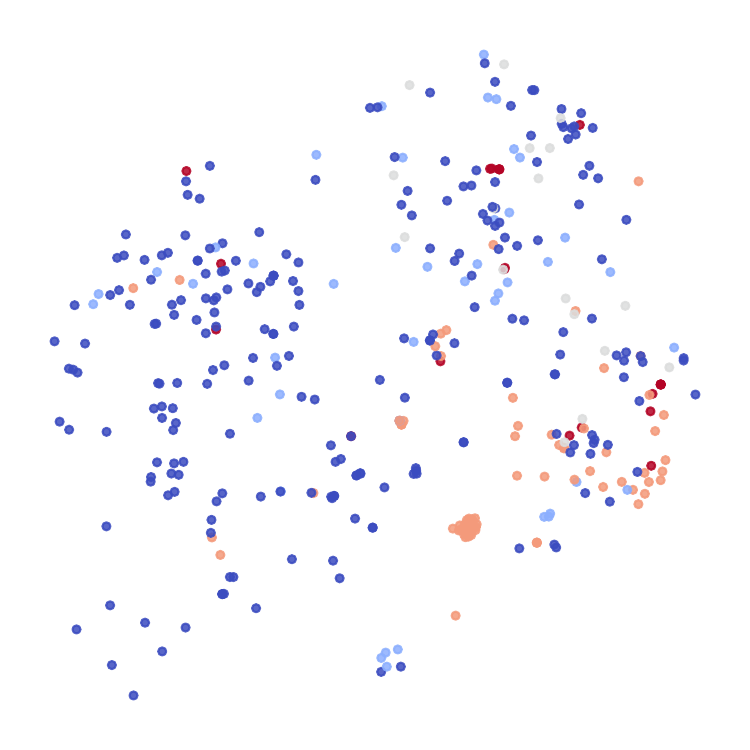}
    \caption{RSGNN.}
    \label{fig:otc_rsgnn}
  \end{subfigure}
  \begin{subfigure}{0.23\linewidth}
    \centering
    \includegraphics[width=0.95\linewidth]{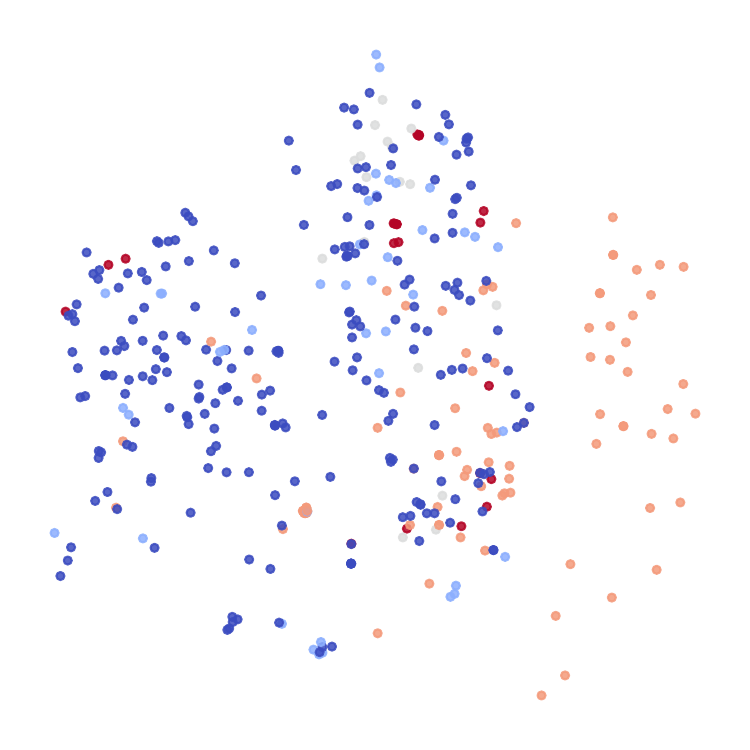}
    \caption{LRWSB.}
    \label{fig:otc_lrwsb}
  \end{subfigure} 
  \begin{subfigure}{0.23\linewidth}
    \centering
    \includegraphics[width=0.95\linewidth]{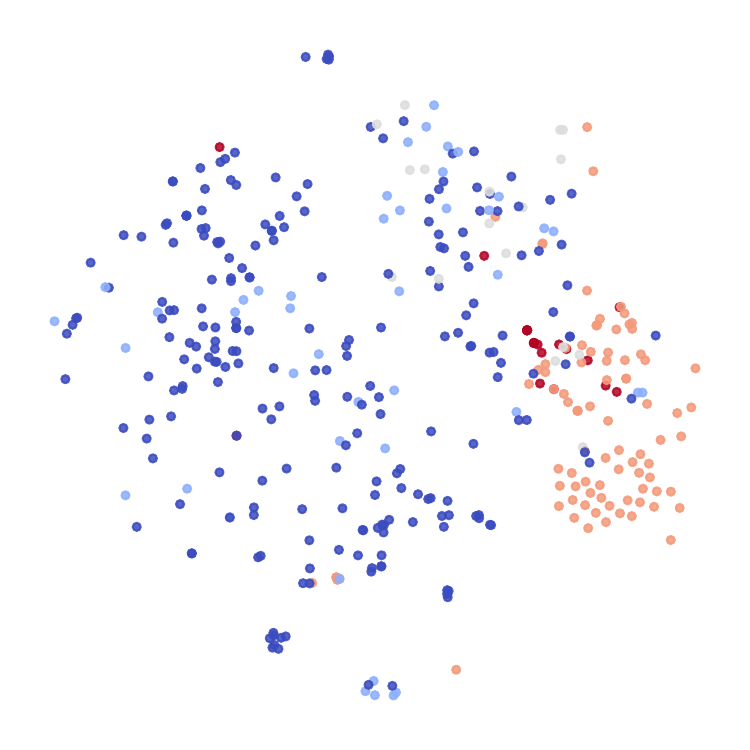}
    \caption{RIDGE.}
    \label{fig:otc_ridge}
  \end{subfigure}
  \begin{subfigure}{0.23\linewidth}
    \centering
    \includegraphics[width=0.95\linewidth]{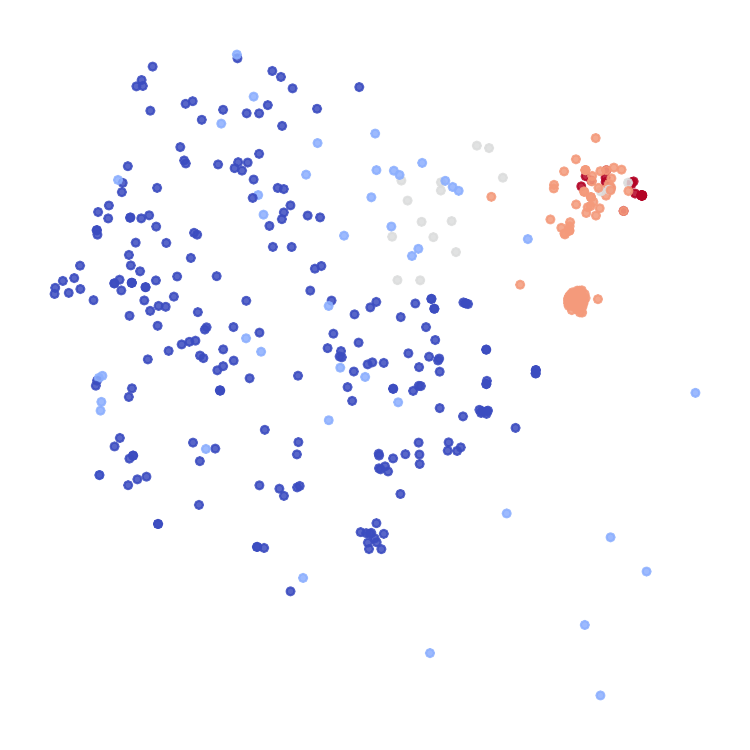}
    \caption{\framework.}
    \label{fig:otc_robsign}
  \end{subfigure} 
  \caption{Visualization of node embedding with signs on \emph{Bitcoin\_OTC} under 25\% random noise. Node colors represent the signed degree summation computed from the clean graph ({\color{blue}Blue}: positive, {\color{red}Red}: negative).}
  \label{fig:otc_visualization}
\end{figure*}

\begin{figure*}[!htbp]
  \centering
  \begin{subfigure}{0.23\linewidth}
    \centering
    \includegraphics[width=0.95\linewidth]{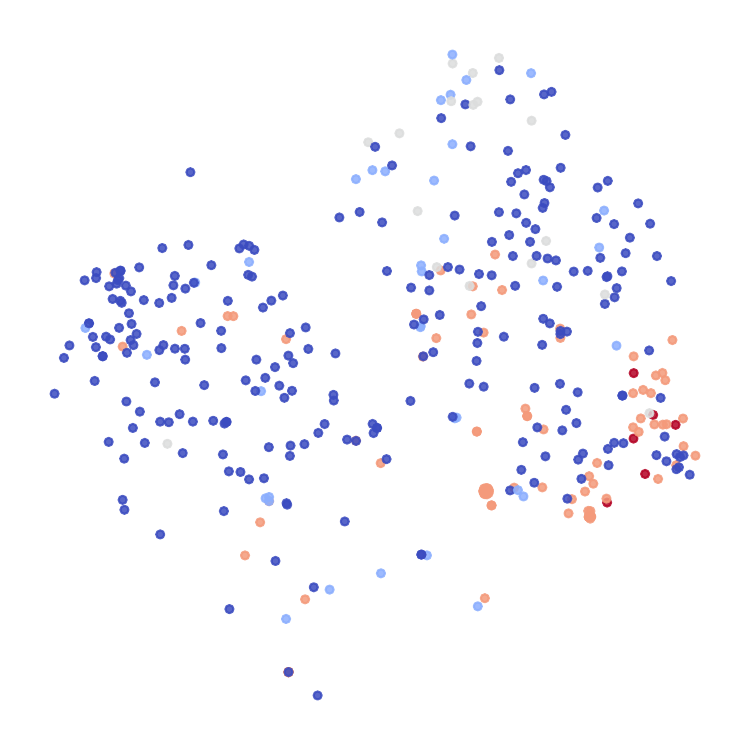}
    \caption{RSGNN.}
    \label{fig:alpha_rsgnn}
  \end{subfigure}
  \begin{subfigure}{0.23\linewidth}
    \centering
    \includegraphics[width=0.95\linewidth]{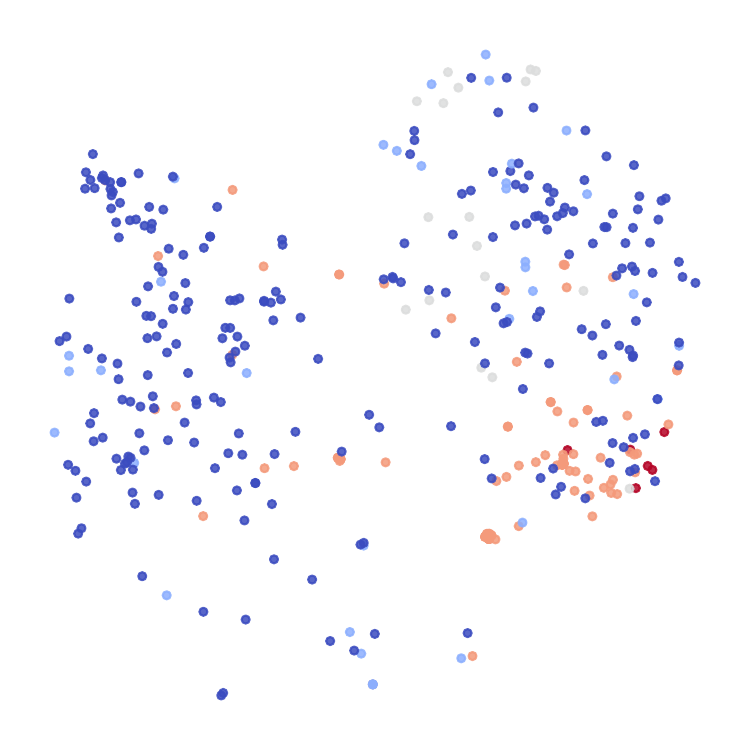}
    \caption{LRWSB.}
    \label{fig:alpha_lrwsb}
  \end{subfigure} 
  \begin{subfigure}{0.23\linewidth}
    \centering
    \includegraphics[width=0.95\linewidth]{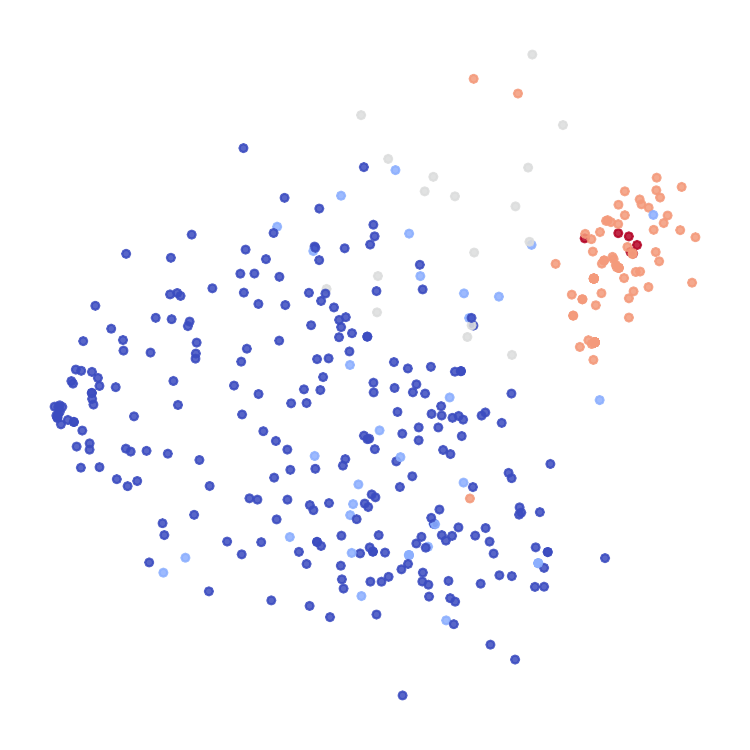}
    \caption{RIDGE.}
    \label{fig:alpha_ridge}
  \end{subfigure}
  \begin{subfigure}{0.23\linewidth}
    \centering
    \includegraphics[width=0.95\linewidth]{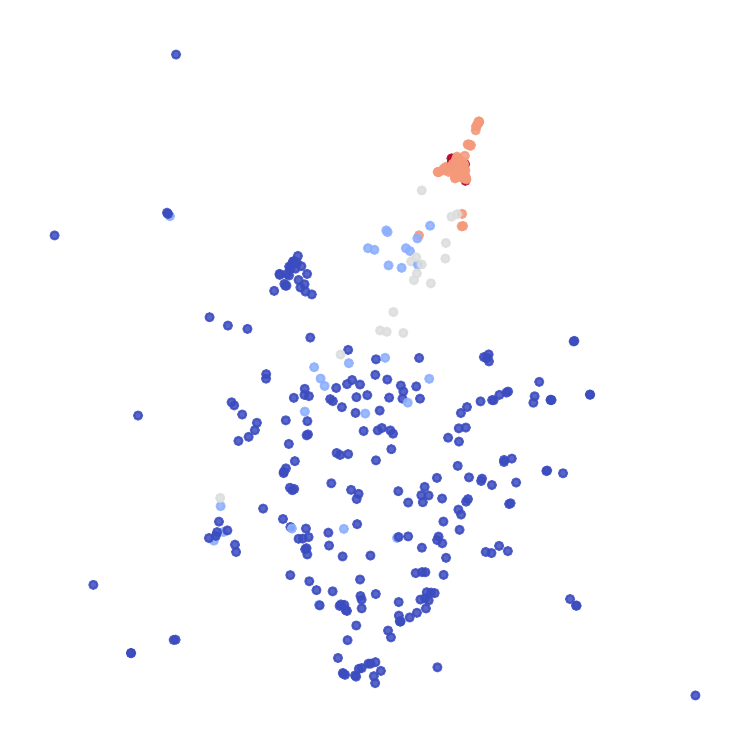}
    \caption{\framework.}
    \label{fig:alpha_robsign}
  \end{subfigure} 
  \caption{Visualization of node embedding with signs on \emph{Bitcoin\_Alpha} under 25\% random noise. Node colors represent the signed degree summation computed from the clean graph ({\color{blue}Blue}: positive, {\color{red}Red}: negative).}
  \label{fig:alpha_visualization}
\end{figure*}

\begin{figure*}[!htbp]
  \centering
  \begin{subfigure}{0.23\linewidth}
    \centering
    \includegraphics[width=0.95\linewidth]{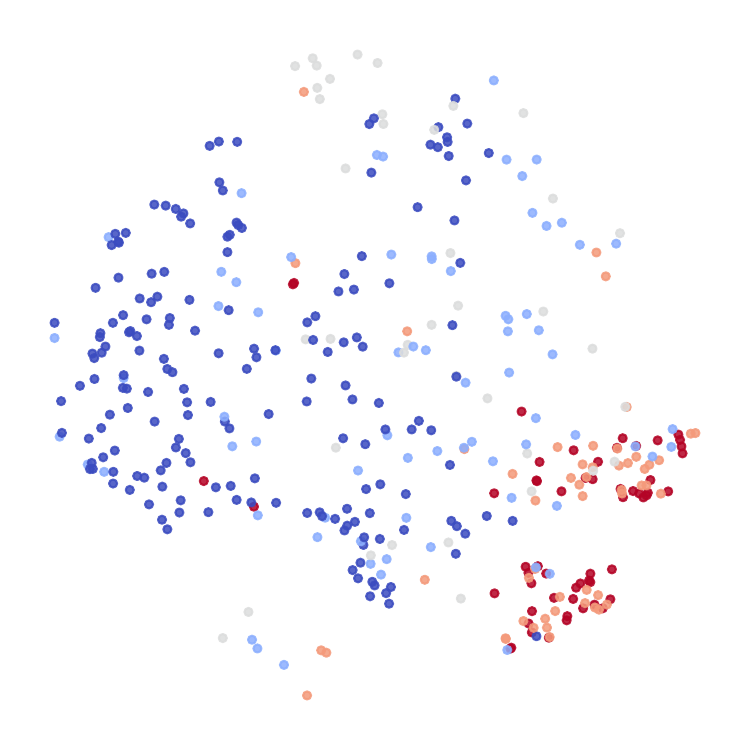}
    \caption{RSGNN.}
    \label{fig:epinions_rsgnn}
  \end{subfigure}
  \begin{subfigure}{0.23\linewidth}
    \centering
    \includegraphics[width=0.95\linewidth]{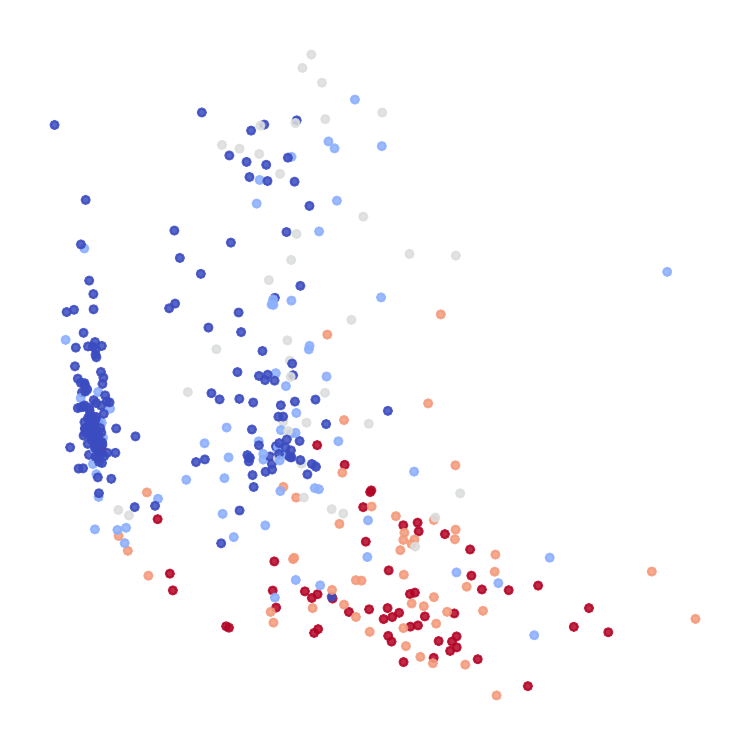}
    \caption{LRWSB.}
    \label{fig:epinions_lrwsb}
  \end{subfigure} 
  \begin{subfigure}{0.23\linewidth}
    \centering
    \includegraphics[width=0.95\linewidth]{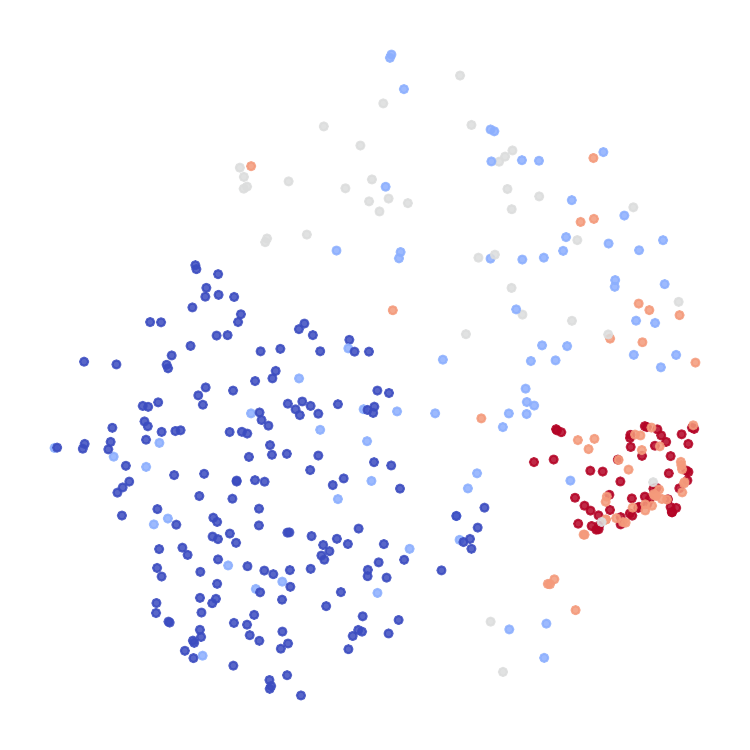}
    \caption{RIDGE.}
    \label{fig:epinions_ridge}
  \end{subfigure}
  \begin{subfigure}{0.23\linewidth}
    \centering
    \includegraphics[width=0.95\linewidth]{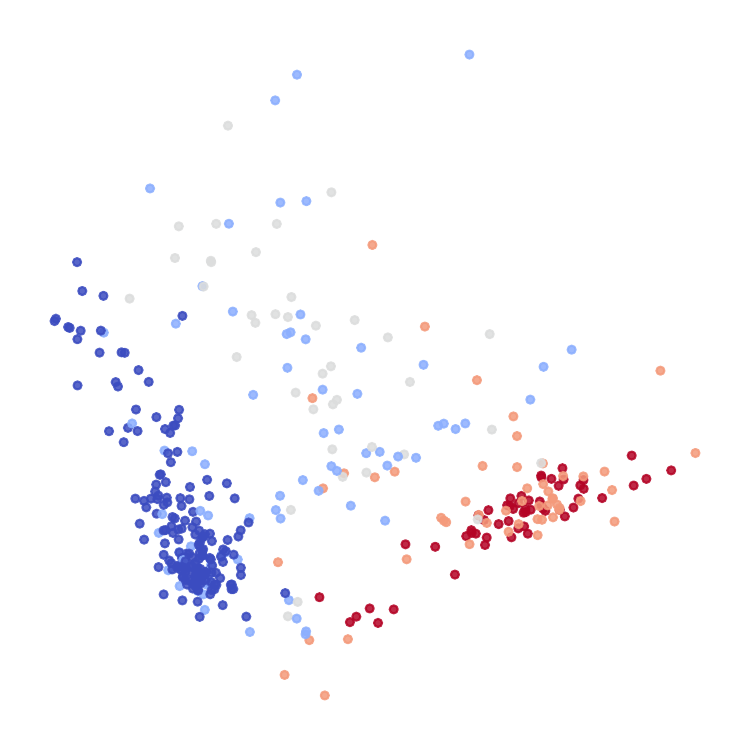}
    \caption{\framework.}
    \label{fig:epinions_robsign}
  \end{subfigure} 
  \caption{Visualization of node embedding with signs on \emph{Epinions} under 25\% random noise. Node colors represent the signed degree summation computed from the clean graph ({\color{blue}Blue}: positive, {\color{red}Red}: negative).}
  \label{fig:epinions_visualization}
\end{figure*}

\begin{figure*}[!htbp]
  \centering
  \begin{subfigure}{0.23\linewidth}
    \centering
    \includegraphics[width=0.95\linewidth]{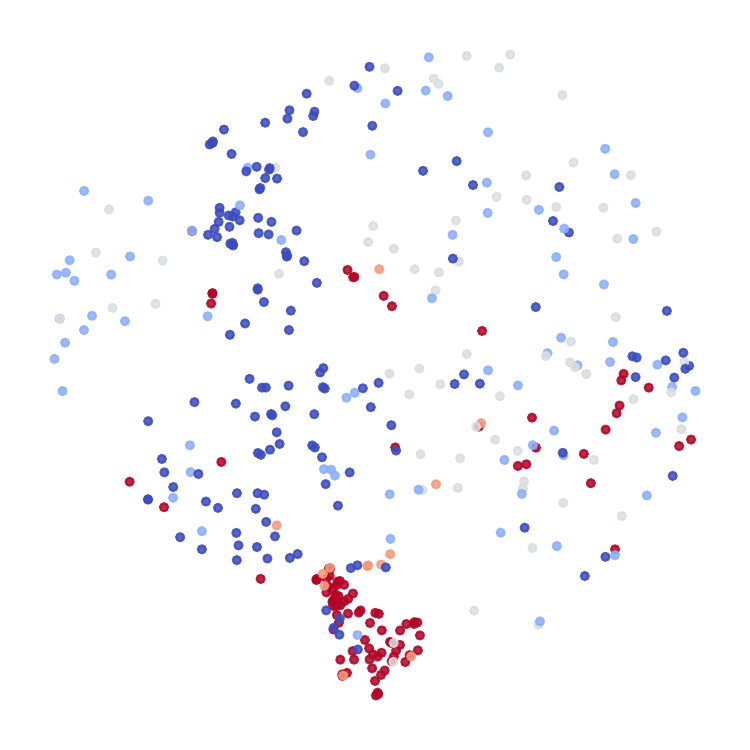}
    \caption{RSGNN.}
    \label{fig:slashdot_rsgnn}
  \end{subfigure}
  \begin{subfigure}{0.23\linewidth}
    \centering
    \includegraphics[width=0.95\linewidth]{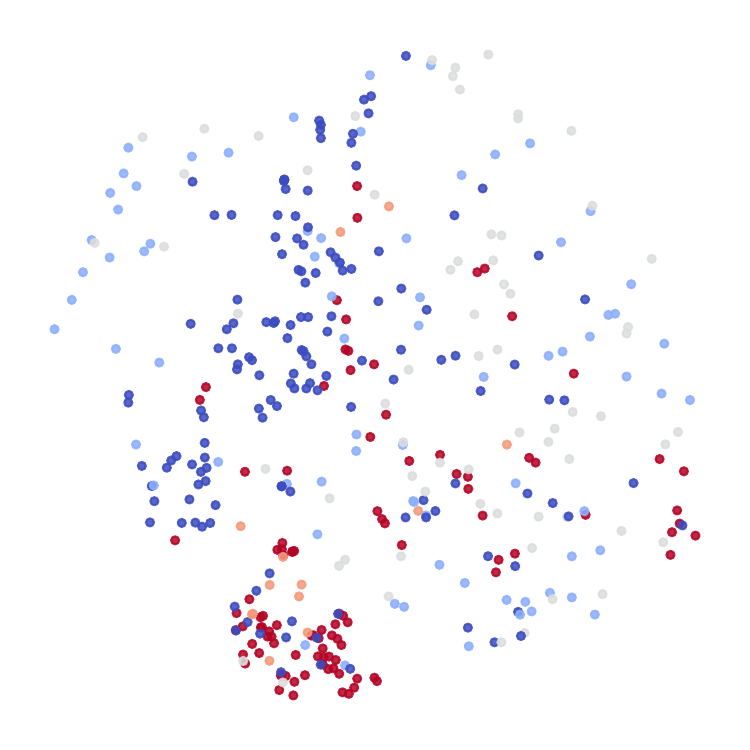}
    \caption{LRWSB.}
    \label{fig:slashdot_lrwsb}
  \end{subfigure} 
  \begin{subfigure}{0.23\linewidth}
    \centering
    \includegraphics[width=0.95\linewidth]{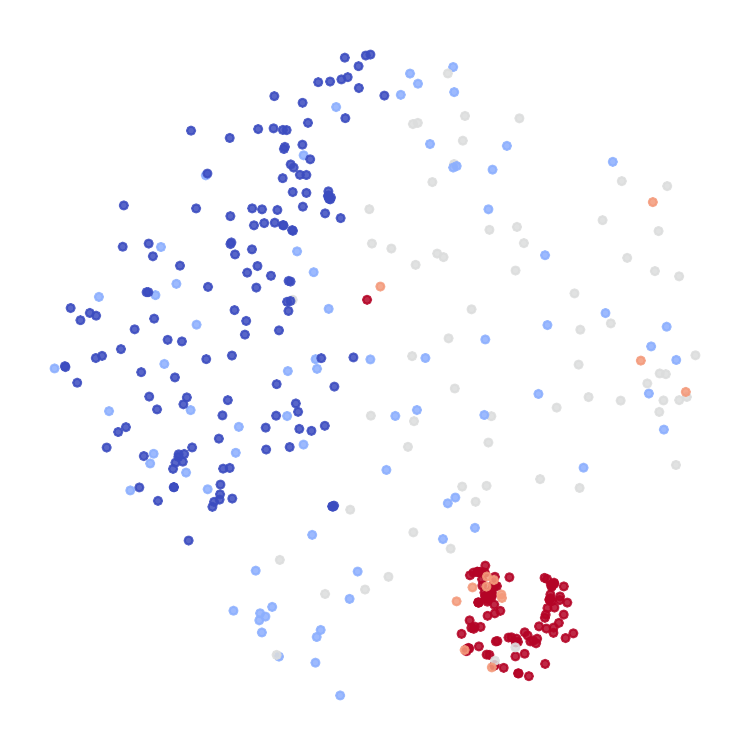}
    \caption{RIDGE.}
    \label{fig:slashdot_ridge}
  \end{subfigure}
  \begin{subfigure}{0.23\linewidth}
    \centering
    \includegraphics[width=0.95\linewidth]{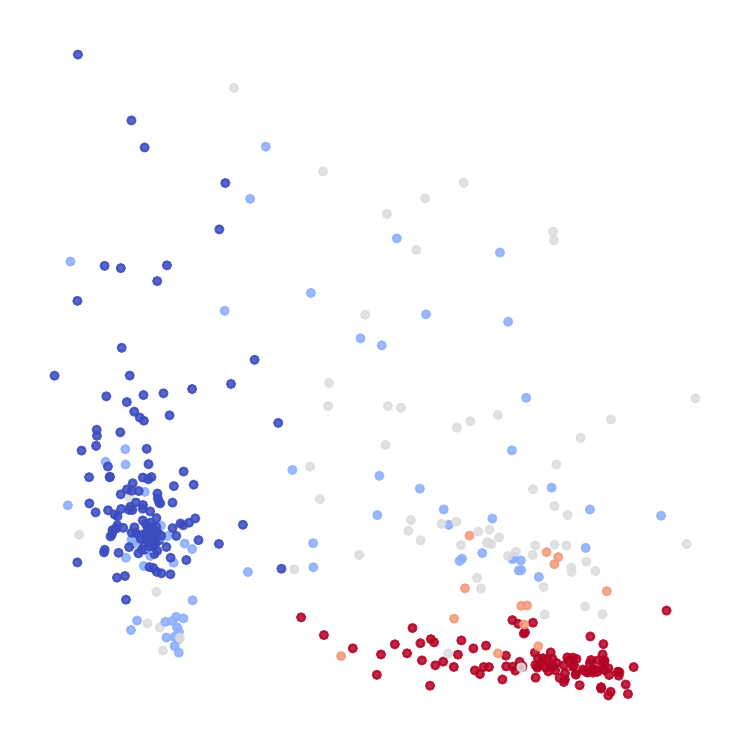}
    \caption{\framework.}
    \label{fig:slashdot_robsign}
  \end{subfigure} 
  \caption{Visualization of node embedding with signs on \emph{Slashdot} under 25\% random noise. Node colors represent the signed degree summation computed from the clean graph ({\color{blue}Blue}: positive, {\color{red}Red}: negative).}
  \label{fig:slashdot_visualization}
\end{figure*}

\subsection{Scalability}
\label{sec:scalability}

Building on the training overhead demonstrated in Fig.~\ref{fig:ssbm-gpu-mem}, we further evaluate the scalability of our method. 
Specifically, we employ the synthetic dataset SSBM~\cite{he2022sssnet} under the same configuration as MSGNN~\cite{he2022msgnn}, where $K = 5$, $p = 0.01$, and $\rho = 1.5$. Here, $K$ represents the number of clusters, $p$ is the probability of a link (of either sign) existing between two nodes, and $\rho$ denotes the approximate ratio between the sizes of the largest and smallest clusters. 
The results, depicted in Fig.~\ref{fig:ssbm-gpu-mem}, reveal that the GPU memory usage grows linearly with the memory usage of SGCN. 
This behavior suggests that the memory footprint of \framework scales in a controlled manner and remains dominated by the underlying SGNN backbone.
The remaining computational bottleneck is the exact pairwise similarity matrix in latent connection mining, which is $O(n^2)$; replacing it with approximate nearest-neighbor methods such as FAISS~\cite{johnson2019billion} or HNSW~\cite{malkov2018efficient} would reduce this cost to roughly $O(n\log n)$ and enable \framework to scale to million-node signed graphs, which we leave as future work.

\subsection{Visualization}
\label{sec:visualization}
To qualitatively evaluate the robustness of SGNNs under random noise, we conduct a node embedding visualization experiment that compares how different robust SGNNs recover the underlying signed relationships. In this experiment, node embeddings are learned from noisy input graphs, while node colors are determined by the signed degree summation (i.e., $\sum_j s_{ij}$) computed from the original clean datasets. 
This design allows the colors to serve as a proxy for the ground-truth signed relationships.


Specifically, we color each node according to the algebraic sum of the signs  in the clean graph. A smaller (more negative) signed sum indicates that the node is primarily involved in negative relationships, whereas a larger signed sum corresponds to predominantly positive interactions. \textbf{For a clean or well-refined graph, nodes with more negative links are expected to be located far from nodes with predominantly positive relationships in the embedding space.}

The visualization results on four signed graph datasets with random sampling under 25\% random noise are shown in Figs.~\ref{fig:otc_visualization} to \ref{fig:slashdot_visualization}. As can be seen, compared with other robust SGNNs, our approach yields a more coherent and polarity-consistent embedding structure. Nodes with deeper red colors indicate stronger negative relationships, and the visualization results produced by our method exhibit a clear separation between nodes dominated by negative links and those characterized by positive interactions. This observation suggests that our method is more effective at removing structural noise and recovering the true signed relationships between nodes, providing qualitative evidence of its robustness in signed graph learning.


\end{document}